\documentclass[10pt,twocolumn,letterpaper]{article}

\usepackage[pagenumbers]{wacv}

\usepackage{graphicx}
\usepackage{caption}
\usepackage{subcaption}
\usepackage{algorithm}
\usepackage{algpseudocode}
\usepackage{booktabs}
\usepackage{multirow}
\usepackage{booktabs}
\definecolor{wacvblue}{rgb}{0.21,0.49,0.74}

\usepackage[
    pagebackref,
    breaklinks,
    colorlinks,
    allcolors=wacvblue
]{hyperref}

\def\wacvPaperID{*****}
\def\confName{WACV}
\def\confYear{2027}

\title{
    SLIDE: Semantic Layout Information Decodability 
    and Evolution in Vision-Language Models 
    for Document Understanding
}

\author{
    \textbf{Rayane Bencharef}
    \quad
    \textbf{Mohamed Cheriet} \\
    École de Technologie Supérieure (ÉTS)\\
    Montréal, Canada\\
    {\tt\small
        \{rayane.bencharef, mohamed.cheriet\}@etsmtl.ca
    }
}

\begin{document}

%%%%%%%%% TEASER FIGURE

\makeatletter

\let\@oldmaketitle\@maketitle

\renewcommand{\@maketitle}{%
    \@oldmaketitle

    \begin{center}
        \begin{minipage}{\textwidth}
            \centering
            \captionsetup{type=figure}

            % Left subfigure: probing results
            % Left subfigure: probing results
\begin{subfigure}[c]{0.22\textwidth}
    \centering
    \includegraphics[
        width=\linewidth,
        trim={0 0 0 0},
        clip
    ]{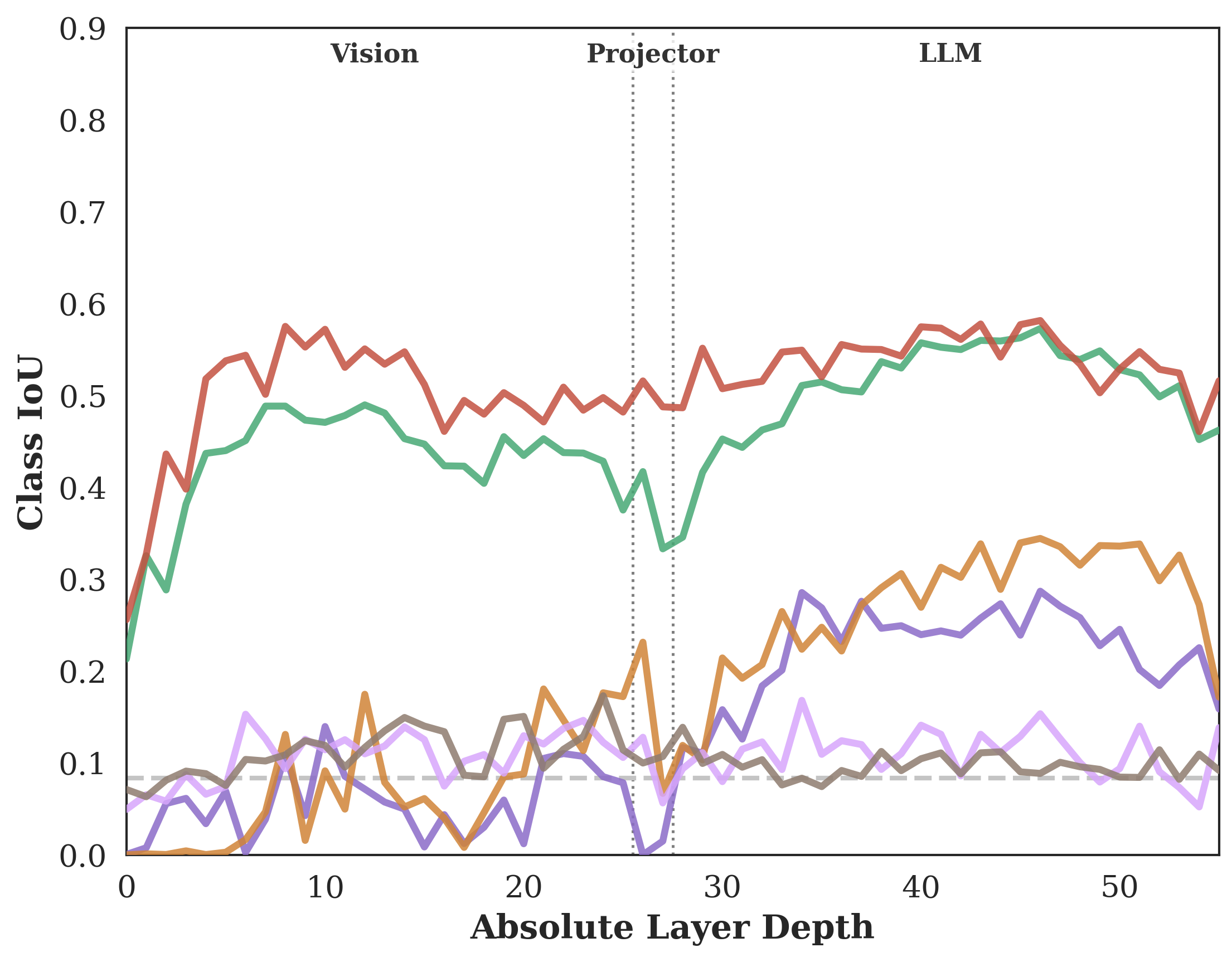}
    \label{fig:geo_logic_llava_teaser}
\end{subfigure}
\hfill
% Right subfigure: teaser diagram
\begin{subfigure}[c]{0.77\textwidth}
    \centering
    \includegraphics[
        width=\linewidth,
        trim={0 0 0 0},
        clip
    ]{figures/slide_teaser.drawio_12.png}
\end{subfigure}

            % Main figure caption
            \caption{
                \textbf{Evolution of geometric and logical layout decodability across LLaVA-OneVision modules.} Left: class-wise IoU obtained through patch-level linear probing across model layers. Right: predicted layout segmentation masks at the first, middle, and last layers of the vision encoder and language decoder, as well as at the multimodal projector. While the geometric class Picture is decodable from the first vision encoder layer, patches belonging to the logical class Caption are initially classified as Text and become correctly identified as Caption from the middle layers of the language decoder.
            }

            \label{fig:teaser}

        \end{minipage}
    \end{center}

    \vspace{1em}
}

\makeatother

%%%%%%%%% TITLE AND TEASER

\maketitle

%%%%%%%%% ABSTRACT

\begin{abstract}
Despite the growing capabilities of Vision-Language Models (VLMs) in document understanding, how they internally represent document layout remains poorly understood. We investigate the layer-wise decodability of geometric and logical layout information across all core modules of three VLMs using dense, question-independent linear probing at the individual patch level on DocLayNet and PubLayNet. Our results reveal distinct representational dynamics: geometric components become decodable from early vision encoder layers, whereas most logical components reach peak decodability in intermediate language model layers. Logical components exhibiting consistent visual and spatial patterns constitute notable exceptions to this dichotomy. We further investigate layout signals under visual and spatial perturbations, revealing distinct sensitivities across modules and suggesting different underlying representational cues. As a complementary study, we use sparse autoencoders to investigate whether  small sets of latent features can be associated with specific layout signals. Through targeted activation interventions, we identify small sets of latent features whose activations can be modulated to steer layout probe logits toward specific layout classes. Together, these findings provide insights into the internal organization, representational dynamics, and steerability of semantic layout signals in VLMs. They lay the groundwork for further interpretability studies in visual document understanding and could inform the design of more layout-aware architectures and targeted layout-level interventions.
\end{abstract}

%%%%%%%%% INTRODUCTION

\section{Introduction}
The large volume and diversity of documents produced across scientific, administrative, and industrial domains motivate the development of automated information extraction systems. Beyond textual content, documents communicate information through their visual and spatial organization. Understanding this organization involves identifying both geometric components, such as text, tables, and pictures, and logical components, such as titles, captions, and footnotes, following the classical distinction between geometric and logical layout \cite{geo_logic_lay_def}. Document Layout Analysis (DLA) has therefore historically played an important role in document understanding pipelines \cite{dla_foundation_task,garz2011layout}.

Early approaches relied on handcrafted rules and geometric heuristics \cite{old_pipeline,dla_foundation_task}, followed by machine learning methods exploiting handcrafted visual descriptors, such as SIFT features combined with support vector machines \cite{garz2011layout}. The emergence of large-scale annotated datasets \cite{publaynet,doclaynet} facilitated the development of learning-based layout analysis. Subsequently, multimodal architectures explicitly incorporated spatial information into their representations \cite{layoutlmv2,ocr3,ocr1,ocr_layout1}. More recently, OCR-free architectures \cite{ocrf1,ocrf2} and Vision-Language Models (VLMs) \cite{paligemma,llavaonevision,ocrf3} have enabled document understanding directly from images, without requiring explicit layout extraction at inference time.

Despite this architectural evolution, recent approaches such as LayoutLLM and DocLayLLM \cite{ocr_layout2,ocr_layout3} continue to strengthen layout awareness to improve document understanding. However, a better understanding of how existing models internally represent document layout could inform the design of such improvements. This raises a fundamental question: \textit{Is semantic layout information already encoded within VLM representations, and how does its decodability evolve across their layers and modules?}

Recent interpretability studies have investigated the evolution of visual information across VLM modules \cite{thirdprobing,neo2025interpreting,wu2026dropoff}. In the context of structured visual content, previous work has examined spatial information, diagram properties, and document-related representations \cite{tartaglini2025diagnosing,diagram_probing_2026,secondprobing}, highlighting potential discrepancies between internally decodable information and generated responses. However, the joint characterization of geometric and logical document layout at the individual visual token level, independently of textual questions and across all layers of VLM architectures, remains underexplored. Furthermore, the sensitivity of these representations to local visual details and spatial organization remains unclear.

To address these questions, we introduce \textbf{SLIDE} (\textbf{S}emantic \textbf{L}ayout \textbf{I}nformation \textbf{D}ecodability and \textbf{E}volution). Using dense linear probes \cite{firstprobing} trained for patch-level semantic segmentation on DocLayNet \cite{doclaynet} and PubLayNet \cite{publaynet}, we investigate layout decodability throughout the vision encoder, multimodal projector, and language model of PaliGemma \cite{paligemma}, LLaVA-OneVision \cite{llavaonevision}, and DIVE-Doc \cite{ocrf3}. We further employ Gaussian blurring and patch shuffling to investigate the sensitivity of layout decodability to visual and spatial perturbations.

Our main contributions are twofold:
\begin{itemize}
    \item \textbf{Layer-wise characterization of semantic layout information.}
    We systematically characterize the decodability of geometric and logical layout components across all layers and core modules of VLMs, revealing distinct category-dependent representational dynamics.
    \item \textbf{Sensitivity to visual and spatial perturbations.}
    We investigate how attenuating local visual details and disrupting spatial organization affect layout decodability, revealing heterogeneous sensitivities across layout categories.
\end{itemize}

As a complementary analysis, we employ Sparse Autoencoders (SAEs) \cite{gao2025scaling,zhang2025saeinterpret} to identify latent features associated with individual layout categories. Through targeted activation interventions, we assess how modulating these features influences the predictions of the corresponding layout probes.

%%%%%%%%% RELATED WORK
\section{Related works}

\textbf{Layout-Aware Vision-Language Models for Document Understanding.}
Modern Vision-Language Models (VLMs)
\cite{paligemma,internvl,llavaonevision} have been applied
to document understanding tasks such as Document Visual
Question Answering (DocVQA) \cite{docvqa_dataset}.
Understanding documents requires capturing both their
geometric and logical structure
\cite{geo_logic_lay_def,docvqa_dataset}.
Consequently, several approaches explicitly incorporate
layout information into multimodal architectures.
LayoutLMv2 \cite{layoutlmv2} introduces spatial-aware
self-attention to model relative spatial relationships
between text blocks.
LayoutLMv3 \cite{ocr3} further explores cross-modal
alignment through a word-patch alignment objective,
while UDOP \cite{ocr_layout1} unifies visual, textual,
and layout information by fusing spatially corresponding
text and image embeddings.
More recently, DocLayLLM \cite{ocr_layout3} incorporates
2D positional tokens into Large Language Models (LLMs)
and introduces a masked position reconstruction objective.
LayoutLLM \cite{ocr_layout2} explicitly incorporates
Document Layout Analysis (DLA) into its layout-aware
pre-training using datasets such as DocLayNet
\cite{doclaynet} and PubLayNet \cite{publaynet}.

These approaches raise a fundamental question: to what
extent is geometric and logical layout information already
encoded in the visual token representations of modern
VLMs, and how does it evolve across their internal modules?

\textbf{Probing Visual Representations in VLMs.}
Linear probing \cite{firstprobing} is a diagnostic
technique used to assess the linear accessibility of
information within the intermediate representations
of a frozen neural network.
In VLMs, Chandhok et al.~\cite{thirdprobing} showed,
through linear probing of average-pooled representations
across modules, that fine-grained object information
remains highly decodable in the vision encoder and
multimodal projector but becomes less accessible at
the language decoder output.
At the individual visual token level, Neo et
al.~\cite{neo2025interpreting} observed through a
Logit Lens analysis that the alignment between visual
token representations and corresponding object class
names peaks in the middle-to-late LLM layers.
Furthermore, Wu et al.~\cite{wu2026dropoff} applied
token-level linear probing to semantic segmentation,
revealing a performance drop at the multimodal projector,
followed by a recovery in early LLM layers and a plateau
in middle-to-late layers.

Together, these findings suggest that the evolution
of visual representations may vary depending on the
visual properties under investigation. This raises
the question of how geometric and logical layout
information evolves within the visual tokens of
document images.

\textbf{Interpretability in Visual Document Understanding.} Recent studies have extended the interpretability of VLMs to visually structured content, including charts, diagrams, and documents.

\citet{tartaglini2025diagnosing} employ linear probing and activation patching to investigate the encoding of spatial and quantitative information in synthetic charts. They show that point coordinates remain decodable from visual encoder representations despite incorrect model responses. However, their study focuses on spatial and quantitative properties rather than semantic roles, while their linear probes operate on concatenated visual patch representations.

\citet{diagram_probing_2026} investigate structural
properties of diagrams by probing individual visual
patch representations across the vision encoder and
LLM. On synthetic graphs, their results reveal that
several node and edge properties remain linearly
decodable, while certain relational properties become
more accessible in textual representations.
However, their probes predict question-related properties
rather than patch-specific semantic categories.
Furthermore, their experiments primarily rely on
synthetic graphs, complemented by modified flowcharts
under controlled conditions, leaving generalization
to real-world document layouts unexplored.

Closer to our work, \citet{secondprobing} investigate the layer-wise decodability of document-related information within the LLM, including five layout categories from PubLayNet~\cite{publaynet}, through binary questions about explicitly highlighted regions. Although probing can outperform generated responses, mean-pooled visual representations often yield limited performance, potentially due to the dilution of localized information. Moreover, their question-based formulation, predefined regions, and focus on the LLM limit the characterization of layout representations across the architecture.

These limitations motivate a dense, question-independent investigation of geometric and logical layout categories across all VLM modules, together with their dependence on visual and spatial cues in real-world documents.

%%%%%%%%% METHODOLOGY

\section{Methodology}
This section provides details about our methodology to capture the layout signal and its dynamics inside modern VLM through all layers and modules (vision encoder, multimodal projector, and large language model). In addition, we also study priors related to this signal by creating perturbations on the input image.
\subsection{Problem Formulation}
\label{sec:problem_formulation}

Let \(X  \in {\mathbb{R}^{H \times W \times C}}\) denote a document image, with (\(H \times W\)) the image resolution, and \(C\) the number of channels. Following ViT approaches \cite{vit,clip,siglip} used in modern VLM \cite{llava,internvl,paligemma}, this image is transformed into a set of non-overlapped patches, also called visual tokens (\textit{patchification}). More specifically, this step can be formulated as a discrete 2D spatial convolution with a kernel \(k \in {\mathbb{R}^{d\times C \times p\times p}}\), with \(d\) the embedding space dimension, and (\(p \times p\)) the receptive field of the kernel and thus the resolution of each patch. Consequently, this step can be written as: 
\begin{equation}
X_P = \text{Flatten}\left( X \circledast k \right) + E_{pos}
\end{equation}
with Flatten() a function transforming a 2D sequence into 1D, and \(X_P \in {\mathbb{R}^{N\times d}}\) the sequence of visual tokens with \(N= \frac{H\times W}{p\times p}\) the number of patches and \(E_{pos} \in {\mathbb{R}^{N\times d}}\) the absolute positional embeddings \cite{vit}.

Contrary to natural images, a document image is usually a sparse signal with a structure (layout) composed of a set of component/entity blocks (\eg title, table, image, figure, footnote) and uniform empty spaces separating them (background). These entity blocks, which we will refer to as layout components, may have various scales, such as large components (\eg table, figure, picture) and tiny/small components (\eg footnote). However, it is important to note that $k$ acts as a spatial filter that can penalize those tiny-scale layout components due to their high spatial frequency. Because the stride of $k$ is strictly equal to the patch size $p$, it defines a fixed spatial sampling rate. If the overall image resolution $H \times W$ is too low, the physical scale of these micro-structures shrinks, pushing their spatial frequencies above the Nyquist limit defined by this stride. This can result in spatial aliasing, effectively blending these entities within the patch. Consequently, this could directly limit the model's ability to capture and represent these high-frequency layout components in the latent space.

Following \cite{geo_logic_lay_def}, we divide the layout component classes into two distinct groups.

\textit{1. Geometric Layout} that characterizes each region of a document that is continuous (unique entity type). They classify layout component types at a high level (\eg table, figure, picture, text). Those classes do not have semantic meaning in the layout definition.

\textit{2. Logical Layout}, which defines a geometric layout component (\eg text) at a semantic-level description (\eg title, footnote, caption).

The Document Layout Analysis (DLA) task aims to identify the structure of a document by identifying and labelling each layout component \cite{dla_foundation_task,old_pipeline,doclaynet,publaynet}. While the early DLA task \cite{old_pipeline, dla_foundation_task} focused on building a hierarchical structure by connecting small nodes (\eg character level) to build each region block, modern DLA \cite{publaynet,doclaynet} handles this task by directly identifying and labelling each layout component of an image document, either using bounding box coordinates or patch/pixel-level segmentation. For this study, as the goal is to probe the layout signal at the visual token level, we formulate our problem as a segmentation task.

Thus, given a set of visual tokens \(X_P\) from an image document, our problem formulation can be written as:
\begin{equation}
    S_L = f(g(X_P))
\end{equation}
with \(S_L \in {\mathbb{R}^{N\times L_c}}\) the layout signal prediction for each visual token, where \(L_c\) is the total number of layout classes. Here, \(g\) represents the VLM function extracting the hidden states \(\mathcal{H} \in {\mathbb{R}^{N\times d}}\), and \(f\) represents a function that maps these states to the layout class logits.

Thus, we define the emergence of a layout signal as the capacity to extract the correct layout class from the visual token hidden states using a simple linear projection.

\subsection{Mechanistic Probing Protocol}
In order to capture the layout signal dynamics inside the model and study the priors this signal relies on, we divided the probing methodology into two parts.

\textbf{Dynamic probing.} This part is designed to capture the layout signal across the model's core modules: the vision encoder (VE), multimodal projector (MP), and language model decoder (LM). Let \(m \in \{\text{VE, MP, LM}\}\) denote the targeted module.

For each module \(m\), we define \(L_m\) and \(d_m\) as its total number of layers and embedding dimension, respectively. We extract the complete set of hidden states \(\mathcal{H}_m \in {\mathbb{R}^{L_m \times N \times d_m}}\), where \(h_m^l \in {\mathbb{R}^{N \times d_m}}\) represents the visual token representations at a specific layer \(l \in \{1, \dots, L_m\}\).

Following the probing methodology \cite{firstprobing}, we train a set of linear probes \(\mathcal{W}_m \in {\mathbb{R}^{L_m \times d_m \times L_c}}\) to map these representations to the \(L_c\) layout classes as follows:
\begin{equation}
    S_m^l = h_m^l\mathcal{W}_m^l + b_m^l
 \end{equation}
 where \(S_m^l \in {\mathbb{R}^{N \times L_c}}\) represents the flattened layout signal and $b_m^l$ the probe bias..

Finally, given a document image \(X\) and its patchified tokens \(X_P\), we define \(M \in \{0, 1, \dots, L_c-1\}^{\frac{H}{p} \times \frac{W}{p}}\) as its ground-truth segmentation mask. Then, each linear probe \(\mathcal{W}_m^l \in {\mathbb{R}^{ d_m \times L_c}}\) is trained to reconstruct \(M\) from its associated hidden state \(h_m^l\). To use this mask for the training, it is essential to reconstruct the spatially 1D layout signal \(S_m^l\) into a 2-dimensional signal:
 \begin{equation}
    \hat{y}_m^l = \text{Reconstruct}(\text{Softmax}(S_m^l))
\end{equation}
where Reconstruct is a function mapping the 1D sequence to a 2D sequence and \(\hat{y}_m^l \in  {\mathbb{R}^{\frac{H}{p}\times \frac{W}{p}\times L_c}}\) represents the predicted layout class probabilities of each visual token at the layer \(l\).
Given the highly sparse nature of document images, the datasets naturally suffer from severe class imbalance between large (\eg picture, table) and tiny-scale (\eg caption, footnote) layout components. Thus, to train these probes and extract the layout signals, we optimize the projection weights \(\mathcal{W}_m\) using a combination of Cross-Entropy (CE) and Dice loss \cite{diceloss}, which optimizes the spatial overlap and explicitly mitigates scale discrepancies between layout components. 
The total probing loss for a layer \(l\) is formulated as:

\begin{equation}\label{eq:loss}
    \mathcal{L} = \mathcal{L}_{CE}(M, \hat{y}_m^l) + \mathcal{L}_{Dice}(M, \hat{y}_m^l)
\end{equation}

It is crucial to note that during the training phase, the VLM parameters remain entirely frozen, and only the weights \(\mathcal{W}_m\) of the linear probes are updated. This ensures that we are strictly measuring the layout information already contained within the hidden states.

At the inference and evaluation stage, we extract the most probable layout component for each spatial position $(u, v)$ in the visual token grid. The final predicted mask $\hat{Y}_m^l \in \{0, 1, \dots, L_c-1\}^{\frac{H}{p} \times \frac{W}{p}}$ is formulated as:
\begin{equation}
    \hat{Y}_m^l(u, v) = \mathop{\mathrm{argmax}}_{c \in \{0, 1, \dots, L_c-1\}} \hat{y}_m^l(u, v, c)
\end{equation}

Then, by probing the \(\hat{Y}_m^l\) mask at each layer of each module, we are able to uncover the layout signal dynamics inside the model and identify emergence zones.

\textbf{Perturbation Analysis.} To further understand the layout signal dynamics and investigate their sensitivity to visual and spatial cues, we conduct a controlled perturbation analysis. To achieve this, we introduce two specific transformations to the input document image \(X\) prior to patchification.

\textit{1. Low-Pass Filtering (Blur):} We apply a 2D Gaussian blur filter \(G_\sigma\) with a standard deviation \(\sigma\) to the input image. 
\begin{equation}
    X^{blur} = G_\sigma(X)
\end{equation}
This perturbation artificially attenuates the high spatial frequencies of the document. Thus, this experiment evaluates the importance of visual features in the construction of the layout signal inside the model. 

\textit{2. Patch Shuffling:} To evaluate the importance of the position to model the layout signal, we also experiment with a patch shuffling perturbation. To this end, we divide the image into neighbouring pixel blocks of resolution $p \times p$ and apply a random permutation $\pi$ to shuffle them, resulting in a structurally destroyed image $X^{sh} \in \mathbb{R}^{H \times W \times C}$. During the probing phase, we apply the inverse permutation $\pi^{-1}$ to the predicted visual token logits to realign them with their original spatial positions before computing the training loss and evaluation metrics. This allows us to compute the probing error against the static ground-truth mask $M$ following Equation \ref{eq:loss}. This analysis allows us to assess the sensitivity of layout decodability to the disruption of spatial organization while preserving the visual content within individual input patches.

Both of these perturbation analyses are built upon the dynamic probing strategy protocol, following the same training and evaluation to capture the dynamics of the layout signal under the mentioned perturbation constraints. For each perturbation condition, linear probes are independently trained and evaluated on the corresponding perturbed representations.

%%%%%%%%% EXPERIMENTS

\section{Experiments}
This section presents our experimental results.

\textbf{Models and Architectures.} We conduct our experiments on three distinct architectures: PaliGemma (3B)\cite{paligemma} that uses a SigLip Vision Encoder (VE)\cite{siglip} with a resolution  \(X  \in {\mathbb{R}^{896 \times 896 \times 3}}\), 1-layer multimodal projector, and a Gemma (2B) decoder, and LLaVA-OneVision\cite{llavaonevision}, which has also a \(X  \in {\mathbb{R}^{384 \times 384 \times 3}}\) resolution SigLip, a 2-layer multimodal projector, and a Qwen2 (7B) decoder \cite{qwen2technicalreport}. We also include DIVE-Doc \cite{ocrf3} that replaces the SigLip vision encoder of PaliGemma with a Swin Transformer \cite{swin}, which is a hierarchical vision encoder with windowed attention.

\textbf{Datasets.} All core experiments are conducted on DocLayNet \cite{doclaynet}, a large-scale human-annotated benchmark specifically designed for document layout analysis. DocLayNet provides dense bounding box and segmentation annotations across diverse document types (\eg scientific articles, finance, news). In addition, we have also conducted additional experiments on PubLayNet \cite{publaynet} to generalize our results.

\textbf{Probing Configuration and Prompts.} To ensure a fair and unbiased comparison between distinct architectural paradigms, specifically between the bilateral attention mechanisms in models like Gemma/PaliGemma and classical causal attention in architectures like LLaVA, all linear probes are trained and evaluated using an empty text prompt. This avoids conditioning feature extraction on task-specific textual instructions during feature extraction.

\textbf{Evaluation Metric and Reference Level.} We evaluate layout decodability using class-wise Intersection over Union (IoU). For visualization purposes, we include a uniform reference level of $1/C$, where $C$ denotes the number of layout classes. This reference provides a nominal comparison level rather than the expected IoU of a random classifier.

To evaluate what is the dynamic of layout signal in modern Vision-Language Models, we apply our dynamic probing protocol across all core modules.
\subsection{Layout Signal Intrinsic Emergence}\label{section:probing-emergence}

\begin{figure*}[h]
  \centering
     \begin{subfigure}{.8\linewidth}
  \centering
    \includegraphics[width=\linewidth]{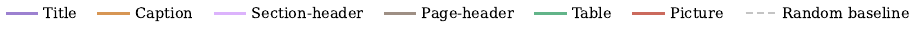}\par\vspace{-1mm}
    \label{fig:legend_doclaynet}
  \end{subfigure}
  \begin{subfigure}{.3\linewidth}
  \centering
    \includegraphics[width=\linewidth]{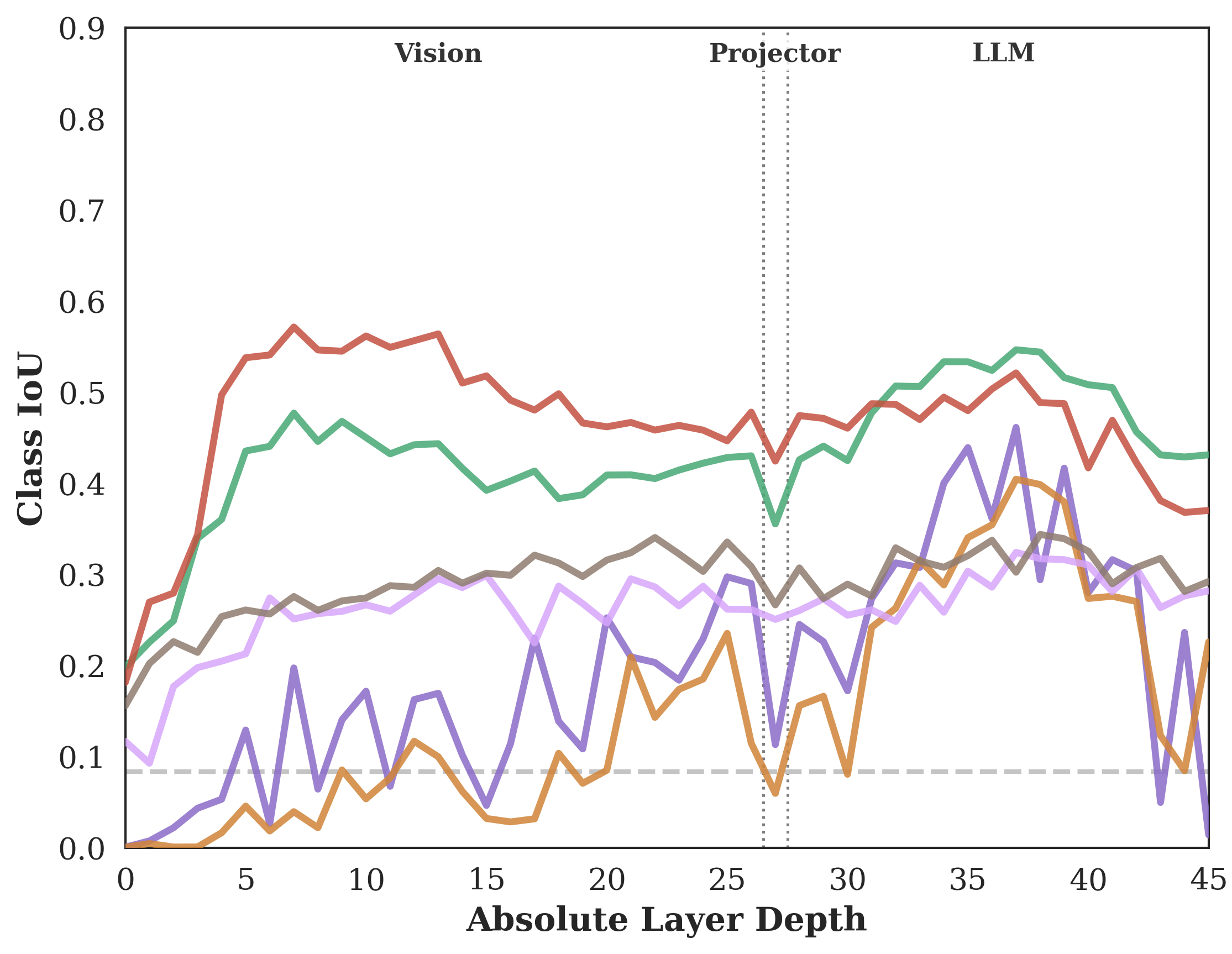}
    \caption{PaliGemma}
    \label{fig:geo_logic_paligemma_doclaynet}
  \end{subfigure}
  \begin{subfigure}{.3\linewidth}
  \centering
    \includegraphics[width=\linewidth]{figures/section_4_1/llavaonevision_geo_vs_logical_doclaynet.png}
    \caption{LLaVA-OneVision}
    \label{fig:geo_logic_llava_doclaynet}
  \end{subfigure}
  \begin{subfigure}{.3\linewidth}
  \centering
    \includegraphics[width=\linewidth]{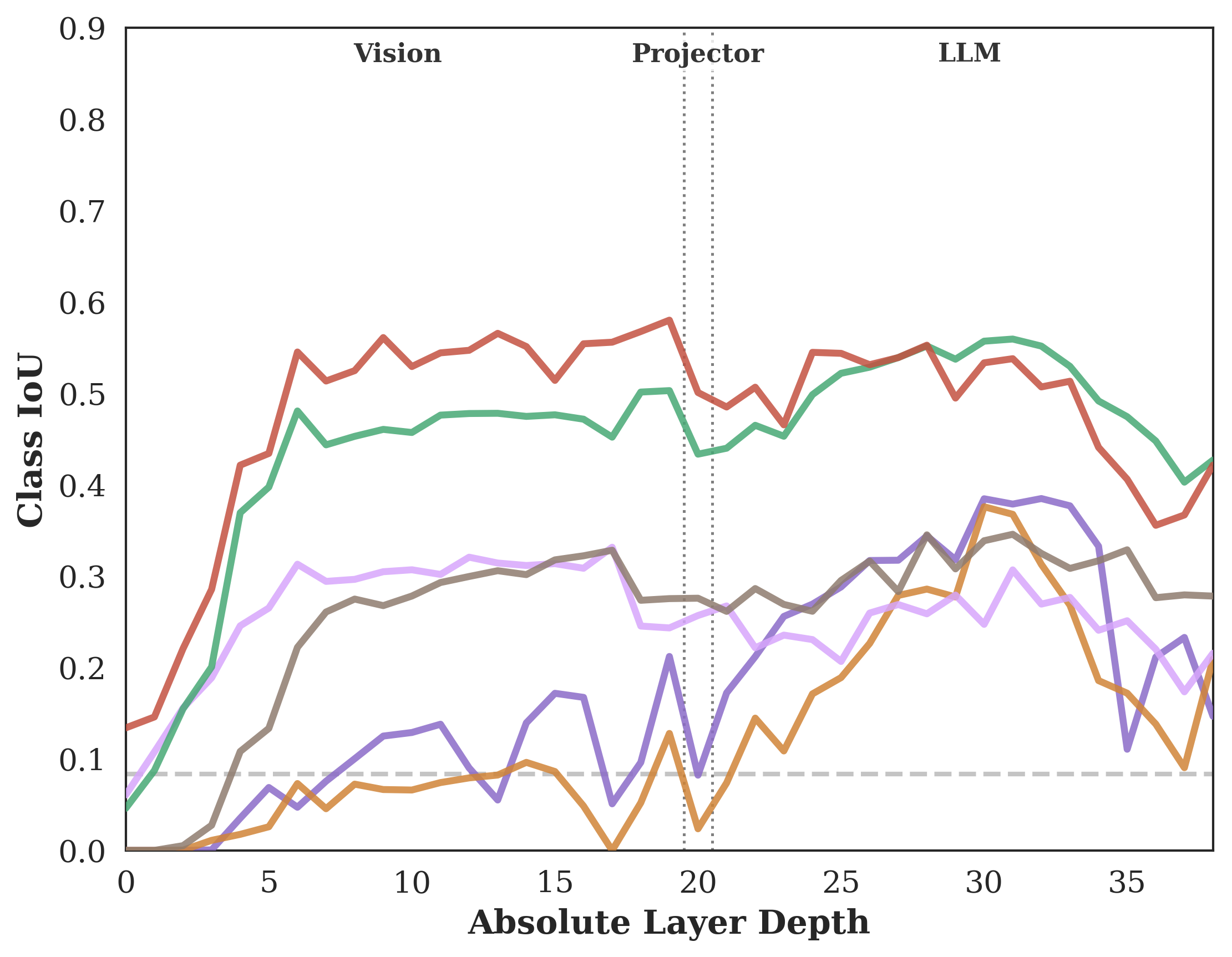}
    \caption{DIVE-Doc}
    \label{fig:geo_logic_divedoc_doclaynet}
  \end{subfigure}
    \caption {\textbf {Dynamics of layout signal among a subset of geometric and logical classes} (DocLayNet dataset)}
  \label{fig:geo_logic_layout_doclaynet}
\end{figure*}

\begin{figure*}[h]
 \centering
   \begin{subfigure}{.8\linewidth}
  \centering
    \includegraphics[width=\linewidth]{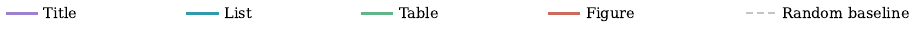}\par\vspace{-1mm}
    \label{fig:legend_publaynet}
  \end{subfigure}
  \begin{subfigure}{.3\linewidth}
  \centering
    \includegraphics[width=\linewidth]{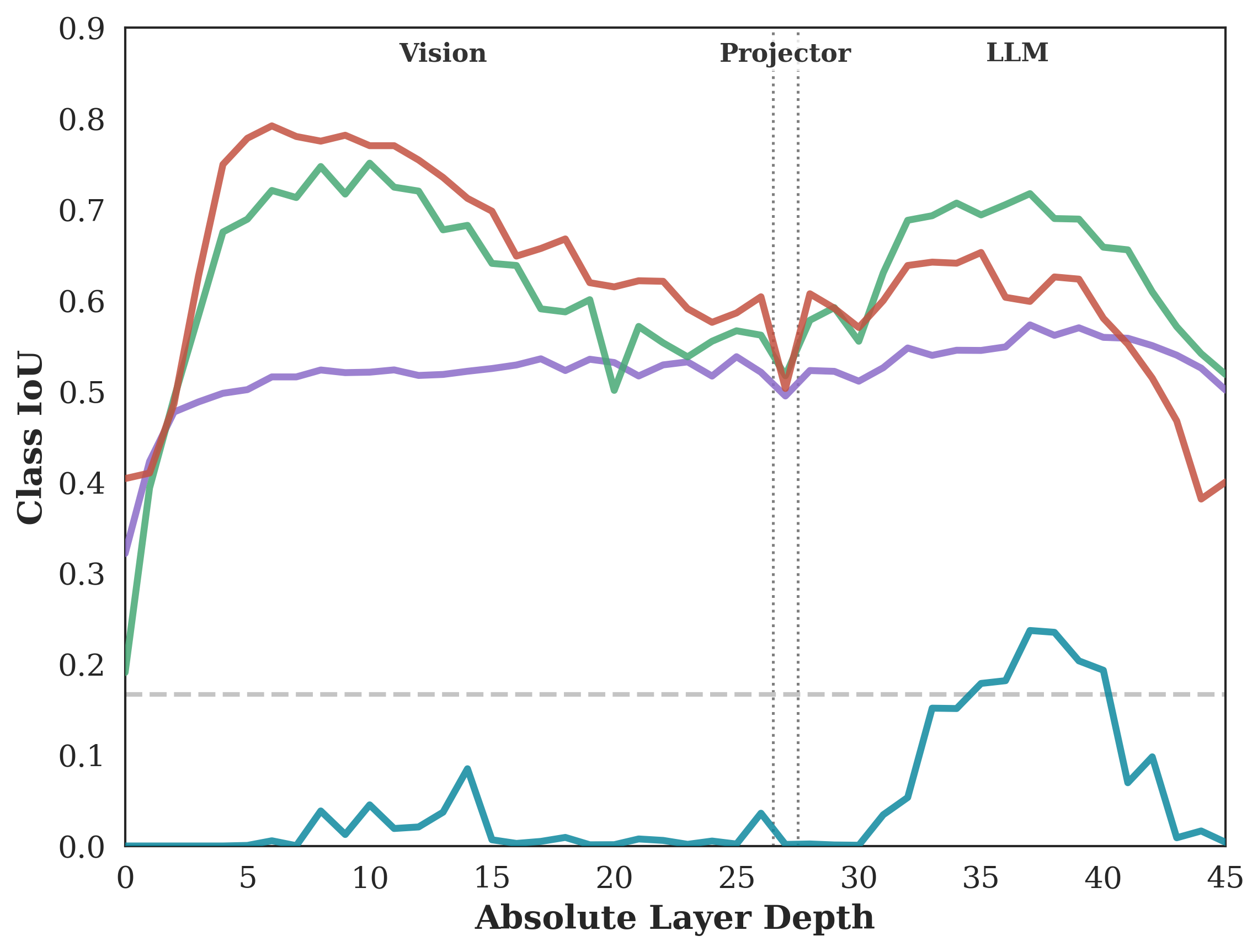}
    \caption{PaliGemma}
    \label{fig:geo_logic_paligemma_publaynet}
  \end{subfigure}
  \begin{subfigure}{.3\linewidth}
  \centering
    \includegraphics[width=\linewidth]{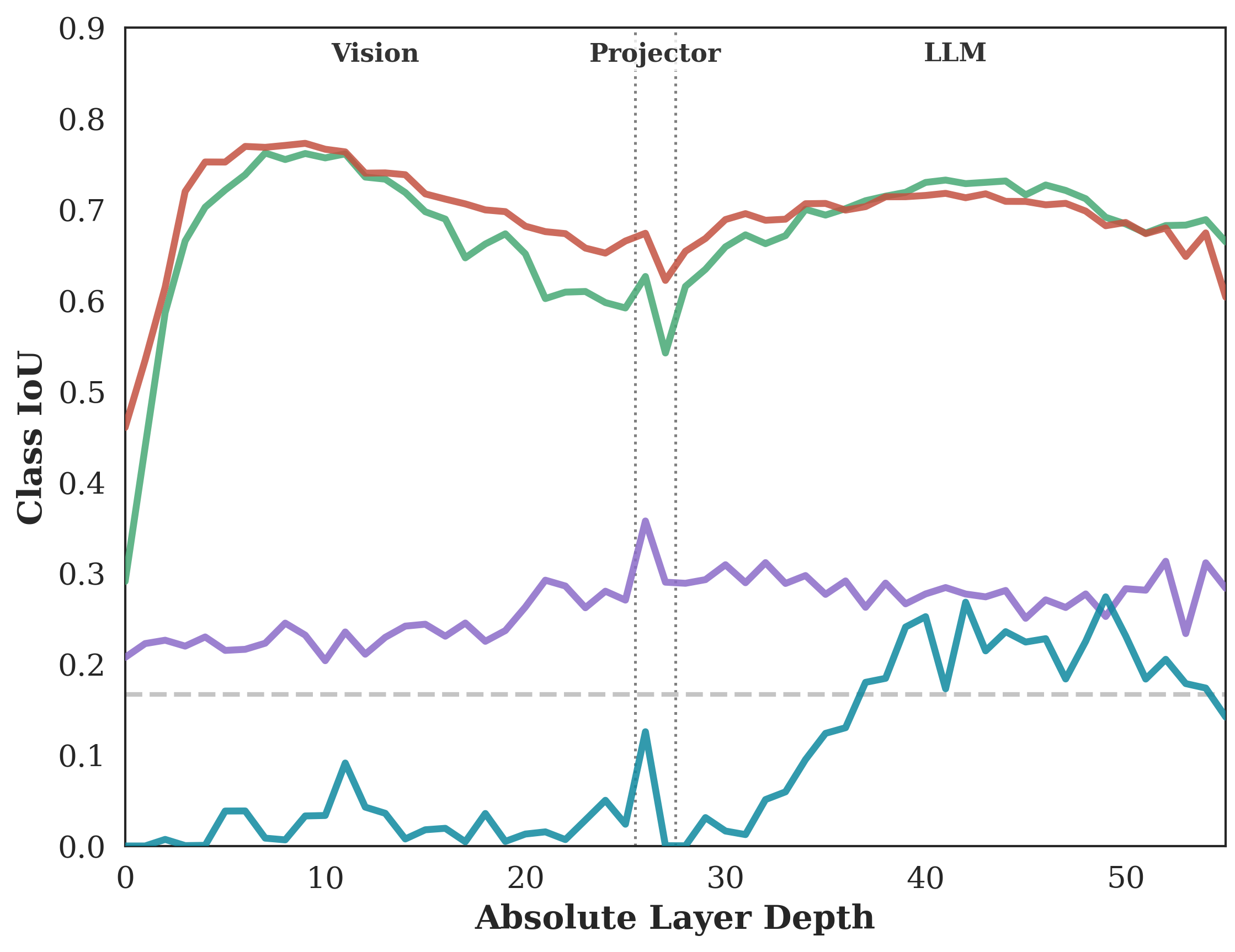}
    \caption{LLaVA-OneVision}
    \label{fig:geo_logic_llava_publaynet}
  \end{subfigure}
  \begin{subfigure}{.3\linewidth}
  \centering
    \includegraphics[width=\linewidth]{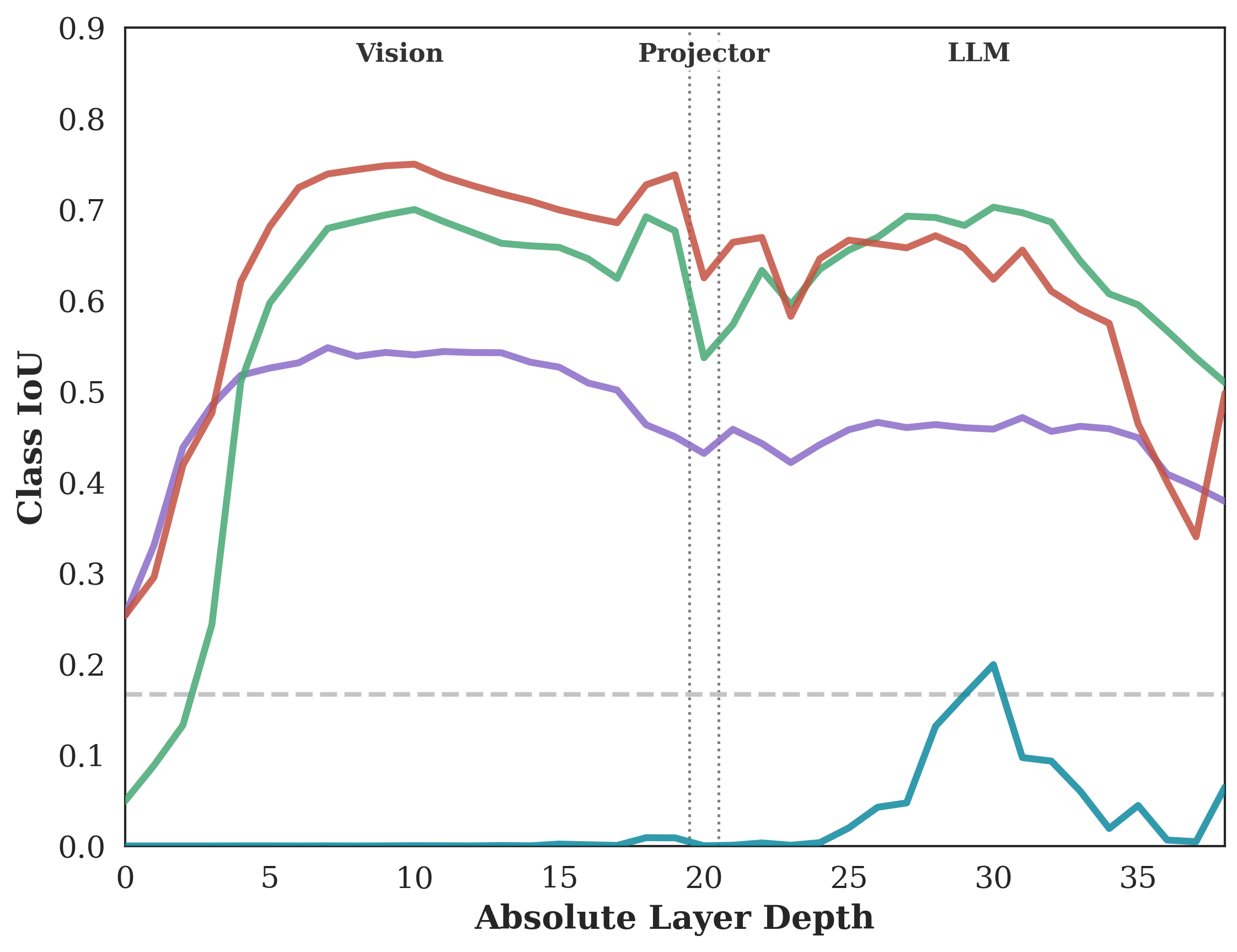}
    \caption{DIVE-Doc}
    \label{fig:geo_logic_divedoc_publaynet}
  \end{subfigure}

    \caption {\textbf {Dynamics of layout signal among a subset of geometric and logical classes} (PubLayNet dataset)}
  \label{fig:geo_logic_layout_publaynet}
\end{figure*}

Figure \ref{fig:geo_logic_layout_doclaynet} shows the results of the probed layout signals across layers and modules on the DocLayNet dataset.

The \textbf{geometric classes} such as \textit{Table} and \textit{Picture} have their signals that increase since the first vision encoder layers, reaching their peak between 0.5 and 0.6 IoU. However, \textbf{logical classes} (\textit{Title} and \textit{Caption}) remain close to the uniform reference level throughout the vision encoder and multimodal projector. While their signals increase in late vision encoder layers, they reach their peak in the LLM middle layers. Similar results can be seen in Figure \ref{fig:geo_logic_layout_publaynet}, where \textit{Figure} and \textit{Table} reach their peak in early VE layers and \textit{List} at the middle LLM layers. \\

\begin{figure}[h]
  \centering
 
  \centering
    \includegraphics[width=\linewidth]{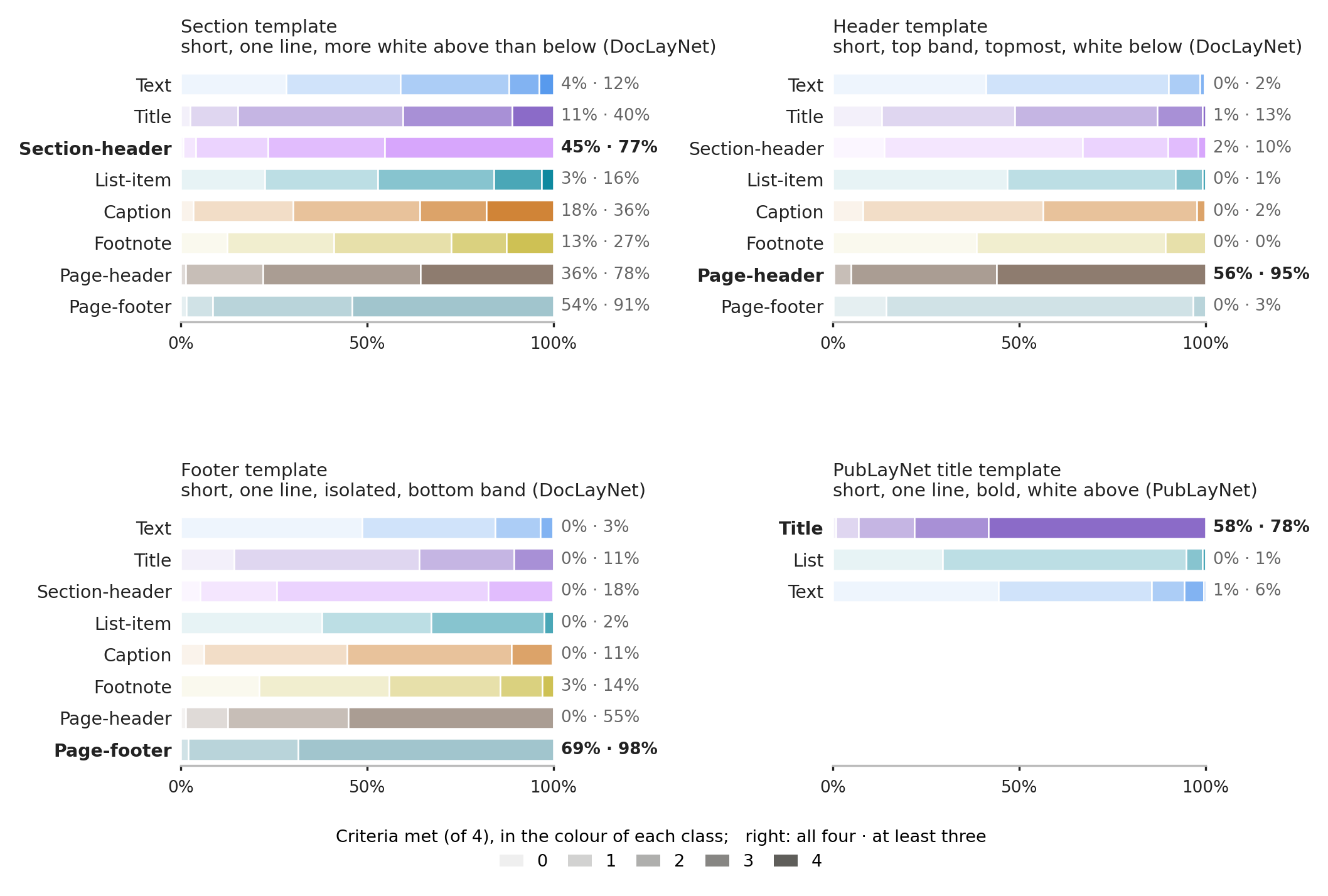}

    \caption {\textbf {Template criteria of the logical classes exhibiting early decodability in the vision encoder.} For each template (Section-header, Page-header and Page-footer in DocLayNet, Title in PubLayNet), distribution of the number of its four criteria met by the samples of each class. Right: fraction of samples meeting all four criteria and at least three.}
  \label{fig:template_outsider}
\end{figure}

Interestingly, \textit{Section-header}, \textit{Page-header} and \textit{Page-footer} (see Supp.~\ref{supp:all_classes}) in DocLayNet, as well as \textit{Title} in PubLayNet, do not follow the dynamics of the other logical classes: for PaliGemma and DIVE-Doc, their signal rises above the uniform reference from the first vision encoder layers and reaches a level close to its maximum within the vision encoder. For LLaVA-OneVision, the three DocLayNet classes remain close to the uniform reference level across the whole model. We qualitatively noticed than those classes seem to have consistent visual, geometric, and spatial patterns across samples. For example, \textit{Page-header} is almost always the highest box of its column, \textit{Title} in PubLayNet is mostly bold, short and preceded by more white space than the body text, while \textit{Title} in DocLayNet can have several font sizes, colors, and positions on the page. By seeing this, we quantify those specificities for each of the four classes by measuring their bounding boxes and use those measures to establish criteria (\eg white space above or below, short box, top position, ink density). We retained four criteria per class and compared the percentage of samples that respect 1, 2, 3, and 4 criteria. More details are provided in the supplementary material. Figure \ref{fig:template_outsider} shows the four criteria of each of the four classes. As we can see, those classes have a high ratio of their samples that respect at least three to four of these criteria, while other classes rarely meet all four. We can see that \textit{Page-footer} and \textit{Page-header} also respect the criteria of the \textit{Section-header} template, but we can hypothesize that their constant position (bottom of the page for \textit{Page-footer}, top for \textit{Page-header}) could allow the VE to discriminate them from \textit{Section-header}. We can hypothesize that those layout signals remain close to the uniform reference level for LLaVA-OneVision because of its low resolution. \\

Overall, we can assess a consistent architectural dynamic. Despite differences in scale and resolution, the three models exhibit the same signal dynamics: geometric layout components seem to be predominantly processed by the visual encoder, as well as components with redundant patterns for PaliGemma and DIVE-Doc, whereas logical signals with more complex patterns (\eg relational patterns for caption, high intra-class variation for DocLayNet \textit{Title}) appear to emerge in the LLM middle layers.

This dynamic recalls traditional pipelines \cite{geo_logic_lay_def}, where heuristic rules were used to first capture high-level blocks such as figure, picture and text block (geometric layout) and then to refine those blocks into deeper semantics such as title, caption (logical layout).

\subsection{Visual and Spatial Priors Analysis}
The previous section showed the existence of a class-wise layout signal and its dynamics through the networks. Now, we investigate what this signal relies on. 
\begin{figure*}[h]
  \centering
  \begin{subfigure}{.3\linewidth}
  \centering
    \includegraphics[width=\linewidth]{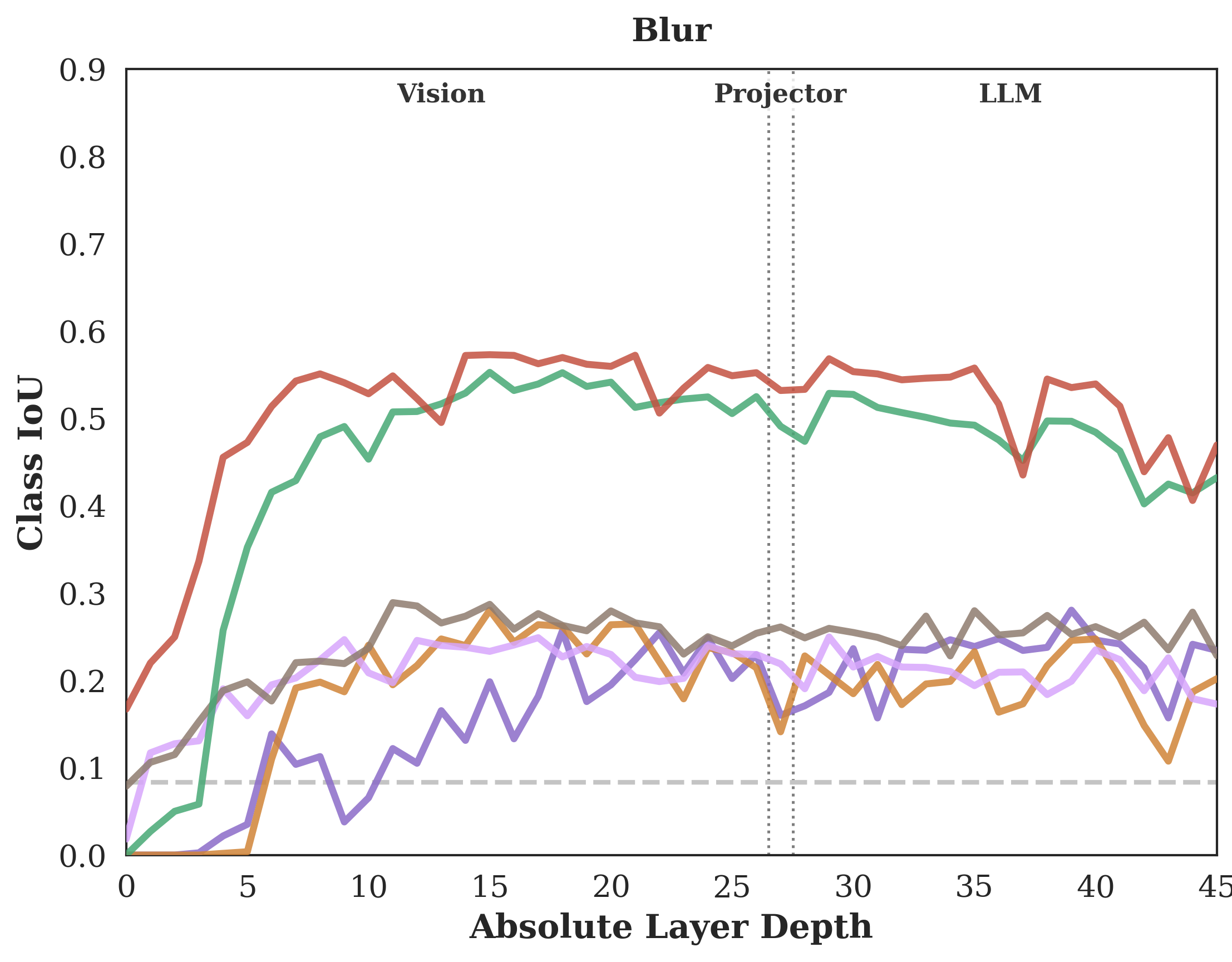}
    \caption{PaliGemma}
    \label{fig:blur_paligemma}
  \end{subfigure}
  \begin{subfigure}{.3\linewidth}
  \centering
    \includegraphics[width=\linewidth]{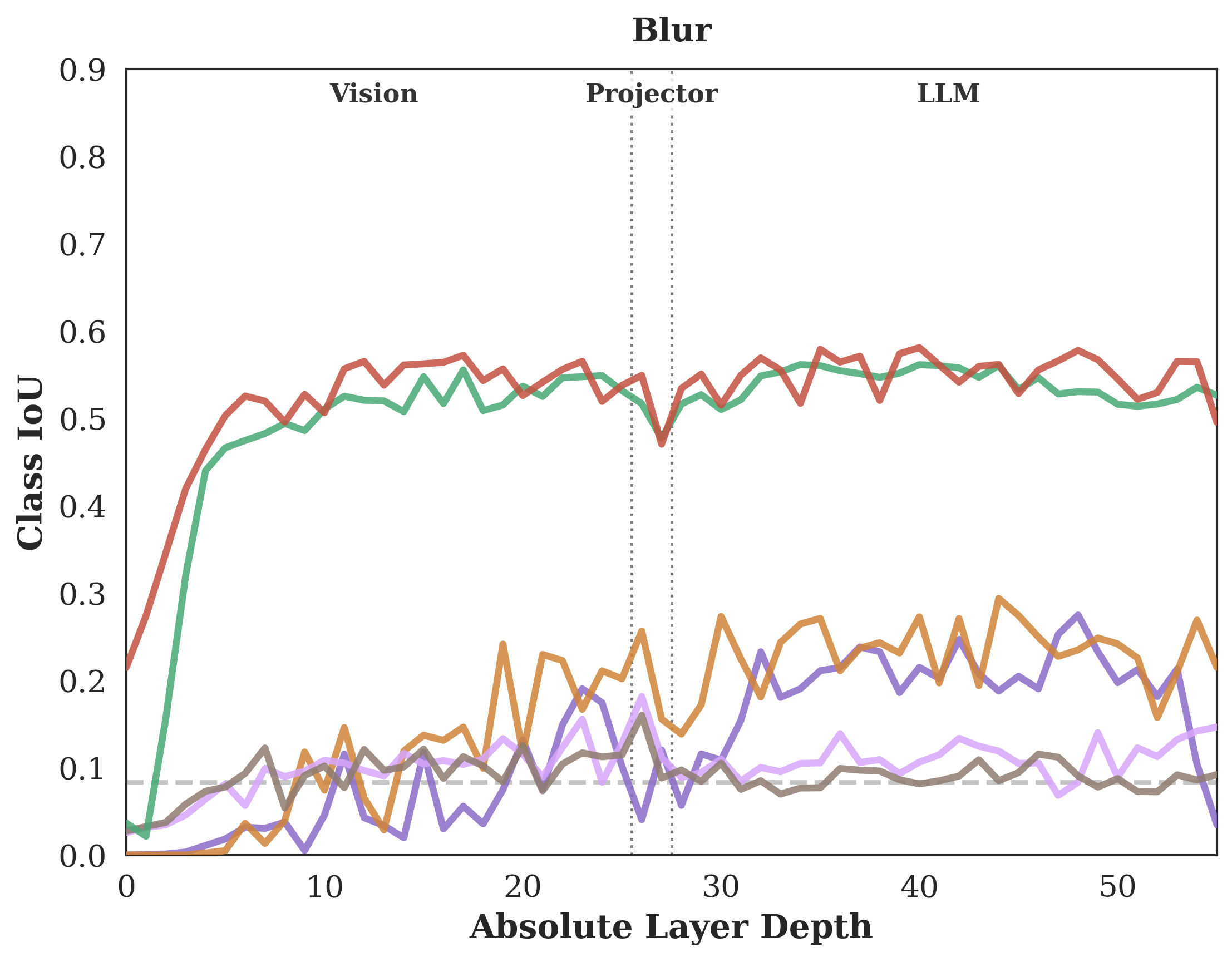}
    \caption{LLaVA-OneVision}
    \label{fig:blur_llava}
  \end{subfigure}
  \begin{subfigure}{.3\linewidth}
  \centering
    \includegraphics[width=\linewidth]{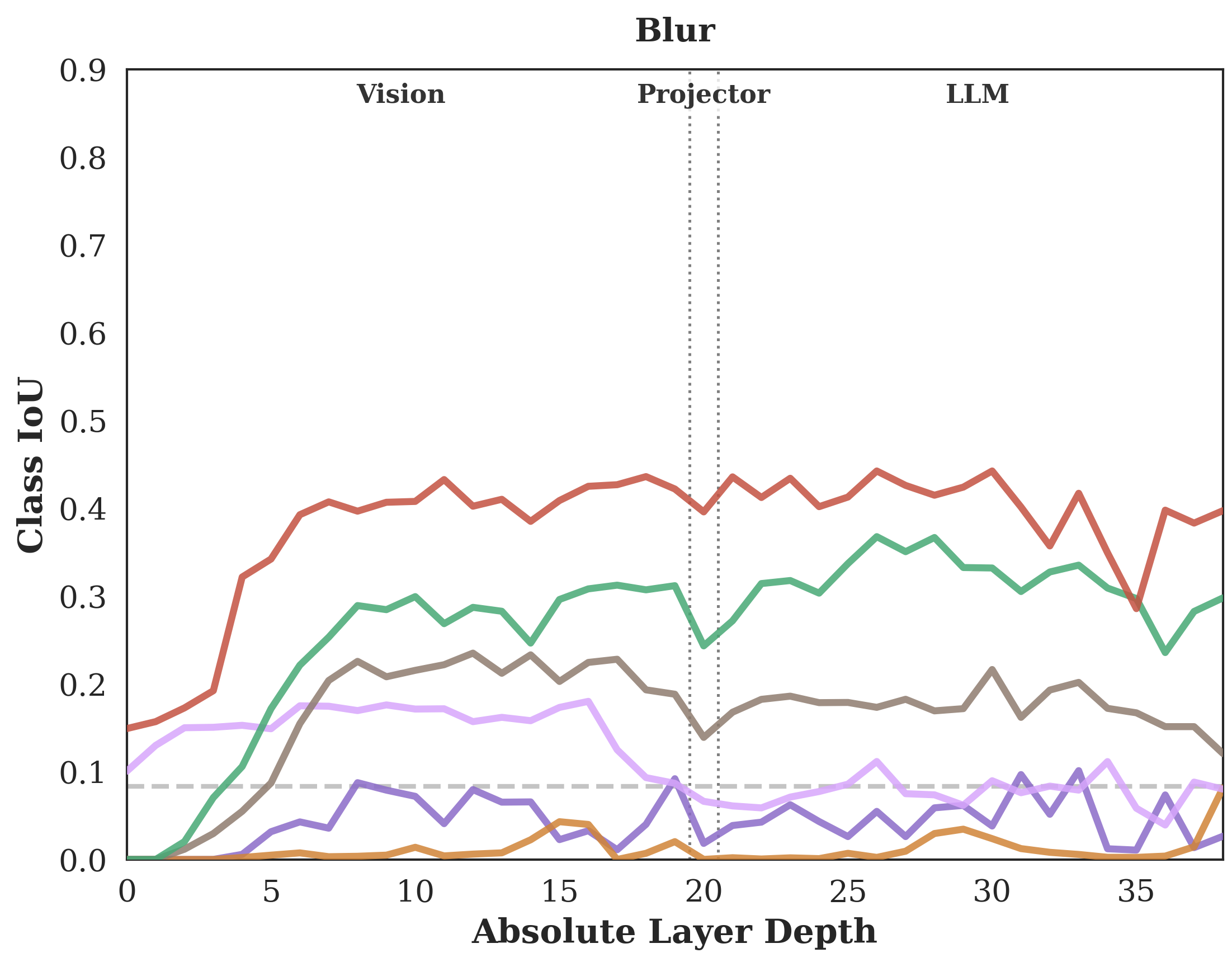}
    \caption{DIVE-Doc}
    \label{fig:blur_divedoc}
  \end{subfigure}

    \caption {\textbf {Dynamics of layout signal under visual perturbation (blurry)} (DocLayNet dataset)}
  \label{fig:blurry}
\end{figure*}
\begin{figure*}[h]
  \centering
  \begin{subfigure}{.3\linewidth}
  \centering
    \includegraphics[width=\linewidth]{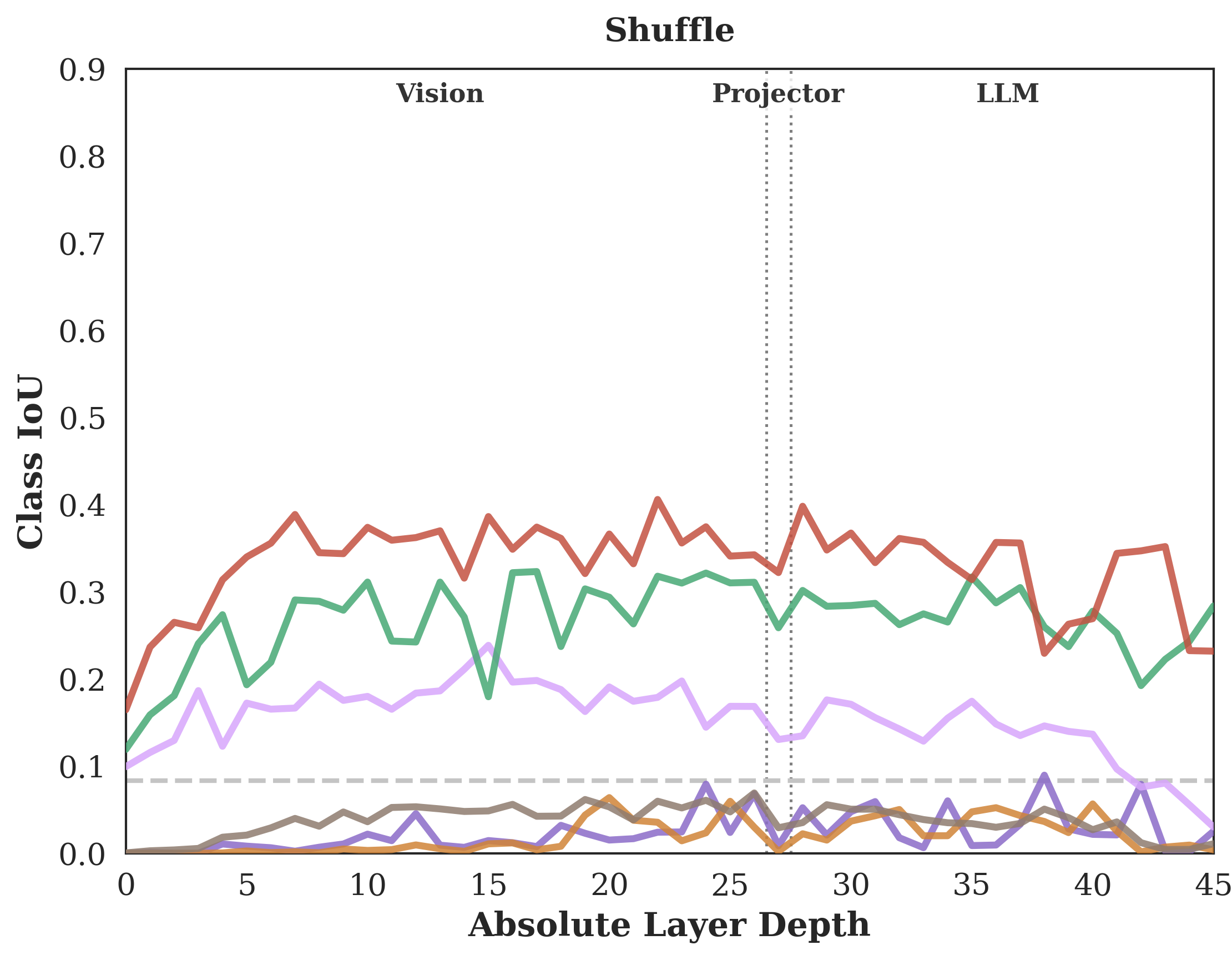}
    \caption{PaliGemma}
    \label{fig:shuffle_paligemma}
  \end{subfigure}
  \begin{subfigure}{.3\linewidth}
  \centering
    \includegraphics[width=\linewidth]{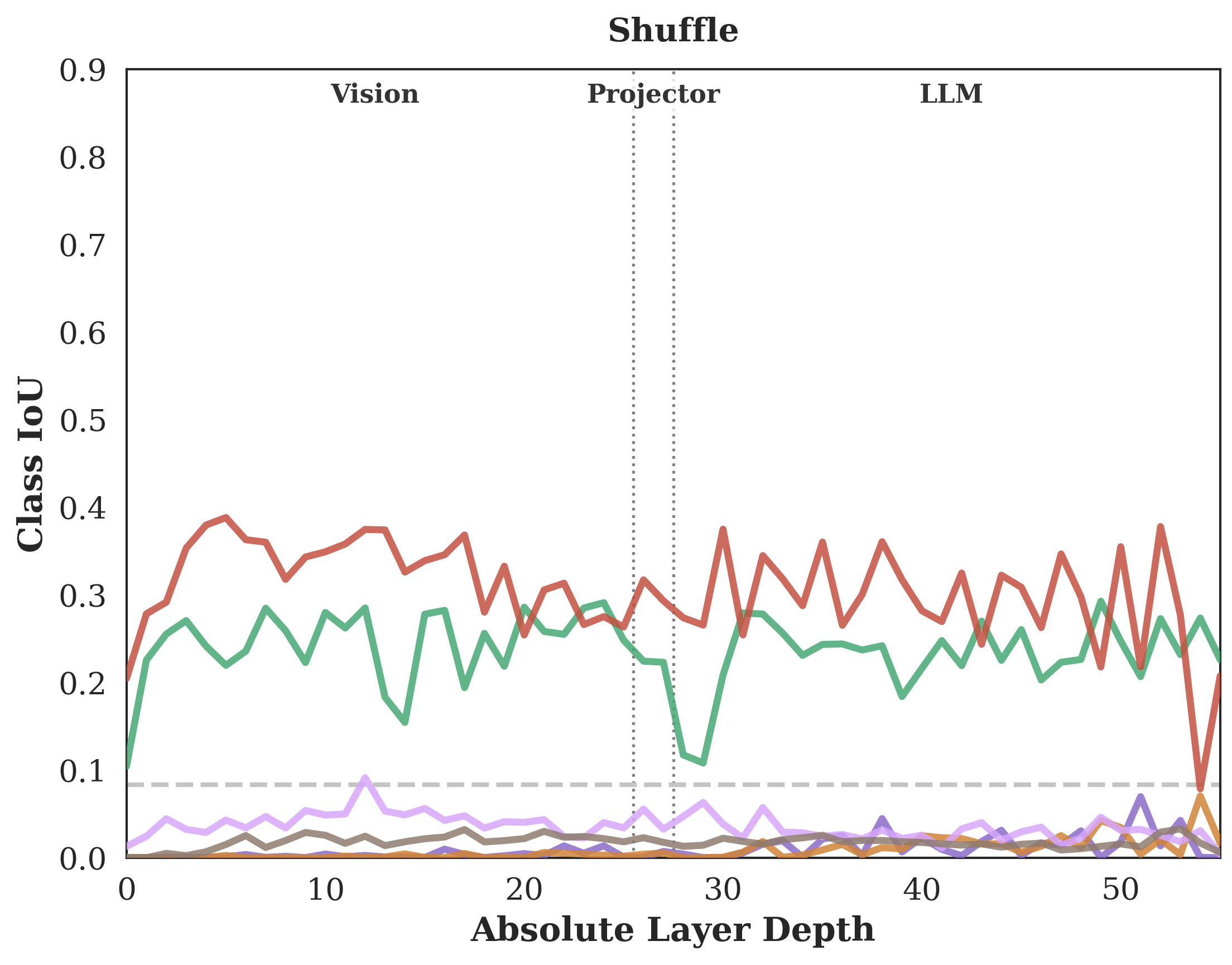}
    \caption{LLaVA-OneVision}
    \label{fig:shuffle_llava}
  \end{subfigure}
  \begin{subfigure}{.3\linewidth}
  \centering
    \includegraphics[width=\linewidth]{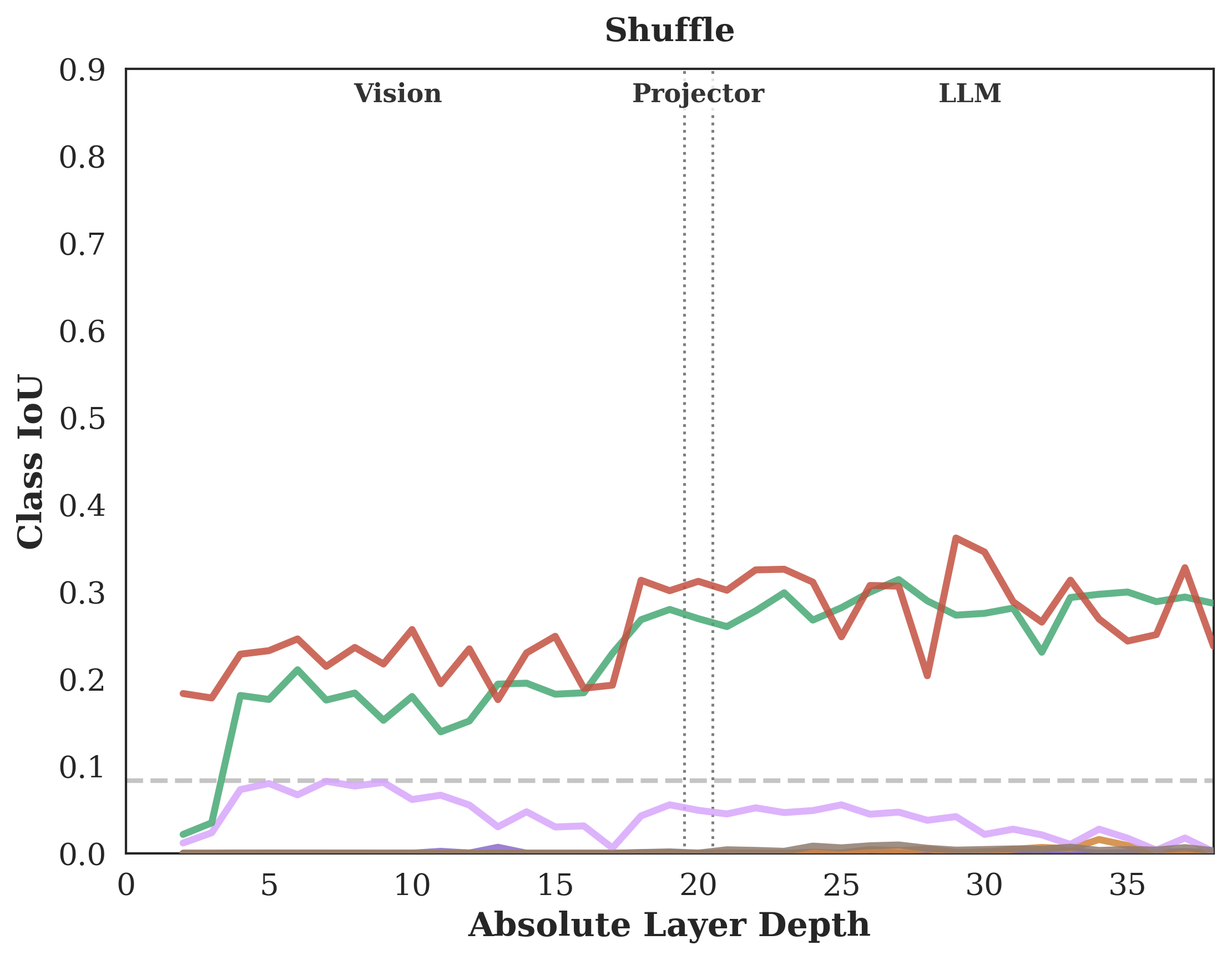}
    \caption{DIVE-Doc}
    \label{fig:shuffle_divedoc}
  \end{subfigure}

    \caption {\textbf {Dynamics of layout signal under visual perturbation (shuffle)} (DocLayNet dataset)}
  \label{fig:shuffle}
\end{figure*}   

Figure \ref{fig:blurry} depicts results under the blurry perturbation. Compared to Figure \ref{fig:geo_logic_layout_doclaynet}, we can see that blurry perturbation has a comparatively limited effect on geometric layout decodability, and even more, it keeps the signal almost constant while it traditionally decreases in late VE layers (Figure \ref{fig:geo_logic_layout_doclaynet}). However, it seems to decrease the logical signals and prevent the peak at LLM middle layers. Vision modules seem to be less impacted by this perturbation.

Figure \ref{fig:shuffle} shows shuffle perturbation results. In opposition to the blurry perturbation, shuffling patches before positional encoding decreases all signals by halving geometric classes and substantially reduces the decodability of most logical layout signals in both vision and language modules. 

Overall, geometric layout signals exhibit greater sensitivity to patch shuffling than to Gaussian blurring. We hypothesize that disrupting spatial organization alters characteristic structural patterns of these classes, such as table boundaries. However, geometric layout information remains partially decodable after shuffling, suggesting that spatial organization is not the only cue associated with these signals. Local visual patterns preserved within individual patches may also contribute to their decodability.

In contrast, logical layout signals are substantially degraded by patch shuffling, suggesting that their decodability strongly depends on the spatial organization of document components. Gaussian blurring has a comparatively limited effect on their decodability within the vision encoder but substantially attenuates their emergence in intermediate LLM layers. Although this observation does not establish whether textual recognition is required, it suggests that fine-grained visual details contribute to the increased decodability of logical layout information within the LLM.

We can see that the DIVE-Doc vision encoder is more affected by shuffle and blurry perturbation than the other models. We can hypothesize that the hierarchical architecture of its Swin Transformer might rely on the high-frequency features due to its low-resolution patches in its first blocks. Moreover, it might be more sensitive to the shuffle perturbation because of its windowed attention that gives local attention instead of full self-attention.  

\subsection{Additional Study: Exploring Semantic Layout Steerability}\label{sec:add_study}
The previous sections studied where semantic layout information is linearly accessible and how its decodability is affected by visual and spatial perturbations. Beyond characterizing these representations, identifying internal intervention directions related to the layout signal of a target class could provide a foundation for future methods aimed at diagnosing and correcting layout-related errors without retraining the entire model. Motivated by this perspective, we investigate whether interventions on a small number of extracted latent features can steer the decoded layout signal of individual visual tokens toward a specific semantic class.

To achieve that, we divided our approach in two steps: \\
\textbf{I) Feature Extraction.} While concept extraction can be framed as a dictionary
learning problem \cite{fel2023holistic}, Sparse Autoencoders (SAEs) have emerged as a prominent tool for extracting
interpretable features (i.e., concepts) from neural
representations of both visual and language tokens
\cite{lim2025sparse,gao2025scaling}.
We decompose the visual token representations into sparse latent features using
a Top-$K$ SAE \cite{makhzani2014ksparse,gao2025scaling}.
Given the hidden state $h_i \in \mathbb{R}^{d_m}$ of a visual token $i$ (the $i$-th row of $h_m^l$) , the SAE computes
\begin{equation}
\begin{aligned}
    z_i'      &= W_{\mathrm{enc}}\, h_i + b_{\mathrm{enc}}, \\
    z_i       &= \mathrm{TopK}\big(\mathrm{ReLU}(z_i')\big), \\
    \hat{h}_i &= W_{\mathrm{dec}}\, z_i,
\end{aligned}
\end{equation}
where $z_i' \in \mathbb{R}^{n}$ are the pre-activations of the $n$ latents
(dictionary size), $z_{ij}$ is the activation of latent $j$ for token $i$, and only
the $K$ largest activations are kept.
To mitigate dead latents, we add to the reconstruction loss the batch-wise
reanimation term described in the Overcomplete documentation~\cite{fel2025overcomplete}.
A latent is considered dead when no token of the current batch activates it:
\begin{equation}
    \nu_j =
    \begin{cases}
        1 & \text{if } z_{ij} = 0 \;\; \forall i \in \{1, \dots, B\}, \\
        0 & \text{else}
    \end{cases}
\end{equation}
The training objective then pushes up the pre-activations of the dead latents,
so that they can re-enter the Top-$K$ selection:
\begin{equation}
    \mathcal{L}_{SAE} = \frac{1}{Bd_m} \sum_{i=1}^{B} \left\lVert h_i - \hat{h}_i \right\rVert_2^2
    \;-\; \lambda \, \frac{1}{Bn} \sum_{i=1}^{B} \sum_{j=1}^{n} \nu_j \, z_{ij}',
\end{equation}
where $B$ is the batch size and $\lambda = 10^{-3}$ is kept constant during training.
We train one SAE independently for each studied layer of each module, on the activations of a subset of the DocLayNet training split, 
in order to get layer-specific concept extractors. \\

\textbf{II) Layout Concept Search.} A visual token may encodes properties unrelated to its layout class (\eg textual content, appearance). Consequently, many latents are likely not specific to a layout class. Thus, for each class $c \in \Omega$, with $\Omega$ the set of evaluated layout classes (Background excluded, as well as Formula for DocLayNet), we search for the smallest set of latents $\mathcal{J}_c$ ($|\mathcal{J}_c| \leq 3$) whose activation intervention is sufficient to steer the layout probe predictions toward class $c$. It is important to note that such a set may not exist. This search is performed on a validation set, disjoint from the SAE training pages, and the selected sets, factors and references are then kept frozen for the evaluation on the test set (see Supp.~\ref{supp:data}).

\textit{Intervention.} Let $\mathcal{T}_c$ be the tokens of ground-truth class $c$, and $r_{j,c}$ the mean activation of latent $j$ over the tokens of $\mathcal{T}_c$ where it is active, computed on the validation set. Each latent $j \in \mathcal{J}_c$ is clamped to $\alpha\, r_{j,c}$, with $\alpha$ a factor shared by the set, such that $\alpha = 1$ corresponds to its typical activation on $c$. As the SAE decoder is linear, this gives:
\begin{equation}
    \tilde{h}_i = h_i + \sum_{j \in \mathcal{J}_c} (\alpha\, r_{j,c} - z_{ij})\, \mathbf{a}_j,
\end{equation}
with $\mathbf{a}_j$ the $j$-th column of $W_{\mathrm{dec}}$. As the intervention is added to the original hidden state $h_i$ rather than to its SAE reconstruction $\hat{h}_i$, only the latents of $\mathcal{J}_c$ are modified, and the part of $h_i$ not captured by the SAE is kept intact. The steered prediction is then
\begin{equation}
    \tilde{Y}_i = \mathrm{argmax}(\tilde{h}_i\, \mathcal{W}_m^l + b_m^l).
\end{equation}

\textit{Sufficiency criterion.} We evaluate each set of latents using both a targeted and an off-target intervention. For the targeted intervention, only the tokens of $\mathcal{T}_c$ are steered, and we measure the recall $R_c$ as the fraction of $\mathcal{T}_c$ predicted as $c$. In the off-target one, all the other tokens are steered, and we measure the flip rate $F_{q \to c}$ as the fraction of $\mathcal{T}_q$ converted to $c$, and its unweighted mean $\bar{F}_c$ over $q \in \Omega \setminus \{c\}$. We consider a set is sufficient if $R_c \geq 0.9$, $\bar{F}_c \geq 0.8$, and the mean IoU of the other classes after the off-target intervention is below $0.01$. 

\textit{Search.} As an exhaustive search over all the latent combinations is intractable, we divided the search into two phases. First, a causal screening of the whole dictionary, where each latent is clamped alone, and we keep a short list of at most 20 candidates for each class. This preliminary step is achieved using a subset of the validation set (2000 tokens per class). Second, the candidates are evaluated on all the tokens of the validation set, alone, then by pairs and triplets of the 5 best ones, each set with its smallest sufficient factor $\alpha^*_c$. We retain the smallest sufficient set, then the one with the smallest $\alpha^*_c$. If no set is sufficient, we keep the set with the best score $(R_c + \bar{F}_c)/2$, which is also evaluated, but reported as non-sufficient. Details are provided in Supp.~\ref{supp:search}.

\begin{figure*}[t]
    \centering
    \includegraphics[width=\textwidth]{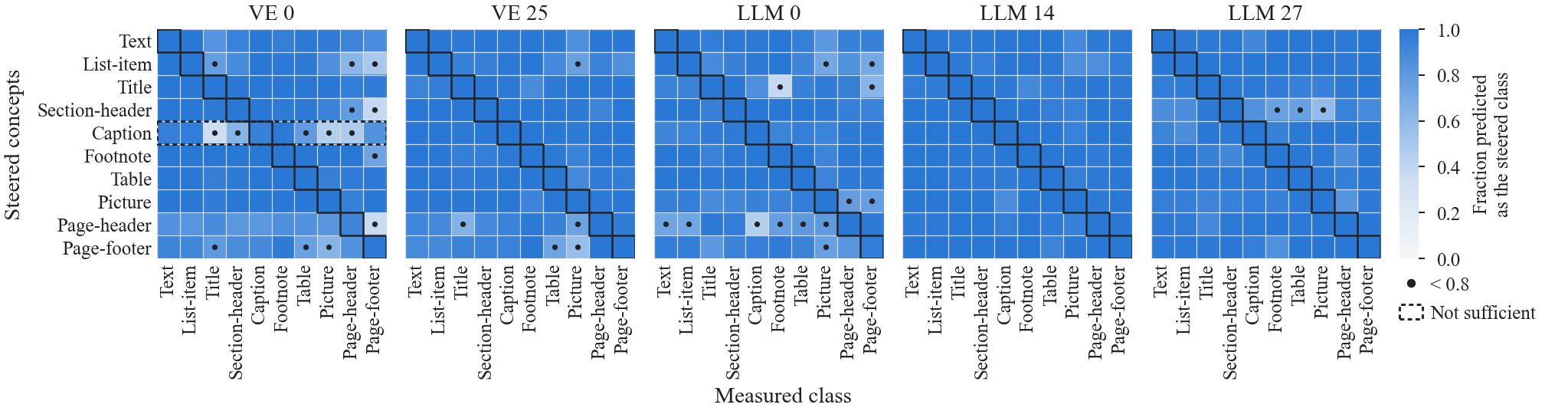}
    \caption{Conversion matrices of the selected latent sets for LLaVA-OneVision on the DocLayNet test set, at the first and last layers of the vision encoder (VE 0, VE 25) and at the first, middle and last layers of the LLM (LLM 0, LLM 14, LLM 27). Row $c$: the set $\mathcal{J}_c$ clamped with its factor $\alpha^*_c$; column $q$: the class of the steered tokens. Each cell gives the fraction of the tokens of $q$ predicted as $c$, i.e., the flip rate $F_{q \to c}$ off the diagonal and the recall $R_c$ on the diagonal. Sets, factors and references are selected on the validation set and kept frozen. Dots mark the cells below $0.8$, and the dashed row marks a set that is not sufficient on the validation set.}
    \label{fig:steering_conversion}
\end{figure*}

\begin{table}[t]
    \centering
    \resizebox{\columnwidth}{!}{%
    \begin{tabular}{lcccccccc}
\toprule
 & \multicolumn{5}{c}{Selected sets} & \multicolumn{3}{c}{Random sets} \\
\cmidrule(lr){2-6} \cmidrule(lr){7-9}
Layer & Suff. & $|\mathcal{J}_c|{=}1$ & $\alpha^*_c$ & $R_c$ & $\bar{F}_c$ & $\bar{F}_c$ & Suff. & $p{<}0.05$ \\
\midrule
VE 0 & 9/10 & 6/10 & 10.6 & 0.983 & 0.895 & 0.101 & 9/500 & 9/10 \\
VE 25 & 10/10 & 8/10 & 11.1 & 0.999 & 0.955 & 0.116 & 10/500 & 9/10 \\
LLM 0 & 10/10 & 6/10 & 10.4 & 0.995 & 0.917 & 0.083 & 5/500 & 10/10 \\
LLM 14 & 10/10 & 10/10 & 6.2 & 1.000 & 0.982 & 0.095 & 12/500 & 9/10 \\
LLM 27 & 10/10 & 9/10 & 8.2 & 0.999 & 0.960 & 0.080 & 6/500 & 10/10 \\
\bottomrule
\end{tabular}
    }
        \caption{Results on LLaVA-OneVision. Selected sets: classes with a sufficient set (Suff.), classes steered by a single latent ($|\mathcal{J}_c|{=}1$) and median factor ($\alpha^*_c$) on the validation set; mean recall ($R_c$) and flip rate ($\bar{F}_c$) on the test set. Random sets: mean flip rate on the test set, sufficient sets out of 500 on the validation set, and classes where the selected set beats the random sets ($p{<}0.05$).}
        \label{tab:steering_summary}

\end{table}

\textbf{Results.} All our results are reported on the test set. We apply this study to LLaVA-OneVision on DocLayNet, at the first and last layers of the vision encoder (VE 0, VE 25) and at the first, middle and last layers of the LLM (LLM 0, LLM 14, LLM 27), for 10 layout classes. As a control, we draw for each class 50 random sets of the same size among the latents active on the class, and give them a factor with the same search as the selected sets. Results are reported in Fig.~\ref{fig:steering_conversion} and Tab.~\ref{tab:steering_summary}.

On the validation set, a sufficient set is found for 49 of the 50 (class, layer) pairs, the only exception being Caption at VE 0. Moreover, a single latent is sufficient for 39 of them.

On the test set, the selected sets reach a mean recall $R_c$ above 0.98 at every layer and a mean flip rate $\bar{F}_c$ between 0.895 (VE 0) and 0.982 (LLM 14). Thus, clamping the latents of a class converts most of the tokens of the other classes to this class (Fig.~\ref{fig:steering_conversion}). Only 36 of the 450 off-diagonal cells are below 0.8, mostly at VE 0 (15) and LLM 0 (13), and none at LLM 14. Interestingly, sufficient sets are also found for 9 of the 10 classes at VE 0, where the probing evaluation shows a weak signal for the logical classes (Fig.~\ref{fig:geo_logic_layout_doclaynet}): although these classes are poorly decoded from the original tokens, a few latents are sufficient to make the probe predict them. However, this does not show that this information is used by the model at this stage. It is important to note that the flip rate averaged across classes at each layer changes by at most 0.004 between the validation and the test sets (see Supp.~\ref{supp:results} for the detailed results).

In contrast, the random sets reach a mean flip rate between 0.080 and 0.116, and only 5 to 12 of the 500 random sets of each layer are sufficient on the validation set. Consequently, the selected set beats the random sets ($p<0.05$) for 9 or 10 of the 10 classes at each layer.

The selected factors are high, with a median $\alpha^*_c$ between 6.2 and 11.1 depending on the layer. Thus, the latents are clamped well above their typical activation on the class. However, as the random sets are given a factor with the same search, a large factor alone does not produce these conversions (see Supp.~\ref{supp:results}).

PaliGemma and DIVE-Doc show the same trends at the LLM, projector and last vision encoder layers, while the first vision encoder layers are weaker, in particular the first Swin stages of DIVE-Doc (see Supp.~\ref{supp:models}).

Overall, these results identify small sets of SAE latents whose activation interventions consistently steer layout probe predictions toward specific layout classes, substantially outperforming interventions on randomly selected latent sets. These findings suggest a functional association between selected latent features and semantic layout information within visual token representations.

%%%%%%%%% CONCLUSION

\section{Conclusion}
In this work, we investigated whether modern VLMs have a layout signal in their visual token representations, how this signal evolves through their modules, and which priors it relies on. Using linear probes trained on the frozen hidden states of each layers among three VLMs (PaliGemma, LLaVA-OneVision and DIVE-Doc), we showed that a class-wise layout signal is linearly decodable at the visual token level, on both DocLayNet and PubLayNet.

The dynamics of this signal follow the same dichotomy in the three models. Geometric classes (\eg Table, Picture) emerge from the first vision encoder layers, whereas most logical classes (\eg Title, Caption) remain close to the reference level in the vision encoder and the multimodal projector, and reach their peak in the LLM middle layers. Logical classes with consistent visual and spatial templates (\eg Page-header, Section-header) are an exception and peak in the vision encoder. This progression recalls traditional pipelines, where geometric blocks are first detected and then refined into logical components.

Our perturbation analysis reveals distinct sensitivities across layout categories. Geometric layout signals are more affected by patch shuffling than by Gaussian blurring, while remaining partially decodable under both perturbations. In contrast, logical layout signals exhibit a strong sensitivity to the disruption of spatial organization, and their emergence in intermediate LLM layers is substantially attenuated when fine-grained visual details are removed.

Finally, our complementary SAE-based analysis identifies small sets of latent features whose activation interventions are sufficient to steer decoded layout predictions toward specific semantic classes. These findings provide a foundation for future investigations into layout-level interventions in VLMs.

Thus, we showed here than visual tokens contain layout information, without the guidance of prompt context and even since the first vision encoder layers for some layout signals. We hope this will lead to further research to study their internal representations to better understand how VLM process document and better target architectural improvement.
\section{Limitations and Future Work}
\textbf{Probing.} Linear probing measures whether layout information is linearly accessible in the hidden states, not whether the model uses it to produce its outputs. Moreover, all probes are trained with an empty prompt, so the dynamics of the layout signal under task-specific instructions remain to be studied. Our analysis is also limited to three VLMs of 2.5B to 7B parameters, it could be interesting to study larger scale model as well as lightweight models.

\textbf{Layout latent.} Our additional study demonstrates the sufficiency of selected latent interventions to steer layout probe predictions. However, it does not establish whether these latents naturally encode their associated layout classes, whether they are necessary for layout decodability, or whether VLMs rely on them when performing document understanding tasks.

\textbf{Future work.} Future work will assess the necessity and specificity of the visual latents related to layout signal through ablation, and measure the effect of the interventions on downstream tasks such as document VQA, toward diagnosing and correcting layout-related errors. We also plan to search for interventions closer to the natural activation range of the latents, and to extend the analysis to prompted settings, larger models, and other document datasets.

%%%%%%%%% REFERENCES

{
    \small
    \bibliographystyle{ieeenat_fullname}
    \bibliography{main}

\begin{thebibliography}{39}
\providecommand{\natexlab}[1]{#1}
\providecommand{\url}[1]{\texttt{#1}}
\expandafter\ifx\csname urlstyle\endcsname\relax
  \providecommand{\doi}[1]{doi: #1}\else
  \providecommand{\doi}{doi: \begingroup \urlstyle{rm}\Url}\fi

\bibitem[Alain and Bengio(2016)]{firstprobing}
Guillaume Alain and Yoshua Bengio.
\newblock Understanding intermediate layers using linear classifier probes.
\newblock \emph{arXiv preprint arXiv:1610.01644}, 2016.

\bibitem[Bencharef et~al.(2025)Bencharef, Rahiche, and Cheriet]{ocrf3}
Rayane Bencharef, Abderrahmane Rahiche, and Mohamed Cheriet.
\newblock Dive-doc: Downscaling foundational image visual encoder into hierarchical architecture for docvqa.
\newblock In \emph{Proceedings of the IEEE/CVF International Conference on Computer Vision (ICCV) Workshops}, pages 7606--7615, 2025.

\bibitem[Beyer et~al.(2024)Beyer, Steiner, Pinto, Kolesnikov, Wang, Salz, Neumann, Alabdulmohsin, Tschannen, Bugliarello, et~al.]{paligemma}
Lucas Beyer, Andreas Steiner, Andr{\'e}~Susano Pinto, Alexander Kolesnikov, Xiao Wang, Daniel Salz, Maxim Neumann, Ibrahim Alabdulmohsin, Michael Tschannen, Emanuele Bugliarello, et~al.
\newblock Paligemma: A versatile 3b vlm for transfer.
\newblock \emph{arXiv preprint arXiv:2407.07726}, 2024.

\bibitem[Chandhok et~al.(2025)Chandhok, Fan, Shwartz, Balasubramanian, and Sigal]{thirdprobing}
Shivam Chandhok, Wan-Cyuan Fan, Vered Shwartz, Vineeth~N Balasubramanian, and Leonid Sigal.
\newblock Response wide shut? surprising observations in basic vision language model capabilities.
\newblock In \emph{Proceedings of the 63rd Annual Meeting of the Association for Computational Linguistics (Volume 1: Long Papers)}, pages 25530--25545, 2025.

\bibitem[Chen et~al.(2024)Chen, Wu, Wang, Su, Chen, Xing, Zhong, Zhang, Zhu, Lu, et~al.]{internvl}
Zhe Chen, Jiannan Wu, Wenhai Wang, Weijie Su, Guo Chen, Sen Xing, Muyan Zhong, Qinglong Zhang, Xizhou Zhu, Lewei Lu, et~al.
\newblock Internvl: Scaling up vision foundation models and aligning for generic visual-linguistic tasks.
\newblock In \emph{Proceedings of the IEEE/CVF conference on computer vision and pattern recognition}, pages 24185--24198, 2024.

\bibitem[Davis et~al.(2022)Davis, Morse, Price, Tensmeyer, Wigington, and Morariu]{ocrf2}
Brian Davis, Bryan Morse, Brian Price, Chris Tensmeyer, Curtis Wigington, and Vlad Morariu.
\newblock End-to-end document recognition and understanding with dessurt.
\newblock In \emph{European Conference on Computer Vision}, pages 280--296. Springer, 2022.

\bibitem[Dosovitskiy et~al.()Dosovitskiy, Beyer, Kolesnikov, Weissenborn, Zhai, Unterthiner, Dehghani, Minderer, Heigold, Gelly, et~al.]{vit}
Alexey Dosovitskiy, Lucas Beyer, Alexander Kolesnikov, Dirk Weissenborn, Xiaohua Zhai, Thomas Unterthiner, Mostafa Dehghani, Matthias Minderer, Georg Heigold, Sylvain Gelly, et~al.
\newblock An image is worth 16x16 words: Transformers for image recognition at scale.
\newblock In \emph{International Conference on Learning Representations}.

\bibitem[Fel(2025)]{fel2025overcomplete}
Thomas Fel.
\newblock {Overcomplete}: Handling dead codes in sparse autoencoders.
\newblock \url{https://kempnerinstitute.github.io/overcomplete/saes/dead_codes/}, 2025.
\newblock Online documentation, accessed November 29, 2026.

\bibitem[Fel et~al.(2023)Fel, Boutin, B{\'e}thune, Cad{\`e}ne, Moayeri, And{\'e}ol, Chalvidal, and Serre]{fel2023holistic}
Thomas Fel, Victor Boutin, Louis B{\'e}thune, R{\'e}mi Cad{\`e}ne, Mazda Moayeri, L{\'e}o And{\'e}ol, Mathieu Chalvidal, and Thomas Serre.
\newblock A holistic approach to unifying automatic concept extraction and concept importance estimation.
\newblock \emph{Advances in Neural Information Processing Systems}, 36:\penalty0 54805--54818, 2023.

\bibitem[Gao et~al.(2025)Gao, Dupr{\'e}~la Tour, Tillman, Goh, Troll, Radford, Sutskever, Leike, and Wu]{gao2025scaling}
Leo Gao, Tom Dupr{\'e}~la Tour, Henk Tillman, Gabriel Goh, Rajan Troll, Alec Radford, Ilya Sutskever, Jan Leike, and Jeffrey Wu.
\newblock Scaling and evaluating sparse autoencoders.
\newblock In \emph{International Conference on Learning Representations}, 2025.

\bibitem[Garz et~al.(2011)Garz, Sablatnig, and Diem]{garz2011layout}
Angelika Garz, Robert Sablatnig, and Markus Diem.
\newblock Layout analysis for historical manuscripts using sift features.
\newblock In \emph{2011 International Conference on Document Analysis and Recognition}, pages 508--512. IEEE, 2011.

\bibitem[Haralick(1994)]{geo_logic_lay_def}
Haralick.
\newblock Document image understanding: Geometric and logical layout.
\newblock In \emph{1994 Proceedings of IEEE Conference on Computer Vision and Pattern Recognition}, pages 385--390. IEEE, 1994.

\bibitem[Huang et~al.(2022)Huang, Lv, Cui, Lu, and Wei]{ocr3}
Yupan Huang, Tengchao Lv, Lei Cui, Yutong Lu, and Furu Wei.
\newblock Layoutlmv3: Pre-training for document ai with unified text and image masking.
\newblock In \emph{Proceedings of the 30th ACM international conference on multimedia}, pages 4083--4091, 2022.

\bibitem[Kawasaki et~al.(2026)Kawasaki, Tanaka, and Nishida]{secondprobing}
Haruka Kawasaki, Ryota Tanaka, and Kyosuke Nishida.
\newblock Responses fall short of understanding: Revealing the gap between internal representations and responses in visual document understanding.
\newblock \emph{arXiv preprint arXiv:2604.04411}, 2026.

\bibitem[Kim et~al.(2022)Kim, Hong, Yim, Nam, Park, Yim, Hwang, Yun, Han, and Park]{ocrf1}
Geewook Kim, Teakgyu Hong, Moonbin Yim, JeongYeon Nam, Jinyoung Park, Jinyeong Yim, Wonseok Hwang, Sangdoo Yun, Dongyoon Han, and Seunghyun Park.
\newblock Ocr-free document understanding transformer.
\newblock In \emph{European Conference on Computer Vision}, pages 498--517. Springer, 2022.

\bibitem[Li et~al.(2024)Li, Zhang, Guo, Zhang, Li, Zhang, Zhang, Li, Liu, and Li]{llavaonevision}
Bo Li, Yuanhan Zhang, Dong Guo, Renrui Zhang, Feng Li, Hao Zhang, Kaichen Zhang, Yanwei Li, Ziwei Liu, and Chunyuan Li.
\newblock Llava-onevision: Easy visual task transfer, 2024.

\bibitem[Liao et~al.(2025)Liao, Wang, Li, Wang, Huang, and Jin]{ocr_layout3}
Wenhui Liao, Jiapeng Wang, Hongliang Li, Chengyu Wang, Jun Huang, and Lianwen Jin.
\newblock Doclayllm: An efficient multi-modal extension of large language models for text-rich document understanding.
\newblock In \emph{Proceedings of the IEEE/CVF Conference on Computer Vision and Pattern Recognition}, pages 4038--4049, 2025.

\bibitem[Lim et~al.(2025)Lim, Choi, Choo, and Schneider]{lim2025sparse}
Hyesu Lim, Jinho Choi, Jaegul Choo, and Steffen Schneider.
\newblock Sparse autoencoders reveal selective remapping of visual concepts during adaptation.
\newblock In \emph{International Conference on Learning Representations}, pages 24444--24469, 2025.

\bibitem[Liu et~al.(2023)Liu, Li, Wu, and Lee]{llava}
Haotian Liu, Chunyuan Li, Qingyang Wu, and Yong~Jae Lee.
\newblock Visual instruction tuning.
\newblock \emph{Advances in neural information processing systems}, 36:\penalty0 34892--34916, 2023.

\bibitem[Liu et~al.(2021)Liu, Lin, Cao, Hu, Wei, Zhang, Lin, and Guo]{swin}
Ze Liu, Yutong Lin, Yue Cao, Han Hu, Yixuan Wei, Zheng Zhang, Stephen Lin, and Baining Guo.
\newblock Swin transformer: Hierarchical vision transformer using shifted windows.
\newblock In \emph{2021 IEEE/CVF international conference on computer vision (ICCV)}, pages 9992--10002. Ieee, 2021.

\bibitem[Luo et~al.(2024)Luo, Shen, Zhu, Zheng, Yu, and Yao]{ocr_layout2}
Chuwei Luo, Yufan Shen, Zhaoqing Zhu, Qi Zheng, Zhi Yu, and Cong Yao.
\newblock Layoutllm: Layout instruction tuning with large language models for document understanding.
\newblock In \emph{Proceedings of the IEEE/CVF conference on computer vision and pattern recognition}, pages 15630--15640, 2024.

\bibitem[Makhzani and Frey(2014)]{makhzani2014ksparse}
Alireza Makhzani and Brendan Frey.
\newblock k-sparse autoencoders.
\newblock In \emph{International Conference on Learning Representations (ICLR)}, 2014.

\bibitem[Mathew et~al.(2021)Mathew, Karatzas, and Jawahar]{docvqa_dataset}
Minesh Mathew, Dimosthenis Karatzas, and CV Jawahar.
\newblock Docvqa: A dataset for vqa on document images.
\newblock In \emph{Proceedings of the IEEE/CVF winter conference on applications of computer vision}, pages 2200--2209, 2021.

\bibitem[Milletari et~al.(2016)Milletari, Navab, and Ahmadi]{diceloss}
Fausto Milletari, Nassir Navab, and Seyed-Ahmad Ahmadi.
\newblock V-net: Fully convolutional neural networks for volumetric medical image segmentation.
\newblock In \emph{2016 fourth international conference on 3D vision (3DV)}, pages 565--571. Ieee, 2016.

\bibitem[Neo et~al.(2025)Neo, Ong, Torr, Geva, Krueger, and Barez]{neo2025interpreting}
Clement Neo, Luke Ong, Philip Torr, Mor Geva, David Krueger, and Fazl Barez.
\newblock Towards interpreting visual information processing in vision-language models.
\newblock In \emph{International Conference on Learning Representations (ICLR)}, 2025.

\bibitem[O'Gorman(1993)]{dla_foundation_task}
Lawrence O'Gorman.
\newblock The document spectrum for page layout analysis.
\newblock \emph{IEEE Transactions on pattern analysis and machine intelligence}, 15\penalty0 (11):\penalty0 1162--1173, 1993.

\bibitem[Pfitzmann et~al.(2022)Pfitzmann, Auer, Dolfi, Nassar, and Staar]{doclaynet}
Birgit Pfitzmann, Christoph Auer, Michele Dolfi, Ahmed~S Nassar, and Peter Staar.
\newblock Doclaynet: A large human-annotated dataset for document-layout segmentation.
\newblock In \emph{Proceedings of the 28th ACM SIGKDD conference on knowledge discovery and data mining}, pages 3743--3751, 2022.

\bibitem[Powalski et~al.(2021)Powalski, Borchmann, Jurkiewicz, Dwojak, Pietruszka, and Pa{\l}ka]{ocr1}
Rafa{\l} Powalski, {\L}ukasz Borchmann, Dawid Jurkiewicz, Tomasz Dwojak, Micha{\l} Pietruszka, and Gabriela Pa{\l}ka.
\newblock Going full-tilt boogie on document understanding with text-image-layout transformer.
\newblock In \emph{Document Analysis and Recognition--ICDAR 2021: 16th International Conference, Lausanne, Switzerland, September 5--10, 2021, Proceedings, Part II 16}, pages 732--747. Springer, 2021.

\bibitem[Radford et~al.(2021)Radford, Kim, Hallacy, Ramesh, Goh, Agarwal, Sastry, Askell, Mishkin, Clark, et~al.]{clip}
Alec Radford, Jong~Wook Kim, Chris Hallacy, Aditya Ramesh, Gabriel Goh, Sandhini Agarwal, Girish Sastry, Amanda Askell, Pamela Mishkin, Jack Clark, et~al.
\newblock Learning transferable visual models from natural language supervision.
\newblock In \emph{International conference on machine learning}, pages 8748--8763. PmLR, 2021.

\bibitem[Tang et~al.(2023)Tang, Yang, Wang, Fang, Liu, Zhu, Zeng, Zhang, and Bansal]{ocr_layout1}
Zineng Tang, Ziyi Yang, Guoxin Wang, Yuwei Fang, Yang Liu, Chenguang Zhu, Michael Zeng, Cha Zhang, and Mohit Bansal.
\newblock Unifying vision, text, and layout for universal document processing.
\newblock In \emph{Proceedings of the IEEE/CVF conference on computer vision and pattern recognition}, pages 19254--19264, 2023.

\bibitem[Tartaglini et~al.(2025)Tartaglini, Grant, Wurgaft, Potts, and Fan]{tartaglini2025diagnosing}
Alexa~R Tartaglini, Satchel Grant, Daniel Wurgaft, Christopher Potts, and Judith~E Fan.
\newblock Diagnosing bottlenecks in data visualization understanding by vision-language models.
\newblock \emph{arXiv preprint arXiv:2510.21740}, 2025.

\bibitem[Tsujimoto and Asada(1990)]{old_pipeline}
Shuichi Tsujimoto and Haruo Asada.
\newblock Understanding multi-articled documents.
\newblock In \emph{[1990] Proceedings. 10th International Conference on Pattern Recognition}, pages 551--556. IEEE, 1990.

\bibitem[Wu et~al.(2026)Wu, Kim, and Akata]{wu2026dropoff}
Boyong Wu, Sanghwan Kim, and Zeynep Akata.
\newblock From drop-off to recovery: a mechanistic analysis of segmentation in mllms.
\newblock In \emph{European Conference on Computer Vision}, pages 323--341. Springer, 2026.

\bibitem[Xu et~al.(2021)Xu, Xu, Lv, Cui, Wei, Wang, Lu, Florencio, Zhang, Che, and Zhou]{layoutlmv2}
Yang Xu, Yiheng Xu, Tengchao Lv, Lei Cui, Furu Wei, Guoxin Wang, Yijuan Lu, Dinei Florencio, Cha Zhang, Wanxiang Che, and Lidong Zhou.
\newblock Layoutlmv2: Multi-modal pre-training for visually-rich document understanding.
\newblock In \emph{Proceedings of the 59th Annual Meeting of the Association for Computational Linguistics and the 11th International Joint Conference on Natural Language Processing (Volume 1: Long Papers)}, pages 2579--2591, 2021.

\bibitem[Yang et~al.(2024)Yang, Yang, Hui, Zheng, Yu, Zhou, Li, Li, Liu, Huang, Dong, Wei, Lin, Tang, Wang, Yang, Tu, Zhang, Ma, Yang, Xu, Zhou, Bai, He, Lin, Dang, Lu, Chen, Yang, Li, Xue, Ni, Zhang, Wang, Peng, Men, Gao, Lin, Wang, Bai, Tan, Zhu, Li, Liu, Ge, Deng, Zhou, Ren, Zhang, Wei, Ren, Liu, Fan, Yao, Zhang, Wan, Chu, Liu, Cui, Zhang, Guo, and Fan]{qwen2technicalreport}
An Yang, Baosong Yang, Binyuan Hui, Bo Zheng, Bowen Yu, Chang Zhou, Chengpeng Li, Chengyuan Li, Dayiheng Liu, Fei Huang, Guanting Dong, Haoran Wei, Huan Lin, Jialong Tang, Jialin Wang, Jian Yang, Jianhong Tu, Jianwei Zhang, Jianxin Ma, Jianxin Yang, Jin Xu, Jingren Zhou, Jinze Bai, Jinzheng He, Junyang Lin, Kai Dang, Keming Lu, Keqin Chen, Kexin Yang, Mei Li, Mingfeng Xue, Na Ni, Pei Zhang, Peng Wang, Ru Peng, Rui Men, Ruize Gao, Runji Lin, Shijie Wang, Shuai Bai, Sinan Tan, Tianhang Zhu, Tianhao Li, Tianyu Liu, Wenbin Ge, Xiaodong Deng, Xiaohuan Zhou, Xingzhang Ren, Xinyu Zhang, Xipin Wei, Xuancheng Ren, Xuejing Liu, Yang Fan, Yang Yao, Yichang Zhang, Yu Wan, Yunfei Chu, Yuqiong Liu, Zeyu Cui, Zhenru Zhang, Zhifang Guo, and Zhihao Fan.
\newblock Qwen2 technical report, 2024.

\bibitem[Yoshida et~al.(2026)Yoshida, Kudo, Aoki, Tanaka, Saito, Sakaguchi, and Inui]{diagram_probing_2026}
Haruto Yoshida, Keito Kudo, Yoichi Aoki, Ryota Tanaka, Itsumi Saito, Keisuke Sakaguchi, and Kentaro Inui.
\newblock Signals are present, predictions fail: Probing diagram representations in large vision-language models.
\newblock In \emph{Proceedings of the 2026 Conference on Empirical Methods in Natural Language Processing}, pages 61160--61197, 2026.

\bibitem[Zhai et~al.(2023)Zhai, Mustafa, Kolesnikov, and Beyer]{siglip}
Xiaohua Zhai, Basil Mustafa, Alexander Kolesnikov, and Lucas Beyer.
\newblock Sigmoid loss for language image pre-training.
\newblock In \emph{Proceedings of the IEEE/CVF international conference on computer vision}, pages 11975--11986, 2023.

\bibitem[Zhang et~al.(2025)Zhang, Shen, Li, and Liu]{zhang2025saeinterpret}
Kaichen Zhang, Yifei Shen, Bo Li, and Ziwei Liu.
\newblock Large multi-modal models can interpret features in large multi-modal models.
\newblock In \emph{Proceedings of the IEEE/CVF International Conference on Computer Vision (ICCV)}, pages 3650--3661, 2025.

\bibitem[Zhong et~al.(2019)Zhong, Tang, and Yepes]{publaynet}
Xu Zhong, Jianbin Tang, and Antonio~Jimeno Yepes.
\newblock Publaynet: largest dataset ever for document layout analysis.
\newblock In \emph{2019 International conference on document analysis and recognition (ICDAR)}, pages 1015--1022. IEEE, 2019.

\end{thebibliography}
}

\clearpage
%%%%%%%%% SUPPLEMENTARY MATERIALS
\title{
    Supplementary Materials
}
\section{Layout Probing of All Classes}
\label{supp:probing}
\begin{figure*}[h]
  \centering
  \begin{subfigure}{0.3\linewidth}\includegraphics[width=\linewidth]{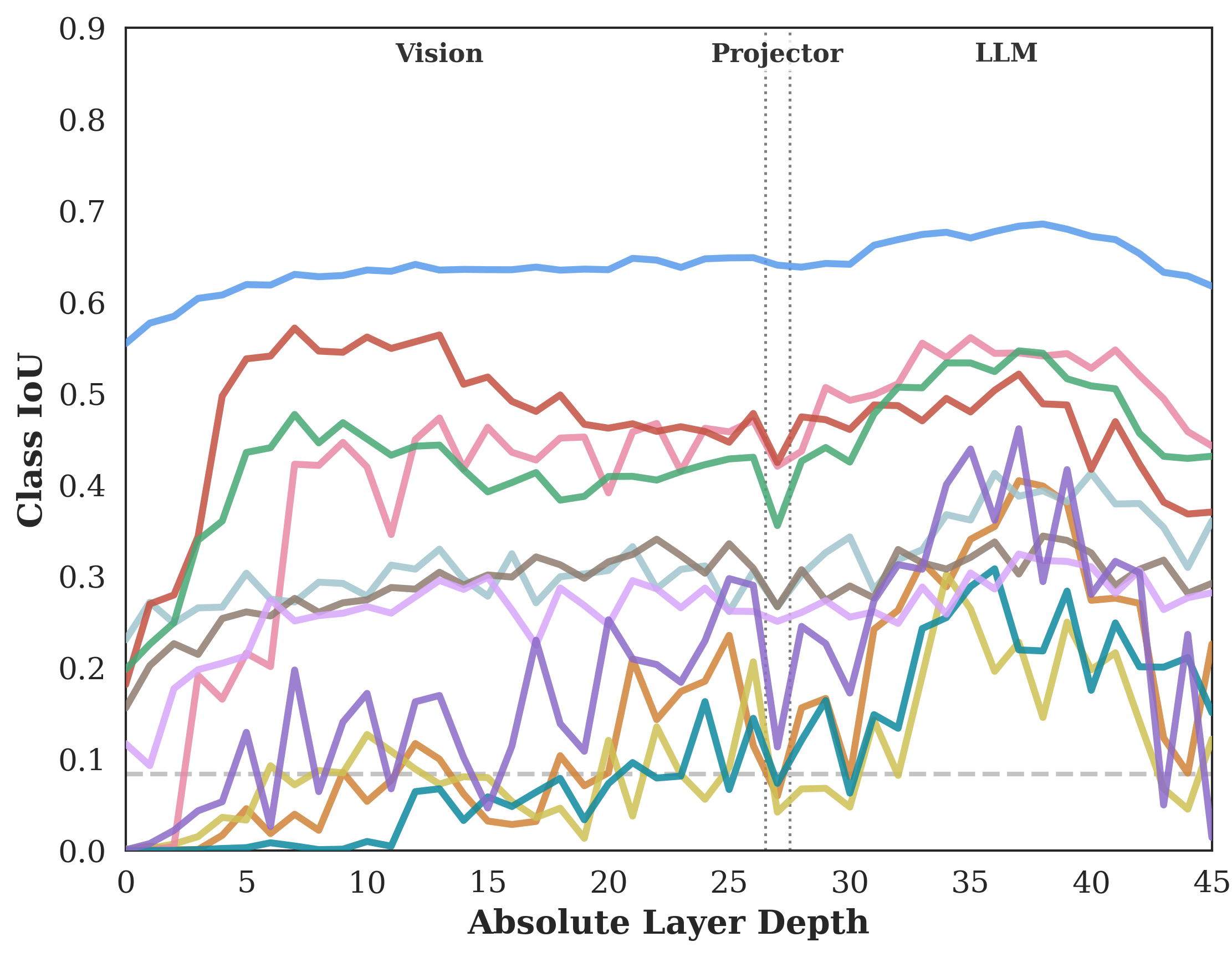}\caption{PaliGemma, DocLayNet}\end{subfigure}\hfill
   \begin{subfigure}{0.3\linewidth}\includegraphics[width=\linewidth]{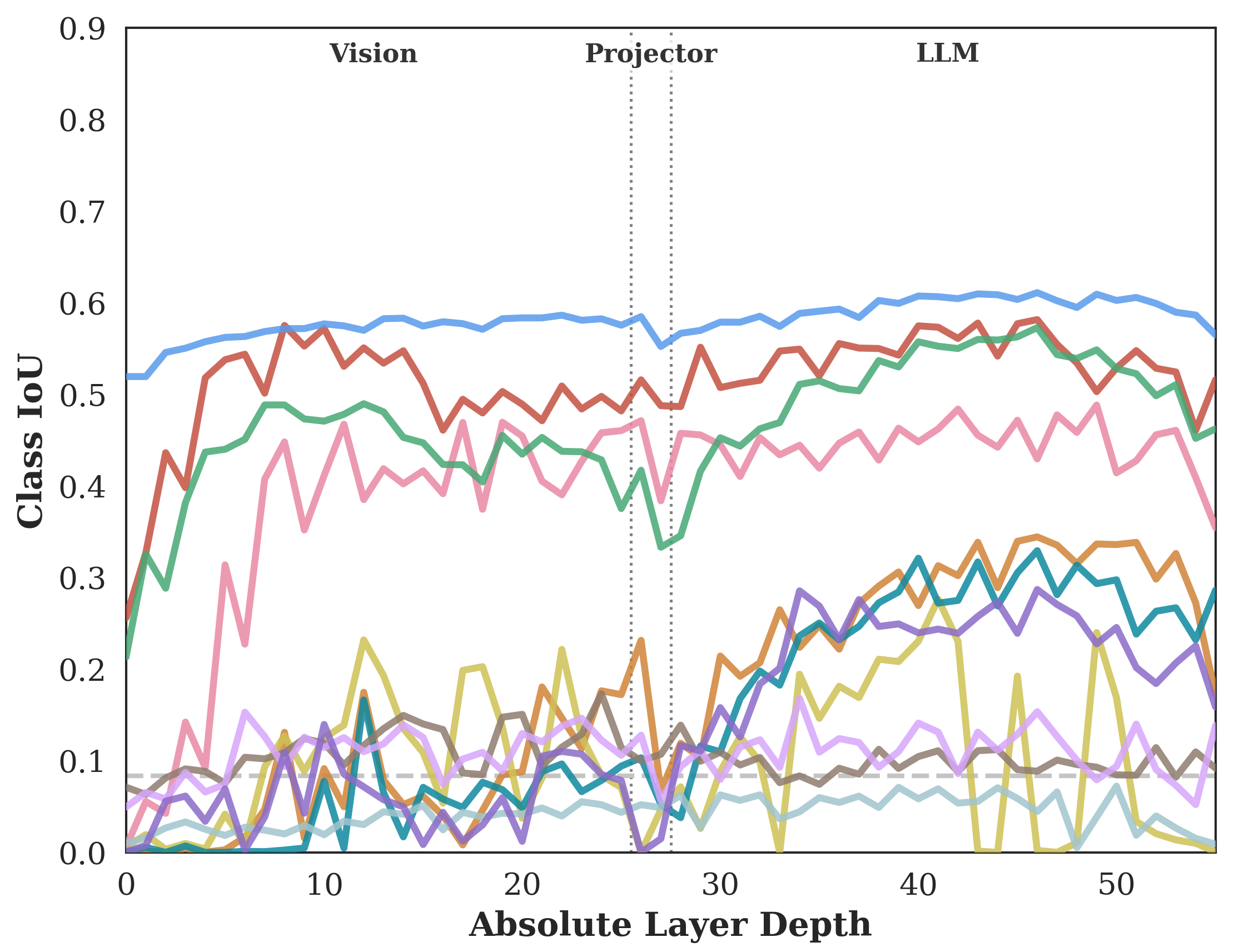}\caption{LLaVA-OneVision, DocLayNet}\end{subfigure}\hfill
   \begin{subfigure}{0.3\linewidth}\includegraphics[width=\linewidth]{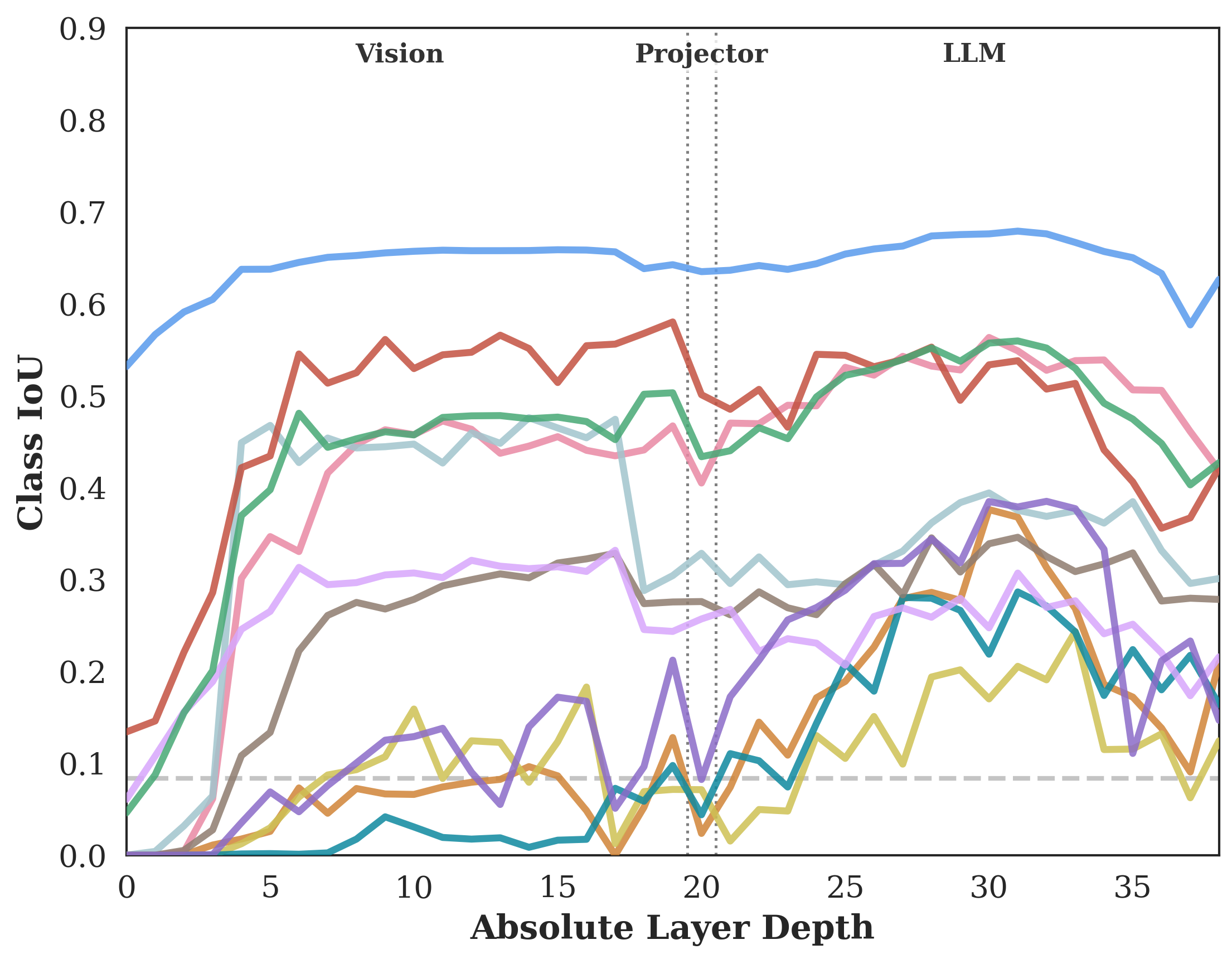}\caption{DIVE-Doc, DocLayNet}\end{subfigure}\\[2pt]
  \begin{subfigure}{0.3\linewidth}\includegraphics[width=\linewidth]{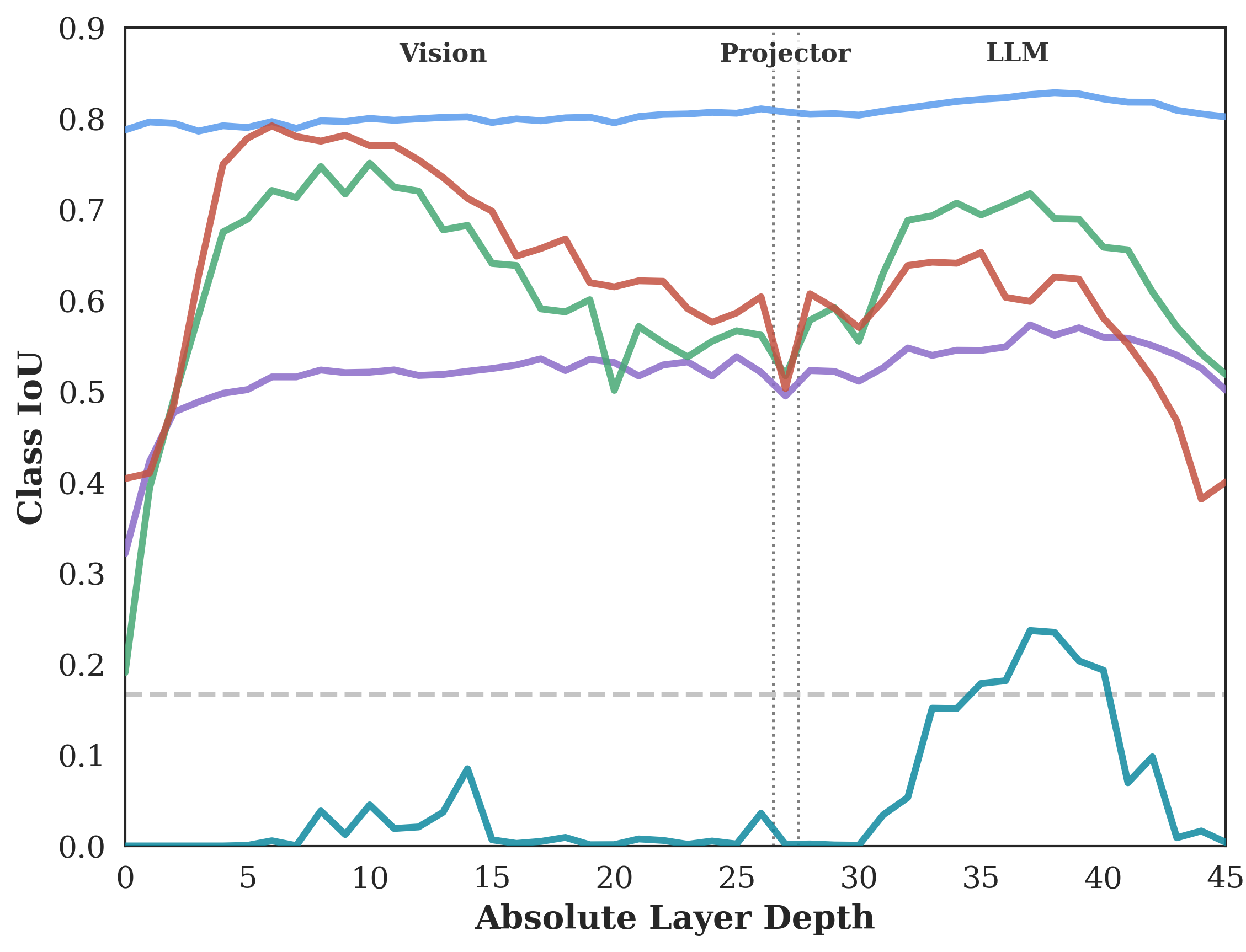}\caption{PaliGemma, PubLayNet}\end{subfigure}\hfill
  \begin{subfigure}{0.3\linewidth}\includegraphics[width=\linewidth]{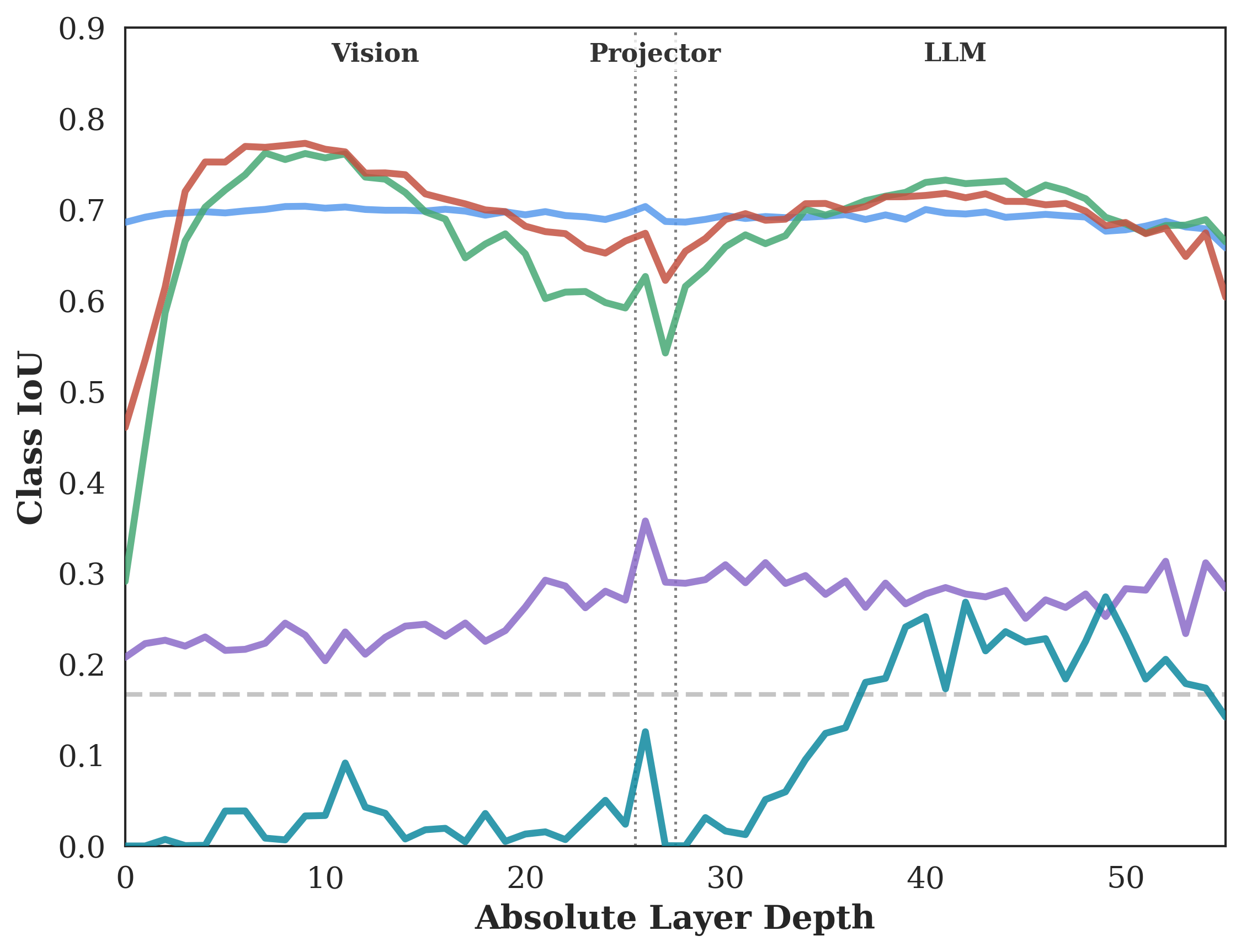}\caption{LLaVA-OneVision, PubLayNet}\end{subfigure}\hfill
  \begin{subfigure}{0.3\linewidth}\includegraphics[width=\linewidth]{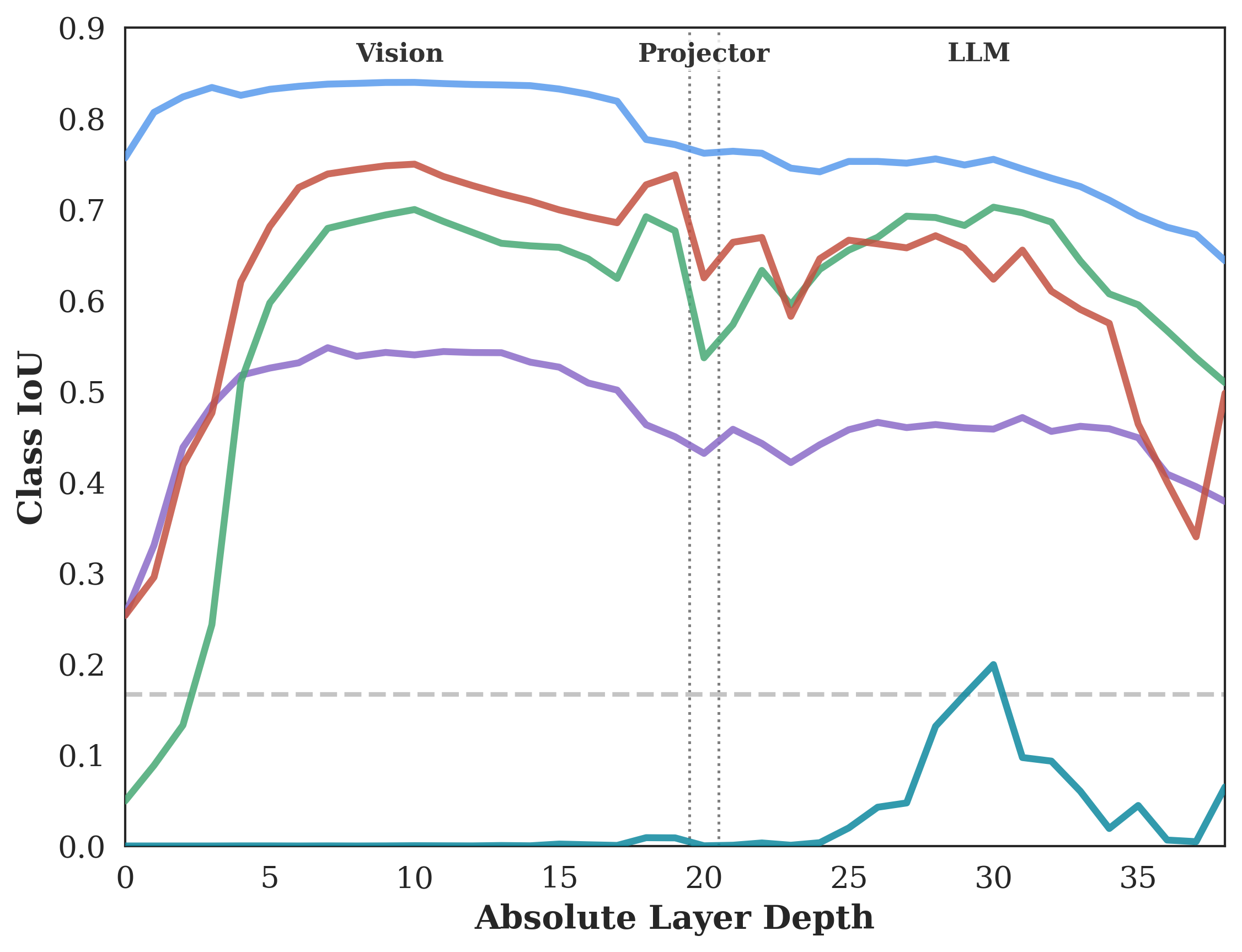}\caption{DIVE-Doc, PubLayNet}\end{subfigure}\\[4pt]
  \begin{subfigure}{\linewidth}\includegraphics[width=\linewidth]{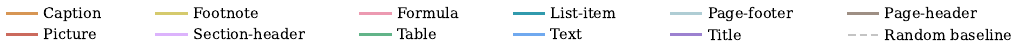}\end{subfigure}
  \caption{Probing IoU of every class across the layers of the three models. PubLayNet classes \textit{List} and \textit{Figure} share the colors of \textit{List-item} and \textit{Picture}. DocLayNet: test split; PubLayNet: validation split.}
  \label{fig:supp_all_classes}
\end{figure*}
\subsection{Layout Signal Dynamics of All Classes}
\label{supp:all_classes}
Figure~\ref{fig:supp_all_classes} shows the IoU of the probe for every class across the layers of the three models, on the test split of DocLayNet and on the validation split of PubLayNet.

\textbf{Geometric classes.} After their rise in the first vision encoder layers, the IoU of \textit{Picture} (\textit{Figure} in PubLayNet) and \textit{Table} decreases in the second half of the vision encoder for PaliGemma and LLaVA-OneVision, then rises again in the LLM. \textit{Formula} also rises in the vision encoder, slightly later than \textit{Table} for PaliGemma and LLaVA-OneVision, and reaches a level close to it. \textit{Text} is above 0.5 from the first layer for the three models.

\textbf{Logical classes.} \textit{Footnote} and \textit{List-item} follow the same dynamics as \textit{Title} and \textit{Caption}. The curves of these four classes are less stable than those of the geometric classes, with large variations between consecutive layers, in particular for \textit{Title} and \textit{Footnote}. On PubLayNet, \textit{List} exceeds the random baseline at a single layer for DIVE-Doc (middle of the LLM).

\textbf{Template classes.} For DIVE-Doc, \textit{Page-footer}, \textit{Section-header} and \textit{Title} in PubLayNet reach their maximum in the vision encoder, and \textit{Page-header} a similar level in the vision encoder and the LLM. These vision encoder levels are all reached in stage 2, where the probe predicts on a $128\times128$ grid, finer than the $64\times64$ grid of stage 3, the projector and the LLM. For PaliGemma, their maximum is in the LLM, and the vision encoder reaches a close level except for \textit{Page-footer}. For LLaVA-OneVision, \textit{Title} in PubLayNet stays above the random baseline, but below the level of the two other models.

\textbf{Architecture-specific variations.} In the three models, most classes drop locally at the projector and recover in the first LLM layers, and most of them decrease in the last LLM layers. For DIVE-Doc, two abrupt changes coincide with transitions between Swin stages. At the first layer of stage 2 (B2.0, \ie block 2, layer 0, with stages numbered from 0), the IoU of \textit{Page-footer}, \textit{Formula}, \textit{Table} and \textit{Picture} jumps (\textit{Table} and \textit{Figure} in PubLayNet). Before this layer, \textit{Page-footer} and \textit{Page-header} stay close to the random baseline. At the first layer of stage 3 (B3.0), \textit{Page-footer}, \textit{Page-header} and \textit{Section-header} drop (\textit{Text} and \textit{Title} in PubLayNet), while \textit{Table} and \textit{Picture} increase (\textit{Table} and \textit{Figure} in PubLayNet). These transitions correspond to the patch merging of the Swin encoder, which halves the side of the token grid on which the probe predicts ($128\times128$ in stage 2, $64\times64$ in stage 3), so that each token covers a four times larger image region. Larger-scale features might favor large components such as \textit{Table} and \textit{Picture}. At stage 3, the coarser grid might also penalize thin boxes such as \textit{Page-footer} or \textit{Section-header}, as the IoU is computed on the mask after interpolating the probe logits. However, the grid alone does not explain these changes, since \textit{Page-footer} jumps at stage 2 although the grid is also halved.

\section{Analysis of the Template Classes}
\label{supp:templates}
In the main paper (Sec.~\ref{section:probing-emergence}), four logical classes do not follow the dynamics of the other logical classes: \textit{Section-header}, \textit{Page-header} and \textit{Page-footer} in DocLayNet, and \textit{Title} in PubLayNet. For PaliGemma and DIVE-Doc, their signal exceeds the random baseline from the first vision encoder layers (Supp.~\ref{supp:all_classes}). This section details the analysis of their layout templates.

\subsection{Box Features and Template Criteria}

\begin{figure*}[h]
  \centering
  \begin{subfigure}{.48\linewidth}
    \centering
    \includegraphics[width=\linewidth]{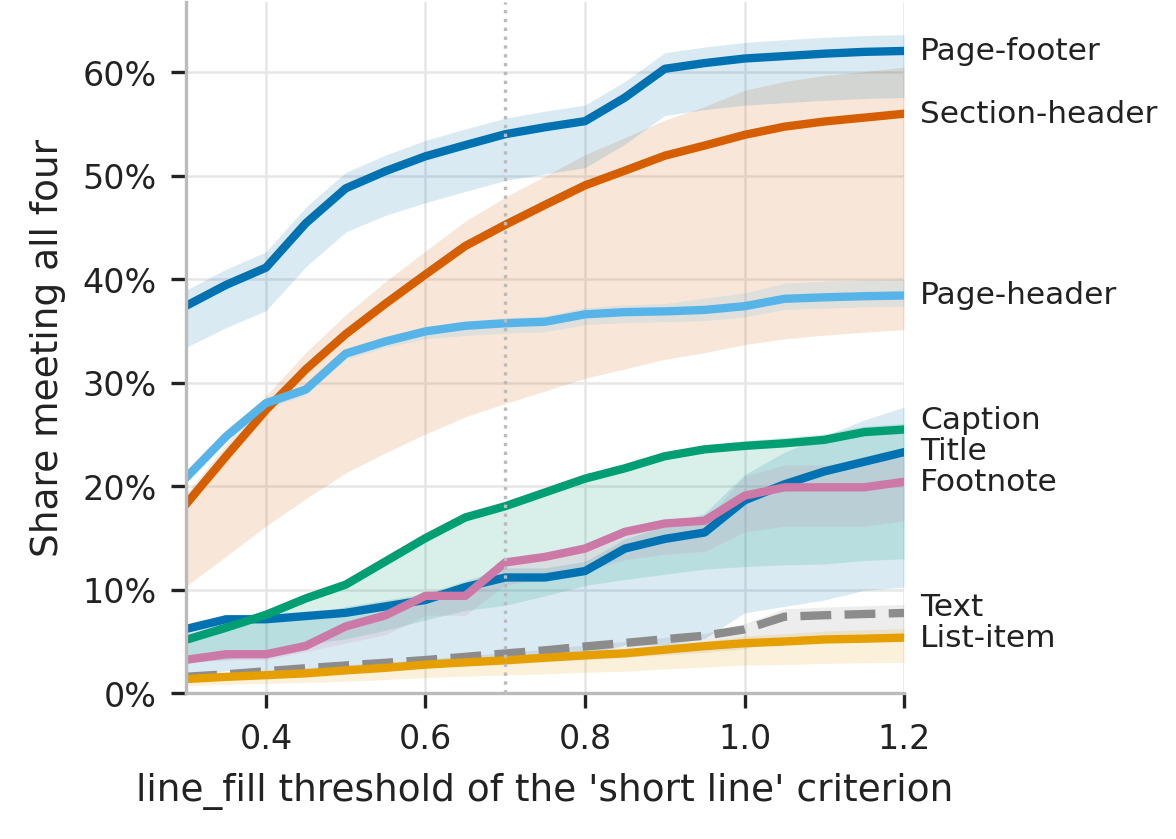}
    \caption{Section template (DocLayNet)}
    \label{fig:supp_sensitivity_section}
  \end{subfigure}
  \begin{subfigure}{.48\linewidth}
    \centering
    \includegraphics[width=\linewidth]{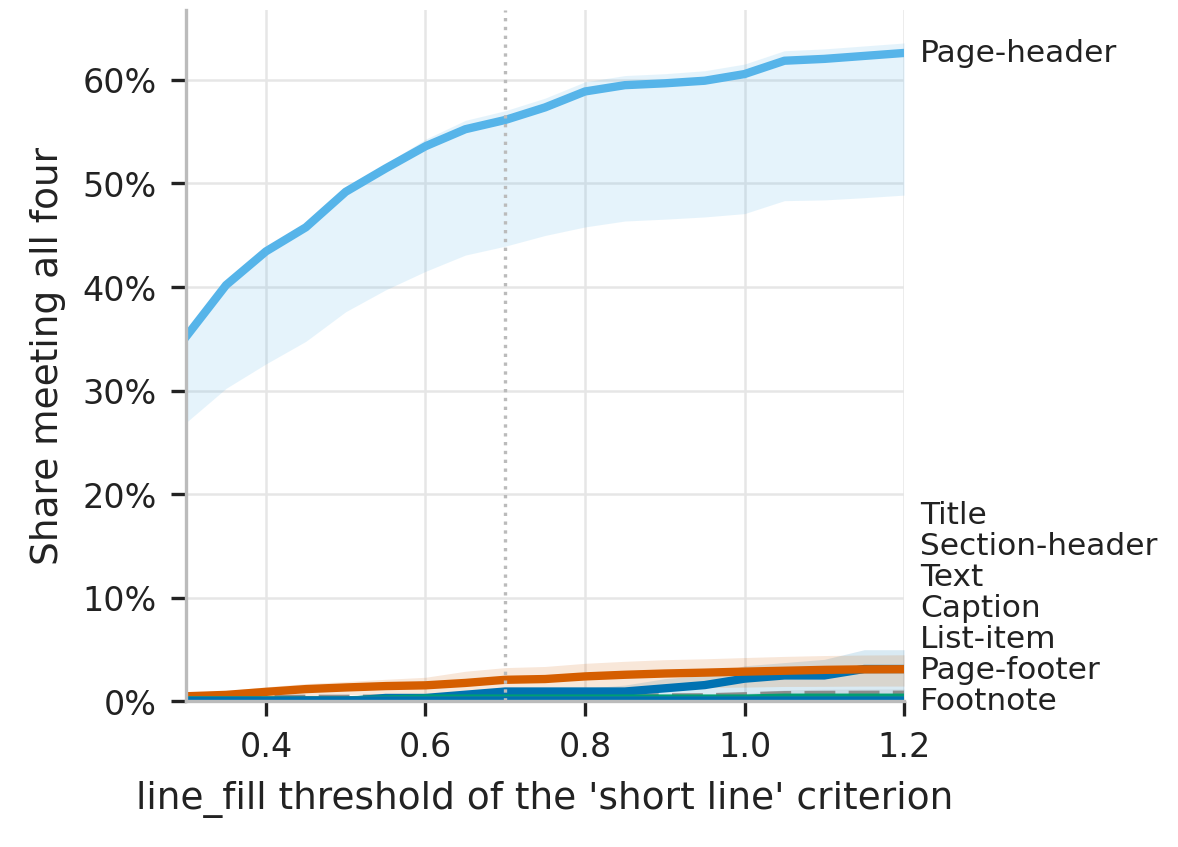}
    \caption{Header template (DocLayNet)}
    \label{fig:supp_sensitivity_header}
  \end{subfigure}
  \begin{subfigure}{.48\linewidth}
    \centering
    \includegraphics[width=\linewidth]{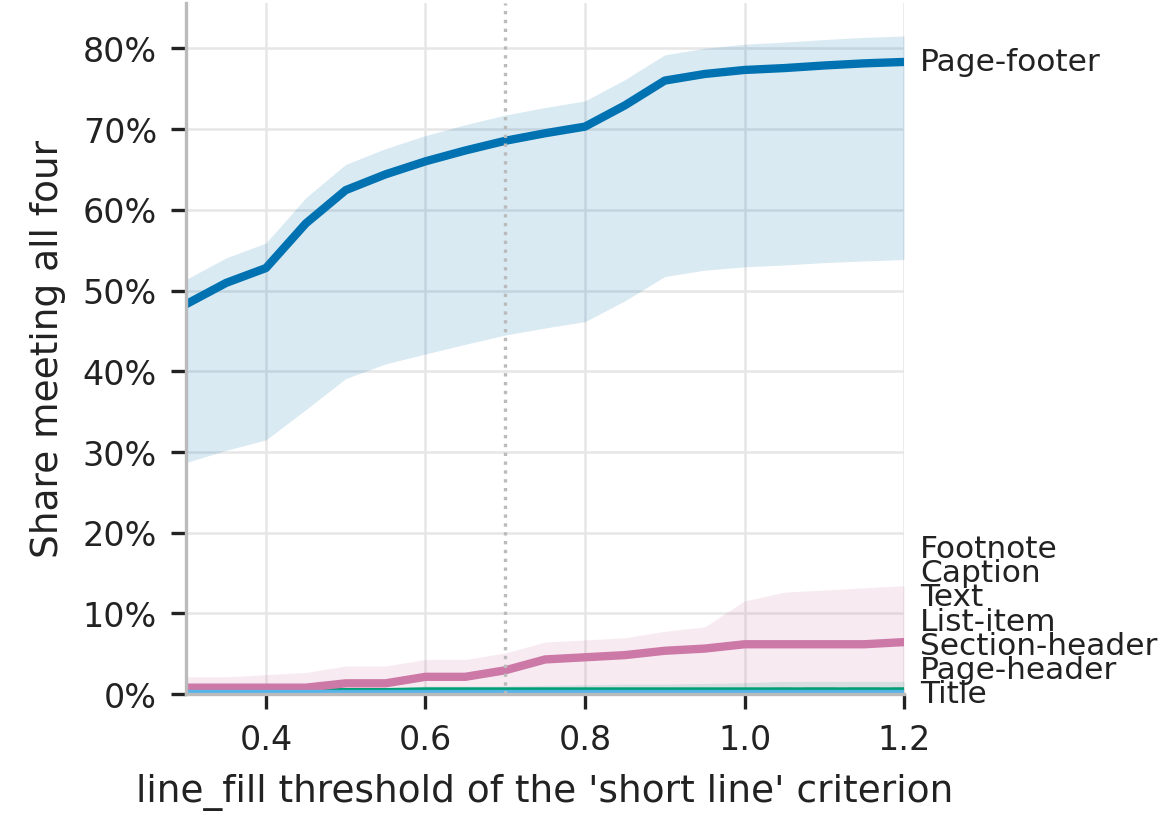}
    \caption{Footer template (DocLayNet)}
    \label{fig:supp_sensitivity_footer}
  \end{subfigure}
  \begin{subfigure}{.48\linewidth}
    \centering
    \includegraphics[width=0.8\linewidth]{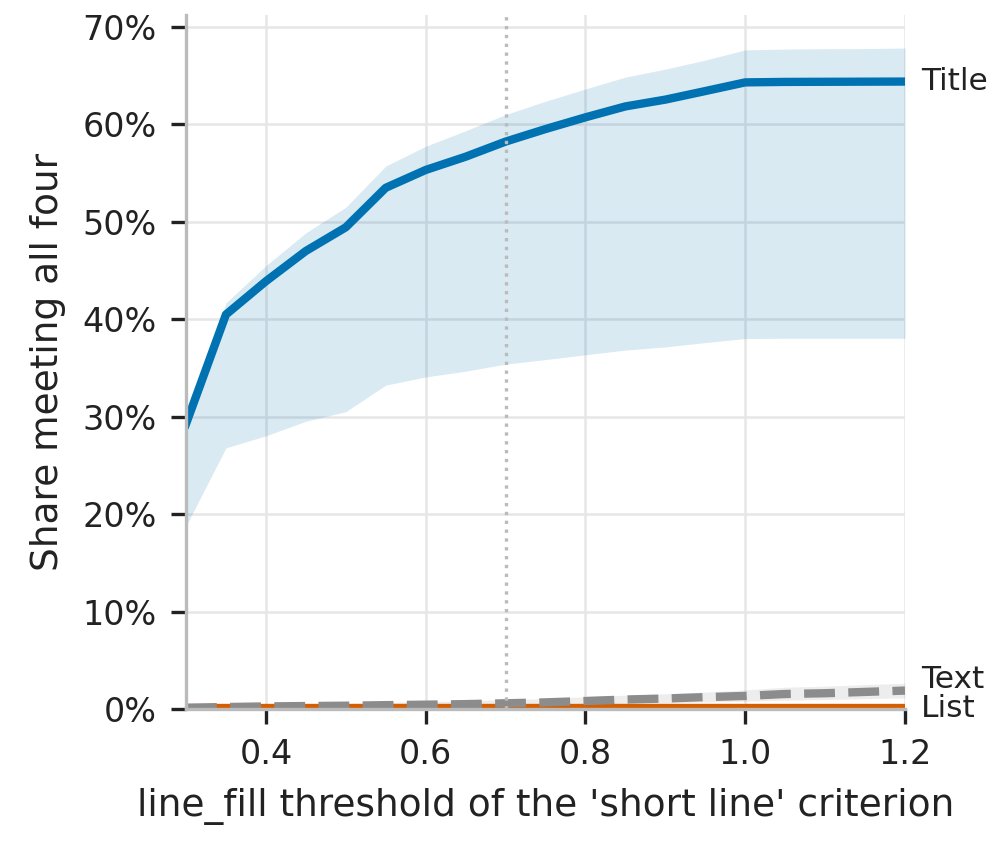}
    \caption{Title template (PubLayNet)}
    \label{fig:supp_sensitivity_title}
  \end{subfigure}
  \caption{\textbf{Sensitivity of the templates to their thresholds.} Share of the boxes of each class meeting the four criteria of the template, as a function of the \textit{line\_fill} threshold of the \textit{short} criterion. Line: the other thresholds at their default values; band: range over the other thresholds of the grid; dotted vertical line: default \textit{line\_fill} threshold (0.7); dashed curve: reference class (\textit{Text}).}
  \label{fig:supp_template_sensitivity}
\end{figure*}

\label{supp:template_criteria}
\textbf{Data.} The features are measured on the annotated boxes of the DocLayNet test split (4,956 pages, 66,513 boxes) and of the PubLayNet validation split (5,000 pages, 53,511 boxes). Only the boxes of pages containing at least one \textit{Text} box are kept, as some features are defined relative to it.

\textbf{Box features.} For each box of height $h$ and width $w$ on a page of height $H$, we measure:
\begin{itemize}
    \item \textit{height\_norm} $= h/H$, the normalized box height, following LayoutLMv2~\cite{layoutlmv2}.
    \item \textit{line\_fill}, the box width divided by the median width of the \textit{Text} boxes of the page. We chose that as an approximation of the column width.
    \item \textit{gap\_above} and \textit{gap\_below}, the white space between the box and its nearest horizontally overlapping neighbour above (respectively below), divided by $H$. It is the page margin when there is no neighbour, and 0 when the boxes overlap. 
    \item \textit{yc}, the normalized vertical center position of the box.
    \item \textit{topmost}, true when no annotated box above overlaps the box horizontally.
    \item \textit{ink\_density}, the fraction of pixels of the box with a gray level below 128.
\end{itemize}

\textbf{Criteria.} The criteria are hand-specified, and their thresholds were fixed a priori, without being tuned on the results (Tab.~\ref{tab:supp_criteria}). The white-space and ink thresholds are relative to the medians of the \textit{Text} class of each dataset, given its inter-line spacing (DocLayNet: 0.0113 above, 0.0128 below; PubLayNet: 0.0099 above, 0.0130 below) and its ink density (PubLayNet: 0.0878). It is important to note that \textit{bold} is an approximation based on the ink density, and not the actual font weight.

\begin{table}[h]
    \centering
    \resizebox{\columnwidth}{!}{%
    \begin{tabular}{ll}
    \toprule
    Criterion & Definition \\
    \midrule
    short & \textit{line\_fill} $< 0.7$ \\
    one line & \textit{height\_norm} $< 0.02$ \\
    asymmetric & \textit{gap\_above} $>$ \textit{gap\_below} \\
    white above & \textit{gap\_above} $>$ median \textit{gap\_above} of \textit{Text} \\
    white below & \textit{gap\_below} $>$ median \textit{gap\_below} of \textit{Text} \\
    isolated & white above and white below \\
    top band & \textit{yc} $< 0.1$ \\
    bottom band & \textit{yc} $> 0.9$ \\
    topmost & no box above overlapping horizontally \\
    bold & \textit{ink\_density} $> 1.5\times$ median \textit{ink\_density} of \textit{Text} \\
    \bottomrule
    \end{tabular}%
    }
    \caption{Criteria of the layout templates.}
    \label{tab:supp_criteria}
\end{table}

\textbf{Templates.} Each template combines four criteria observed for one class:
\begin{itemize}
    \item \textit{Section} (\textit{Section-header}, DocLayNet): short, one line, asymmetric, white above.
    \item \textit{Header} (\textit{Page-header}, DocLayNet): short, top band, topmost, white below. The one-line criterion is not used, as logos and banners make the height of the headers irregular.
    \item \textit{Footer} (\textit{Page-footer}, DocLayNet): short, one line, isolated, bottom band.
    \item \textit{PubLayNet Title} (\textit{Title}, PubLayNet): short, one line, bold, white above.
\end{itemize}
As the templates were defined by inspecting the classes they describe, this analysis is descriptive: it quantifies how consistently each class follows its template, compared to the other classes.

\subsection{Results}
\label{supp:template_results}
Table~\ref{tab:supp_template_results} reports, for each template, the share of the boxes meeting its four criteria.

\begin{table*}[h]
    \centering
    \begin{tabular}{llccc}
    \toprule
    Template & Class & Boxes & 4/4 criteria (\%) & $\geq$3/4 (\%) \\
    \midrule
    \multirow{4}{*}{Section} & \textbf{Section-header} & 8,236 & \textbf{45.3} & \textbf{76.6} \\
     & Page-footer & 3,419 & 54.0 & 91.5 \\
     & Page-header & 2,797 & 35.8 & 78.0 \\
     & Best other class (Caption) & 1,201 & 18.1 & 35.8 \\
    \midrule
    \multirow{2}{*}{Header} & \textbf{Page-header} & 2,797 & \textbf{56.1} & \textbf{95.2} \\
     & Best other class (Section-header) & 8,236 & 2.1 & 10.1 \\
    \midrule
    \multirow{2}{*}{Footer} & \textbf{Page-footer} & 3,419 & \textbf{68.6} & \textbf{98.0} \\
     & Best other class (Footnote) & 372 & 3.0 & 14.2 \\
    \midrule
    \multirow{2}{*}{PubLayNet Title} & \textbf{Title} & 8,313 & \textbf{58.2} & \textbf{78.1} \\
     & Best other class (Text) & 39,255 & 0.6 & 5.8 \\
    \bottomrule
    \end{tabular}%

    \caption{Share of the boxes per template meeting its four criteria and at least three of them. ``Best other class'': class with the highest share meeting the four criteria among the classes not listed above it.}
    \label{tab:supp_template_results}
\end{table*}

The \textit{Header}, \textit{Footer} and \textit{PubLayNet Title} templates are met by 56\% to 69\% of the boxes of their class, against at most 3\% for any other class. However, other classes can meet three of the four criteria: \eg 55\% of the \textit{Page-header} boxes meet at least three criteria of the \textit{Footer} template, and only differ from it by their position at the top of the page. In contrast, the \textit{Section} template is not specific to \textit{Section-header}: it is also met by 54\% of the \textit{Page-footer} and 36\% of the \textit{Page-header} boxes. Thus, it rather describes a property shared by the three logical classes exhibiting substantial decodability within the vision encoder. As discussed in the main paper, we hypothesize that the position of \textit{Page-footer} at the bottom of the page could allow the vision encoder to discriminate it from \textit{Section-header}.

\textbf{Sensitivity to the thresholds.} We recompute the shares over a grid of thresholds: \textit{line\_fill} from 0.3 to 1.2 (step 0.05), \textit{height\_norm} $\in \{0.017, 0.02, 0.025\}$, white-space factor $\in \{1, 1.5\}$, top band $\in \{0.08, 0.1, 0.12\}$, bottom band $\in \{0.85, 0.9, 0.95\}$ and ink factor $\in \{1.25, 1.5, 2\}$, each template varying only the thresholds of its own criteria (114 or 342 settings). Over this grid, the share of \textit{Page-header} meeting its template ranges from 27\% to 64\%, that of \textit{Page-footer} from 29\% to 82\% and that of the PubLayNet \textit{Title} from 19\% to 68\%, and always exceeds the share of every other class by at least 26.8, 28.4 and 18.7 points respectively. The share of \textit{Section-header} ranges from 10\% to 60\% and exceeds the share of every class other than \textit{Page-header} and \textit{Page-footer} by at least 5.5 points (Fig.~\ref{fig:supp_template_sensitivity}).

\section{Additional Study: Layout Concept Steering}
\label{supp:steering}
This section details the additional study of the main paper (Sec.~\ref{sec:add_study}).

\subsection{Data}
\label{supp:data}
We conducted all the experiments of this study on DocLayNet, with three disjoint sets of pages, selected once (seed 0) and shared by the three models:
\begin{itemize}
    \item \textbf{SAE training set}: 3,000 pages of the training split, selected so that each class, \textit{Formula} excepted, covers at least 5,000 patches on a $27 \times 27$ reference grid (the coarsest grid of the three models).
    \item \textbf{Validation set} (concept search): 3000 pages of the validation split, selected with the same constraint.
    \item \textbf{Test set} (evaluation): the whole test split (4999 pages).
\end{itemize}

\textbf{Visual tokens.} For LLaVA-OneVision, we use the $27 \times 27$ visual tokens of the global image (the high-resolution tiles are not used), and for PaliGemma and DIVE-Doc the $64 \times 64$ visual tokens of the page. For the first three Swin stages of DIVE-Doc (grids of $512 \times 512$ to $128 \times 128$), one token is drawn per cell of a $64 \times 64$ grid, so that every module is analysed at the same token density. In all cases, the model processes the whole page, but only the non-background tokens are stored.

\textbf{SAE training data.} Each SAE is trained on 1,008,696 activations drawn uniformly from the non-background visual tokens of the SAE training set, with at least 5,000 activations per class (\textit{Formula} excepted). 

\textbf{Evaluated classes.} The set $\Omega$ contains the 10 layout classes of DocLayNet other than \textit{Formula}: \textit{Caption}, \textit{Footnote}, \textit{List-item}, \textit{Page-footer}, \textit{Page-header}, \textit{Picture}, \textit{Section-header}, \textit{Table}, \textit{Text} and \textit{Title}. \textit{Background} is not a layout class, and its tokens are not extracted. We exclude \textit{Formula}, as we consider that it is mainly defined by the content of the region (mathematical notation) rather than by its role or its shape on the page. For the same reason, it has no minimum number of patches in the page selection.

\subsection{SAE Training}
\label{supp:sae_training}
\textbf{Architecture.} We use the Top-$K$ SAE of the Overcomplete library~\cite{fel2025overcomplete}: an affine encoder, a ReLU followed by the Top-$K$ selection, and a linear decoder without bias. The dictionary size is $n = 8\,d_m$, with $d_m$ the hidden size of the studied module, and $K = 32$ latents are kept per token.

\textbf{Training.} Each SAE is trained for 20 epochs with Adam, a learning rate of $5 \times 10^{-4}$ and batches of 12,000 activations, shuffled at random (seed 0). The loss is the reconstruction error with the reanimation term of the main paper (Sec.~\ref{sec:add_study}), with $\lambda = 10^{-3}$. Table~\ref{tab:supp_sae} gives the dictionary size of each studied layer.

\textbf{Dead latents.} After training, a latent is considered dead when it is not activated on any of the training activations. Table~\ref{tab:supp_sae} reports the share of dead latents of each SAE. Despite the reanimation term, more than half of the dictionary remains dead in four of the 24 SAEs, up to 81\% for the first projector layer of LLaVA-OneVision. In contrast, the smallest dictionaries, those of the first Swin stages of DIVE-Doc (1,024 and 2,048 latents), have no dead latent.

\begin{table}[h]
    \centering
    \resizebox{\columnwidth}{!}{%
    \begin{tabular}{llrrr}
    \toprule
    Model & Layer & $d_m$ & $n$ & Dead latents (\%) \\
    \midrule
    \multirow{8}{*}{LLaVA-OneVision} & VE 0 & 1,152 & 9,216 & 36.8 \\
     & VE 13 & 1,152 & 9,216 & 37.6 \\
     & VE 25 & 1,152 & 9,216 & 12.4 \\
     & MP 1 & 3,584 & 28,672 & 81.5 \\
     & MP 2 & 3,584 & 28,672 & 23.6 \\
     & LLM 0 & 3,584 & 28,672 & 16.8 \\
     & LLM 14 & 3,584 & 28,672 & 3.6 \\
     & LLM 27 & 3,584 & 28,672 & 39.3 \\
    \midrule
    \multirow{7}{*}{PaliGemma} & VE 0 & 1,152 & 9,216 & 32.6  \\
     & VE 13 & 1,152 & 9,216 & 39.0 \\
     & VE 26 & 1,152 & 9,216 & 13.0 \\
     & MP 0 & 2,048 & 16,384 & 53.9 \\
     & LLM 0 & 2,048 & 16,384 & 28.0 \\
     & LLM 9 & 2,048 & 16,384 & 30.9 \\
     & LLM 17 & 2,048 & 16,384 & 41.1 \\
    \midrule
    \multirow{9}{*}{DIVE-Doc} & VE B0.0 & 128 & 1,024 & 0.0 \\
     & VE B0.1 & 128 & 1,024 & 0.0 \\
     & VE B1.1 & 256 & 2,048 & 0.0 \\
     & VE B2.13 & 512 & 4,096 & 52.6 \\
     & VE B3.1 & 1,024 & 8,192 & 0.1 \\
     & MP 0 & 2,048 & 16,384 & 57.0 \\
     & LLM 0 & 2,048 & 16,384 & 33.9 \\
     & LLM 9 & 2,048 & 16,384 & 27.7 \\
     & LLM 17 & 2,048 & 16,384 & 40.0 \\
    \bottomrule
    \end{tabular}%
    }
    \caption{Hidden size $d_m$, dictionary size $n$ and share of dead latents of each SAE. VE B$s$.$l$: layer $l$ of the Swin stage $s$ of DIVE-Doc.}
    \label{tab:supp_sae}
\end{table}
\subsection{Intervention}
\label{supp:intervention}
\textbf{Offline intervention.} The intervention is applied to the stored activations of the studied layer, and its effect is measured with the probe of the same layer. The modified hidden states are not propagated through the following layers of the model.

\textbf{Reconstruction error.} Let $\varepsilon_i = h_i - \hat{h}_i$ be the reconstruction error of the SAE for the token $i$. As the decoder is linear, clamping the latents of $\mathcal{J}_c$ to $\tilde{z}_{ij}$ gives
\begin{equation}
    \tilde{h}_i = h_i + \sum_{j \in \mathcal{J}_c} (\tilde{z}_{ij} - z_{ij})\, \mathbf{a}_j = W_{\mathrm{dec}}\, \tilde{z}_i + \varepsilon_i,
\end{equation}
where $\tilde{z}_i$ equals $z_i$ except for the latents of $\mathcal{J}_c$. Thus, only these latents are modified, and the reconstruction error is kept, so that the probe is evaluated on the actual hidden states of the model rather than on their SAE approximation. Applying the intervention to the reconstruction $\hat{h}_i$ instead would give $W_{\mathrm{dec}}\, \tilde{z}_i$, removing $\varepsilon_i$ and the layout information it may contain. Keeping it also ensures that, without intervention, the predictions are those of the probe on the original hidden states.

\textbf{Clamping rather than adding.} We set each latent to $\alpha\, r_{j,c}$, rather than adding $\alpha\, r_{j,c}$ to its activation. The two interventions only differ on the tokens where the latent is already active (Tab.~\ref{tab:supp_clamp}). Clamping gives every token the same value whatever its initial activation, and keeps this value bounded, so that $\alpha$ has the same meaning for all the tokens ($\alpha = 1$: typical activation of the latent on $c$). Note that the shift $\alpha\, r_{j,c} - z_{ij}$ can be negative: with $\alpha < 1$, the clamp decreases the latent on the tokens where it is stronger than $\alpha\, r_{j,c}$.

\begin{table}[h]
    \centering
    \begin{tabular}{lccc}
    \toprule
    Token & $z_{ij}$ & Clamp & Addition \\
    \midrule
    Latent inactive & 0 & 3 & 3 \\
    Latent weak & 1 & 3 & 4 \\
    Latent strong & 2.5 & 3 & 5.5 \\
    Latent very strong & 4 & 3 & 7 \\
    \bottomrule
    \end{tabular}
    \caption{Value of a latent after a clamp and after an addition, for $\alpha\, r_{j,c} = 3$.}
    \label{tab:supp_clamp}
\end{table}

\textbf{Reference activation.} The reference $r_{j,c}$ is the mean of the positive activations of the latent $j$ over the tokens of class $c$ of the validation set. It is computed once and reused for the evaluation on the test set.

\textbf{No re-encoding.} The clamp is applied after the encoding, and the Top-$K$ selection is not re-applied to the modified latents. Thus, a steered token can have more than $K$ active latents.

\textbf{Targeted and off-target interventions.} Both interventions are obtained from a single pass in which every token is steered. For the targeted intervention, only the tokens of $\mathcal{T}_c$ take their steered prediction, the other tokens keeping their original prediction; for the off-target intervention, it is the opposite.

\subsection{Concept Search}
\label{supp:search}

\begin{algorithm}[H]
\caption{Concept search for a class $c$ (validation set).}
\label{alg:supp_search}
\begin{algorithmic}[1]
\State \textbf{Phase 1} \Comment{subsample, exact logits}
\State $P \gets \{ j : \text{cov}(j, c) \geq 0.05 \}$
\For{$j \in P$}
    \State evaluate $\{j\}$, $\alpha \in \{0.5, \dots, 8\}$
    \State keep its smallest sufficient $\alpha$, else best score
\EndFor
\State rank $P$ (sufficient, smallest $\alpha$, best score)
\State $C \gets$ 20 first of $P$, without near-duplicates
\State \textbf{Phase 2} \Comment{all the tokens}
\For{$k = 1, 2, 3$}
    \If{$k = 1$} $S_k \gets C$
    \Else{} $S_k \gets$ $k$-subsets of the 5 best of $C$
    \EndIf
    \For{$\mathcal{J} \in S_k$}
        \State evaluate $\mathcal{J}$, $\alpha \in \{0.25, \dots, 16\}$
        \State refine its smallest sufficient $\alpha$ (4 steps)
    \EndFor
    \If{a set of $S_k$ is sufficient}
        \State \Return smallest $\alpha$, then best score
    \EndIf
\EndFor
\State \Return best score (non-sufficient)
\end{algorithmic}
\end{algorithm}
For each class $c \in \Omega$, the search stage described in the main paper (Sec.~\ref{sec:add_study}) runs in two phases, both on the validation set. A set is evaluated with the score $s = (R_c + \bar{F}_c)/2$ and the sufficiency criterion $R_c \geq 0.9$, $\bar{F}_c \geq 0.8$, mean IoU of the other classes $\leq 0.01$ as described in the main paper. Algorithm~\ref{alg:supp_search} summarizes the search.

\begin{table}[h]
    \centering
    \resizebox{\columnwidth}{!}{%
    \begin{tabular}{llrrr}
    \toprule
    Model & Layer & $d_m$ & $n$ & Dead latents (\%) \\
    \midrule
    \multirow{8}{*}{LLaVA-OneVision} & VE 0 & 1,152 & 9,216 & 36.8 \\
     & VE 13 & 1,152 & 9,216 & 37.6 \\
     & VE 25 & 1,152 & 9,216 & 12.4 \\
     & MP 1 & 3,584 & 28,672 & 81.5 \\
     & MP 2 & 3,584 & 28,672 & 23.6 \\
     & LLM 0 & 3,584 & 28,672 & 16.8 \\
     & LLM 14 & 3,584 & 28,672 & 3.6 \\
     & LLM 27 & 3,584 & 28,672 & 39.3 \\
    \midrule
    \multirow{7}{*}{PaliGemma} & VE 0 & 1,152 & 9,216 & 32.6 \\
     & VE 13 & 1,152 & 9,216 & 39.0 \\
     & VE 26 & 1,152 & 9,216 & 13.0 \\
     & MP 0 & 2,048 & 16,384 & 53.9 \\
     & LLM 0 & 2,048 & 16,384 & 28.0 \\
     & LLM 9 & 2,048 & 16,384 & 30.9 \\
     & LLM 17 & 2,048 & 16,384 & 41.1 \\
    \midrule
    \multirow{9}{*}{DIVE-Doc} & VE B0.0 & 128 & 1,024 & 0.0 \\
     & VE B0.1 & 128 & 1,024 & 0.0 \\
     & VE B1.1 & 256 & 2,048 & 0.0 \\
     & VE B2.13 & 512 & 4,096 & 52.6 \\
     & VE B3.1 & 1,024 & 8,192 & 0.1 \\
     & MP 0 & 2,048 & 16,384 & 57.0 \\
     & LLM 0 & 2,048 & 16,384 & 33.9 \\
     & LLM 9 & 2,048 & 16,384 & 27.7 \\
     & LLM 17 & 2,048 & 16,384 & 40.0 \\
    \bottomrule
    \end{tabular}%
    }
    \caption{Hidden size $d_m$, dictionary size $n$ and share of dead latents of each SAE. VE B$s$.$l$: layer $l$ of the Swin stage $s$ of DIVE-Doc.}
    \label{tab:supp_sae2}
\end{table}

\textbf{Phase 1: causal screening of the dictionary.} As a first filter, every latent is evaluated individually with a cheap intervention, and only the most promising ones are kept as candidates. A single encoding pass over all the validation tokens gives, for every latent $j$ and class $c$, the coverage of $j$ on $c$ (fraction of the tokens of $\mathcal{T}_c$ where $j$ is active) and its reference $r_{j,c}$. Every pair $(j, c)$ with a coverage of at least 5\% is then screened: the latent $j$ is clamped alone with each factor $\alpha \in \{0.5, 1, 2, 4, 8\}$, on a stratified subsample of at most 2,000 tokens per class (all of them for the smaller classes). Each pair keeps its smallest sufficient factor, or, if none is sufficient, the factor with the best score. For each class, the pairs are ranked by sufficiency, then by smallest factor, then by best score. Finally, we walk through this ranking and skip any latent whose decoder direction $\mathbf{a}_j$ has a cosine similarity above 0.95 with an already kept latent, until 20 candidates are kept. As the subsample changes the class proportions, the IoU computed during this screening is approximate; the candidates are therefore evaluated again on all the validation tokens in phase 2.

\textbf{Exact screening with a linear probe.} Clamping a single latent shifts the hidden state along its direction: $\tilde{h}_i = h_i + \delta_{ij}\, \mathbf{a}_j$, with $\delta_{ij} = \alpha\, r_{j,c} - z_{ij}$. As the probe is linear, the steered logits are
\begin{equation}
    \tilde{h}_i\, \mathcal{W}_m^l + b_m^l = \big(h_i\, \mathcal{W}_m^l + b_m^l\big) + \delta_{ij}\, \big(\mathbf{a}_j\, \mathcal{W}_m^l\big).
\end{equation}
The original logits are computed once, and $\mathbf{a}_j\, \mathcal{W}_m^l$ once per latent, so that the predictions of every pair and factor are obtained in the logit space, without decoding nor probing a new hidden state. 

\textbf{Phase 2: minimal sufficient set.} Each candidate is first evaluated alone on all the validation tokens, with $\alpha \in \{0.25, 0.5, 1, 2, 4, 8, 16\}$. The smallest sufficient factor of this grid is then refined by 4 bisection steps between it and the previous factor of the grid (0 for the first one). As the factor grid is geometric (each factor doubles the previous one), the bisection is performed on a logarithmic scale, using the geometric middle $\sqrt{\alpha_{\text{low}}\, \alpha_{\text{high}}}$, or $\alpha_{\text{high}}/2$ when $\alpha_{\text{low}} = 0$. If no candidate is sufficient alone, the pairs of the 5 best candidates (ranked by their evaluation alone, as in phase 1) are evaluated in the same way, then their triplets. The search stops at the first size with a sufficient set. Among the sufficient sets, we retain the smallest one, then the one with the smallest factor $\alpha^*_c$, then the one with the best score. If no set is sufficient, we retain the set with the best score, reported as non-sufficient.

\textbf{Random baseline.} For each class, the 50 random sets have the size of the selected set and are drawn (seed 0) among the latents active on at least 5\% of the validation tokens of the class, as the screening candidates, the selected latents excepted. Each random set receives its factor with the same grid and bisection as the selected sets (the factor with the best score when none is sufficient), and is evaluated on the test set with this factor.

\subsection{Detailed Results on LLaVA-OneVision}
\label{supp:results}
Table~\ref{tab:supp_classes} details the results of each class at the five layers of the main paper.

\textbf{Generalization to the test set.} For every class, the mean flip rate changes by at most 0.026 between the validation and the test sets (\textit{List-item} at VE 0: 0.816 to 0.842), and the recall on the test set remains above 0.91 (lowest: \textit{Page-header} at VE 0, 0.915).

\textbf{Random sets.} The random sets of \textit{Text} reach the highest flip rates at every layer (from 0.255 to 0.524, Tab.~\ref{tab:supp_classes}), so that the gap with the selected set is the smallest for this class. For \textit{Page-header} at VE 0 and VE 25, and \textit{List-item} at LLM 14, two of the 50 random sets reach the flip rate of the selected set ($p = 0.059$).

\begin{figure*}[t]
  \centering
  \begin{subfigure}{.3\linewidth}\includegraphics[width=\linewidth]{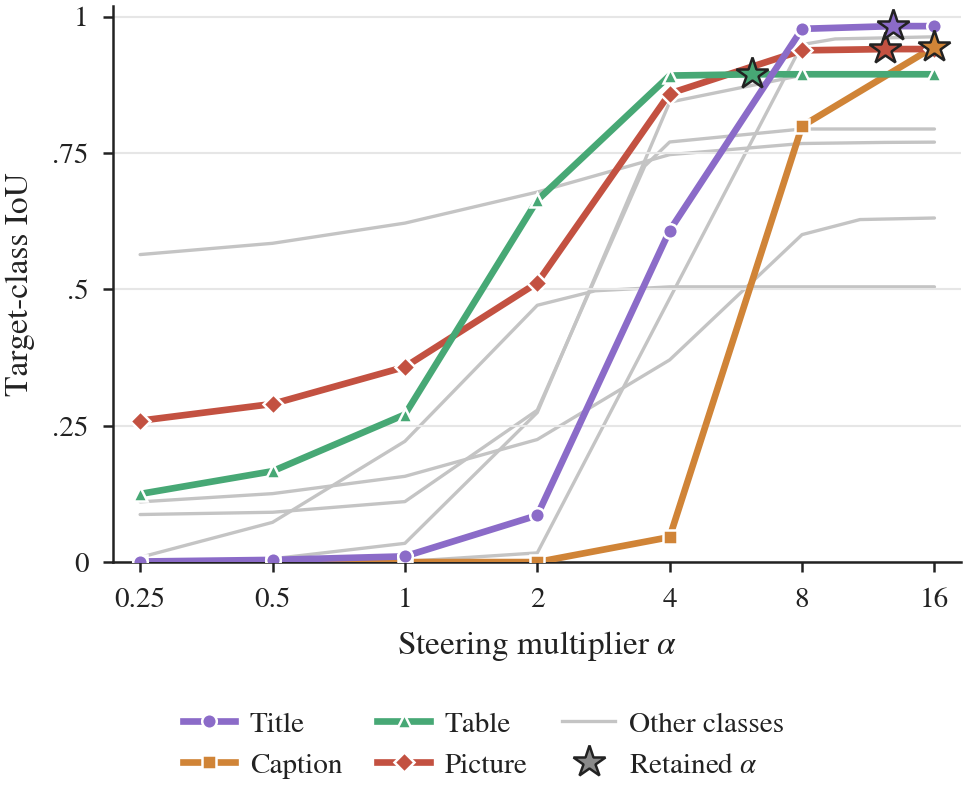}\caption{VE 0}\end{subfigure}
  \begin{subfigure}{.3\linewidth}\includegraphics[width=\linewidth]{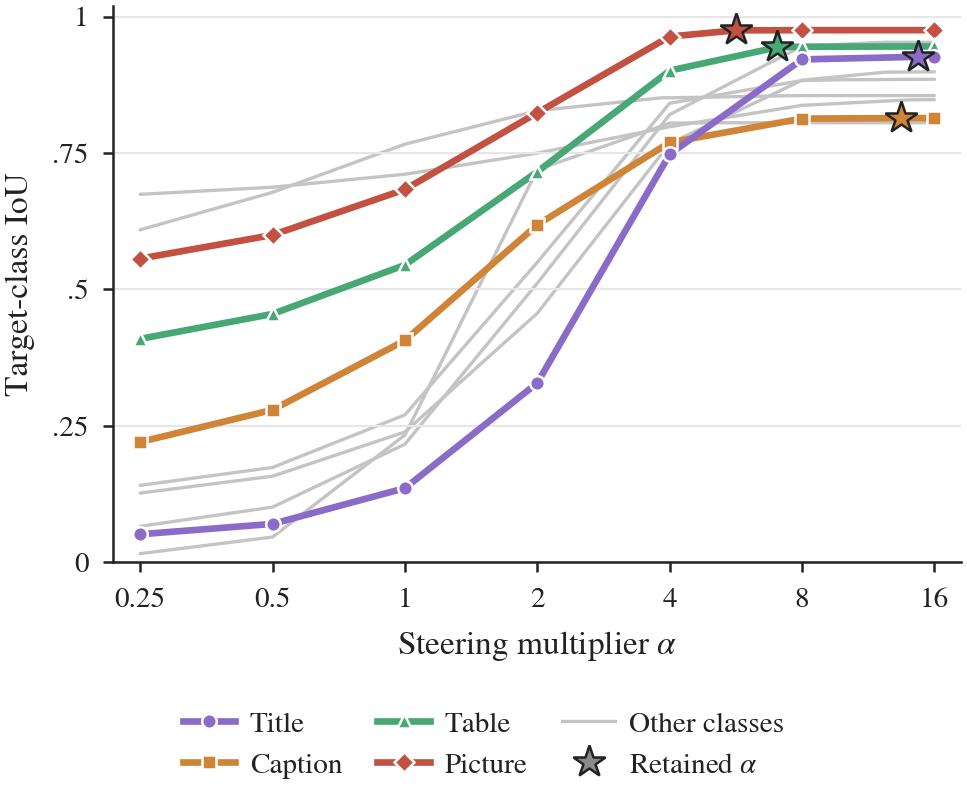}\caption{VE 25}\end{subfigure}
  \begin{subfigure}{.3\linewidth}\includegraphics[width=\linewidth]{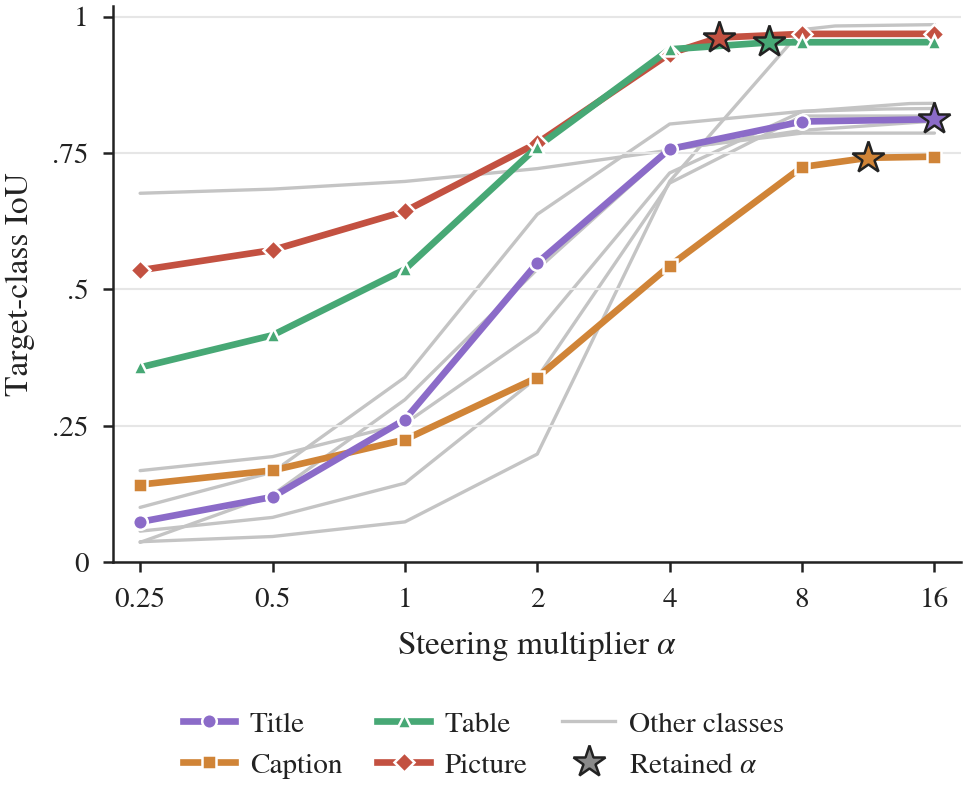}\caption{LLM 0}\end{subfigure}
  \begin{subfigure}{.3\linewidth}\includegraphics[width=\linewidth]{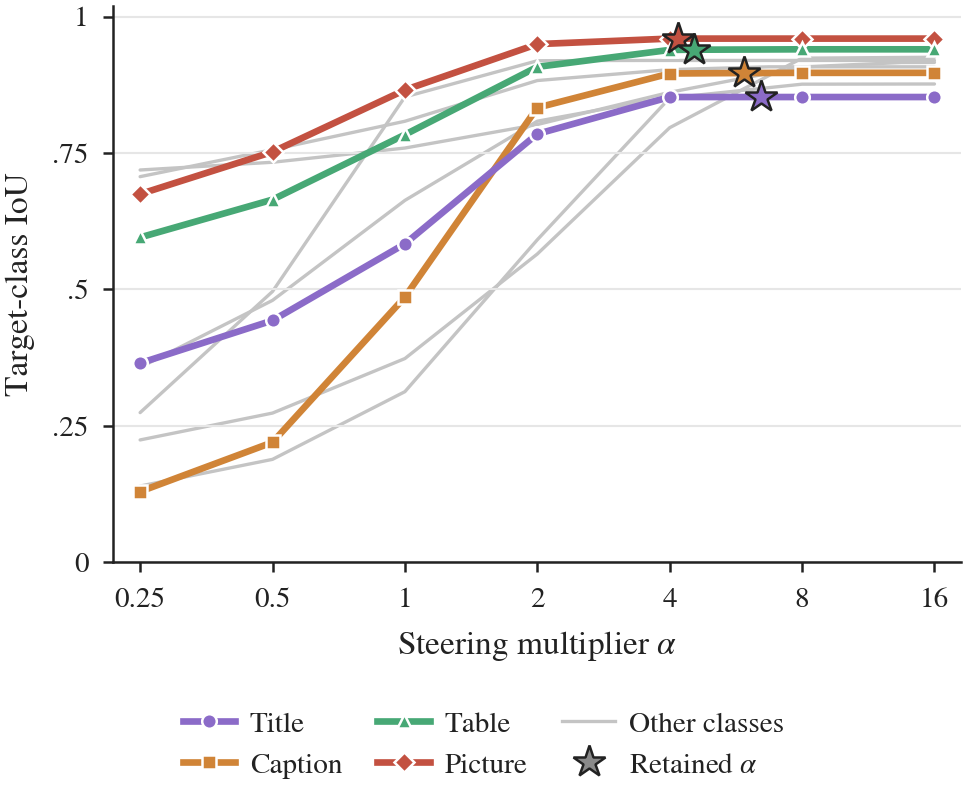}\caption{LLM 14}\end{subfigure}
  \begin{subfigure}{.3\linewidth}\includegraphics[width=\linewidth]{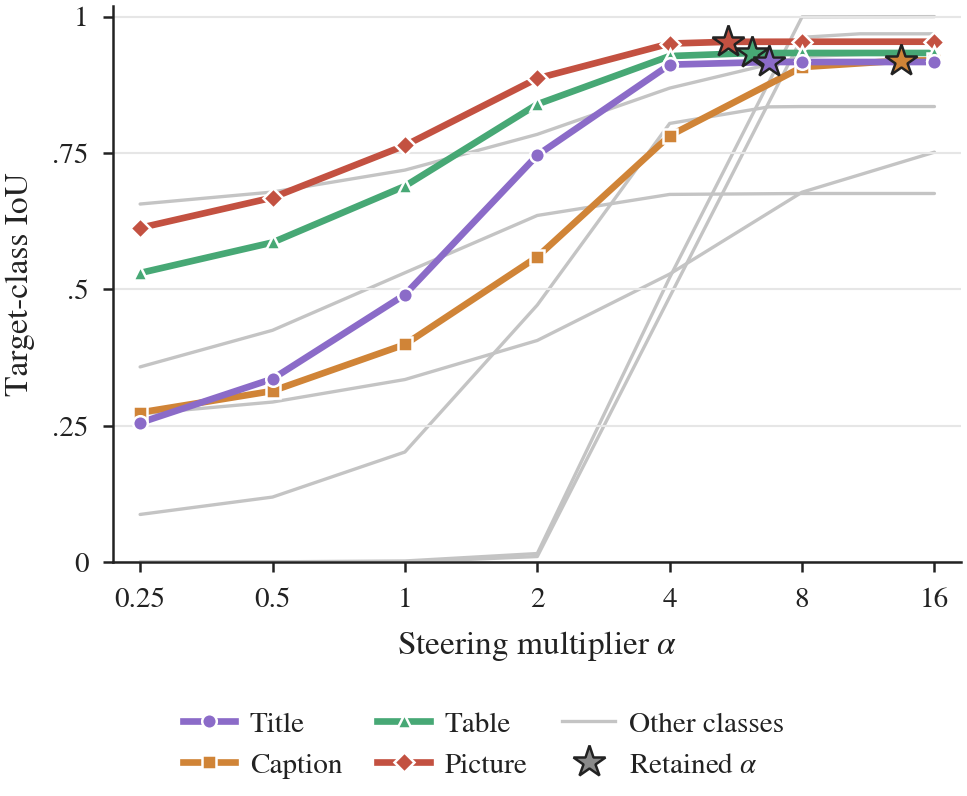}\caption{LLM 27}\end{subfigure}
  \caption{\textbf{Effect of the factor} (LLaVA-OneVision, test set). Targeted IoU of each class as a function of the clamp factor $\alpha$, only the tokens of the class being steered with its selected set. Stars: retained factor $\alpha^*_c$; colored curves: \textit{Title}, \textit{Caption}, \textit{Table} and \textit{Picture}; gray curves: the other classes.}
  \label{fig:supp_dose}
\end{figure*}

\textbf{Factor of the intervention.} Figure~\ref{fig:supp_dose} shows the targeted IoU of each class on the test set as a function of $\alpha$. All the curves are non-decreasing, which is consistent with the monotonic effect assumed by the bisection of the factor search (Supp.~\ref{supp:search}), for the targeted intervention. On the validation set, two sets are only sufficient at the top of the factor grid ($\alpha = 16$): \textit{Title} at LLM 0 and \textit{Section-header} at LLM 27; \textit{Caption} at VE 0 is not sufficient even at $\alpha = 16$ with three latents. At VE 0, the probe recovers almost none of the tokens of \textit{Title}, \textit{Caption} and \textit{List-item} without intervention (recall $\leq 0.002$), and their selected sets need a high factor: the IoU of \textit{Title} stays below 0.09 up to $\alpha = 2$ and reaches 0.98 at $\alpha = 8$, and that of \textit{Caption} stays at 0 up to $\alpha = 2$ and reaches 0.80 at $\alpha = 8$.

\begin{table*}[h]
    \centering
    \resizebox{\textwidth}{!}{%
    \begin{tabular}{llcccccccc}
    \toprule
    Layer & Class & $|\mathcal{J}_c|$ & $\alpha^*_c$ & $\bar{F}_c$ (val) & $R_c$ (test) & $\bar{F}_c$ (test) & IoU other (test) & Random $\bar{F}_c$ (test) & $p$ \\
    \midrule
    \multirow{10}{*}{VE 0} & Text & 1 & 12.3 & 0.965 & 0.999 & 0.942 & 0.0177 & 0.426 & 0.039 \\
 & List-item & 2 & 9.5 & 0.816 & 0.996 & 0.842 & 0.0062 & 0.011 & 0.020 \\
 & Title & 2 & 12.9 & 0.994 & 1.000 & 0.993 & 0.0067 & 0.021 & 0.020 \\
 & Section-header & 1 & 10.8 & 0.877 & 0.995 & 0.892 & 0.0084 & 0.086 & 0.020 \\
 & Caption & 3 & 16.0 & 0.722 & 0.945 & 0.714 & 0.0524 & 0.000 & 0.020 \\
 & Footnote & 1 & 10.4 & 0.988 & 0.999 & 0.969 & 0.0110 & 0.006 & 0.020 \\
 & Table & 2 & 6.2 & 0.981 & 1.000 & 0.985 & 0.0060 & 0.158 & 0.020 \\
 & Picture & 1 & 12.3 & 0.989 & 1.000 & 0.989 & 0.0052 & 0.195 & 0.020 \\
 & Page-header & 1 & 3.5 & 0.805 & 0.915 & 0.785 & 0.0022 & 0.065 & 0.059 \\
 & Page-footer & 1 & 2.7 & 0.828 & 0.986 & 0.843 & 0.0000 & 0.041 & 0.039 \\
\midrule
\multirow{10}{*}{VE 25} & Text & 1 & 14.1 & 0.975 & 0.999 & 0.978 & 0.0081 & 0.524 & 0.020 \\
 & List-item & 3 & 12.3 & 0.927 & 0.999 & 0.923 & 0.0097 & 0.058 & 0.020 \\
 & Title & 1 & 14.7 & 0.976 & 1.000 & 0.968 & 0.0078 & 0.005 & 0.020 \\
 & Section-header & 1 & 5.2 & 0.990 & 1.000 & 0.988 & 0.0102 & 0.047 & 0.020 \\
 & Caption & 2 & 13.5 & 0.990 & 1.000 & 0.995 & 0.0043 & 0.062 & 0.020 \\
 & Footnote & 1 & 12.3 & 0.978 & 1.000 & 0.979 & 0.0091 & 0.008 & 0.020 \\
 & Table & 1 & 7.0 & 0.977 & 0.998 & 0.976 & 0.0077 & 0.133 & 0.020 \\
 & Picture & 1 & 5.7 & 0.987 & 1.000 & 0.986 & 0.0088 & 0.232 & 0.039 \\
 & Page-header & 1 & 9.9 & 0.882 & 0.999 & 0.880 & 0.0057 & 0.067 & 0.059 \\
 & Page-footer & 1 & 3.8 & 0.868 & 0.995 & 0.875 & 0.0072 & 0.027 & 0.020 \\
\midrule
\multirow{10}{*}{LLM 0} & Text & 1 & 15.3 & 0.951 & 0.997 & 0.953 & 0.0089 & 0.510 & 0.039 \\
 & List-item & 3 & 9.5 & 0.893 & 0.997 & 0.887 & 0.0079 & 0.002 & 0.020 \\
 & Title & 1 & 16.0 & 0.868 & 1.000 & 0.843 & 0.0119 & 0.014 & 0.020 \\
 & Section-header & 2 & 12.3 & 0.983 & 0.999 & 0.980 & 0.0133 & 0.029 & 0.020 \\
 & Caption & 2 & 11.3 & 0.951 & 0.996 & 0.951 & 0.0094 & 0.007 & 0.020 \\
 & Footnote & 2 & 9.1 & 0.980 & 1.000 & 0.980 & 0.0091 & 0.006 & 0.020 \\
 & Table & 1 & 6.7 & 0.986 & 0.999 & 0.984 & 0.0101 & 0.079 & 0.020 \\
 & Picture & 1 & 5.2 & 0.895 & 0.993 & 0.896 & 0.0080 & 0.138 & 0.039 \\
 & Page-header & 1 & 14.1 & 0.808 & 0.999 & 0.798 & 0.0086 & 0.014 & 0.020 \\
 & Page-footer & 1 & 4.2 & 0.895 & 0.965 & 0.900 & 0.0076 & 0.027 & 0.020 \\
\midrule
\multirow{10}{*}{LLM 14} & Text & 1 & 13.5 & 0.978 & 0.999 & 0.982 & 0.0074 & 0.318 & 0.020 \\
 & List-item & 1 & 4.8 & 0.935 & 0.999 & 0.954 & 0.0017 & 0.060 & 0.059 \\
 & Title & 1 & 6.4 & 0.973 & 1.000 & 0.972 & 0.0078 & 0.074 & 0.020 \\
 & Section-header & 1 & 8.0 & 0.987 & 1.000 & 0.986 & 0.0074 & 0.054 & 0.020 \\
 & Caption & 1 & 5.9 & 0.992 & 1.000 & 0.993 & 0.0072 & 0.010 & 0.020 \\
 & Footnote & 1 & 13.5 & 0.989 & 0.999 & 0.994 & 0.0032 & 0.018 & 0.020 \\
 & Table & 1 & 4.6 & 0.985 & 0.999 & 0.986 & 0.0078 & 0.113 & 0.020 \\
 & Picture & 1 & 4.2 & 0.990 & 1.000 & 0.983 & 0.0146 & 0.191 & 0.020 \\
 & Page-header & 1 & 2.7 & 0.983 & 1.000 & 0.981 & 0.0108 & 0.064 & 0.039 \\
 & Page-footer & 1 & 6.7 & 0.992 & 1.000 & 0.991 & 0.0077 & 0.051 & 0.039 \\
\midrule
\multirow{10}{*}{LLM 27} & Text & 1 & 12.3 & 0.985 & 1.000 & 0.983 & 0.0115 & 0.255 & 0.020 \\
 & List-item & 1 & 8.0 & 0.989 & 1.000 & 0.997 & 0.0028 & 0.103 & 0.020 \\
 & Title & 2 & 6.7 & 0.974 & 1.000 & 0.974 & 0.0064 & 0.048 & 0.020 \\
 & Section-header & 1 & 16.0 & 0.823 & 0.996 & 0.831 & 0.0076 & 0.072 & 0.039 \\
 & Caption & 1 & 13.5 & 0.965 & 0.999 & 0.967 & 0.0087 & 0.041 & 0.020 \\
 & Footnote & 1 & 8.4 & 0.973 & 1.000 & 0.965 & 0.0065 & 0.000 & 0.020 \\
 & Table & 1 & 6.2 & 0.983 & 1.000 & 0.988 & 0.0051 & 0.145 & 0.039 \\
 & Picture & 1 & 5.4 & 0.937 & 1.000 & 0.943 & 0.0113 & 0.102 & 0.020 \\
 & Page-header & 1 & 6.7 & 0.978 & 0.999 & 0.979 & 0.0069 & 0.036 & 0.020 \\
 & Page-footer & 1 & 10.8 & 0.976 & 1.000 & 0.971 & 0.0103 & 0.000 & 0.020 \\
 \bottomrule
    \end{tabular}%
    }
    \caption{Results of each class on LLaVA-OneVision. $|\mathcal{J}_c|$, $\alpha^*_c$: size and factor of the selected set; $\bar{F}_c$, $R_c$: mean flip rate and recall; IoU other: mean IoU of the other classes after the off-target intervention; Random $\bar{F}_c$: mean flip rate of the 50 random sets; $p$: empirical p-value of the selected set against the random sets.}
    \label{tab:supp_classes}
\end{table*}

\subsection{Other Models and Layers}
\label{supp:models}
% PLACEHOLDER: the values marked % PH include PaliGemma VE 0 (old SAE); update them after retraining.

\begin{figure*}[t]
    \centering
    \includegraphics[width=\textwidth]{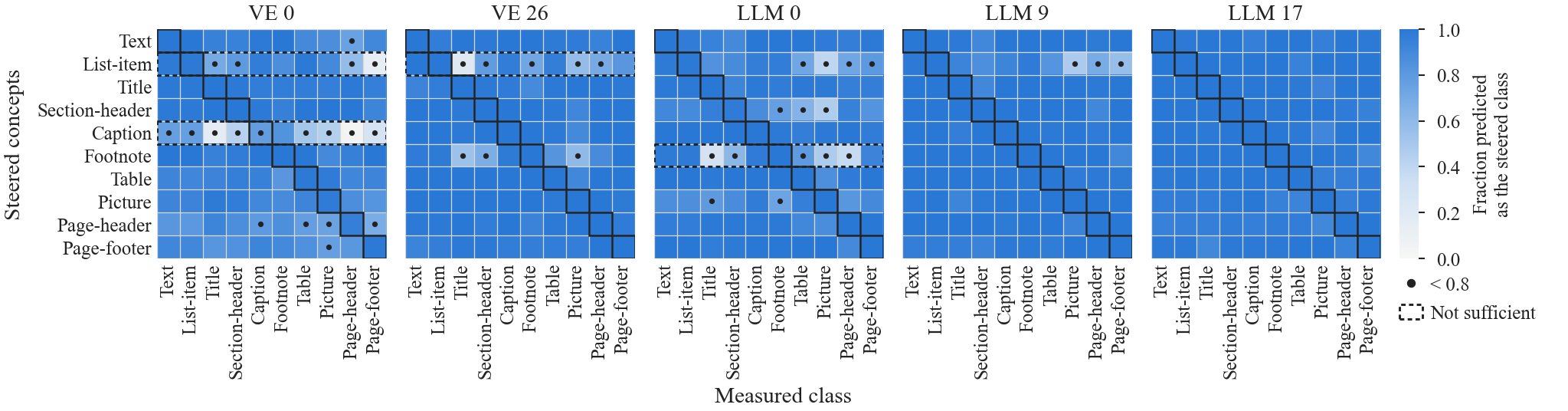}
    \caption{Conversion matrices of the selected latent sets for PaliGemma on the DocLayNet test set, at the first and last layers of the vision encoder (VE 0, VE 26) and at the first, middle and last layers of the LLM (LLM 0, LLM 9, LLM 17). Row $c$: the set $\mathcal{J}_c$ clamped with its factor $\alpha^*_c$; column $q$: the class of the steered tokens. Each cell gives the fraction of the tokens of $q$ predicted as $c$, \ie the flip rate $F_{q \to c}$ off the diagonal and the recall $R_c$ on the diagonal. Dots mark the cells below $0.8$, and dashed rows mark the sets that are not sufficient on the validation set.}
    \label{fig:supp_steering_paligemma}
\end{figure*}

\begin{figure*}[t]
    \centering
    \includegraphics[width=\textwidth]{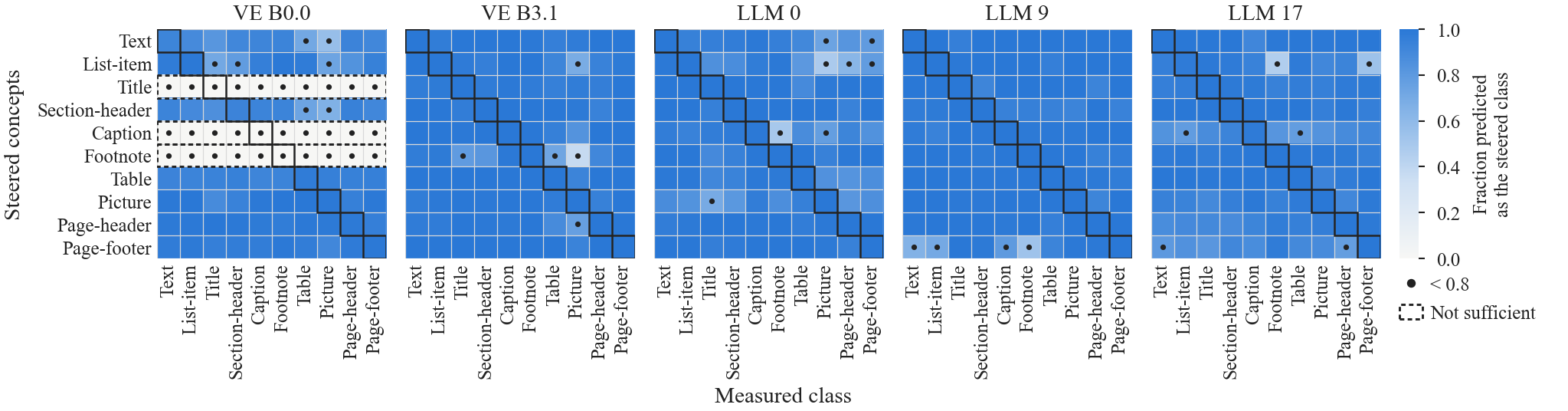}
    \caption{Conversion matrices of the selected latent sets for DIVE-Doc on the DocLayNet test set, at the first layer of the first Swin stage and the last layer of the vision encoder (VE B0.0, VE B3.1) and at the first, middle and last layers of the LLM (LLM 0, LLM 9, LLM 17). Same layout as Fig.~\ref{fig:supp_steering_paligemma}. At VE B0.0, the blank rows correspond to the three classes for which no tested set has a measurable effect.}
    \label{fig:supp_steering_divedoc}
\end{figure*}

We apply the same study to PaliGemma and DIVE-Doc, with the same pipeline, thresholds and hyperparameters as for LLaVA-OneVision (Supp.~\ref{supp:search}). Fig.~\ref{fig:supp_steering_paligemma} and Fig.~\ref{fig:supp_steering_divedoc} show the conversion matrices at the same positions as Fig.~\ref{fig:steering_conversion}, \ie the first and last layers of the vision encoder and the first, middle and last layers of the LLM. Tab.~\ref{tab:supp_steering_layers} reports all the studied layers of PaliGemma (7) and DIVE-Doc (9), and the layers of LLaVA-OneVision that are not in Tab.~\ref{tab:steering_summary} (VE 13, MP 1, MP 2). For DIVE-Doc, B$s$.$l$ denotes layer $l$ of the Swin stage $s$, with stages numbered from 0 as in Supp.~\ref{supp:all_classes}.

\begin{table}[t]
    \centering
    \resizebox{\columnwidth}{!}{%
    \begin{tabular}{lcccccccc}
\toprule
 & \multicolumn{5}{c}{Selected sets} & \multicolumn{3}{c}{Random sets} \\
\cmidrule(lr){2-6} \cmidrule(lr){7-9}
Layer & Suff. & $|\mathcal{J}_c|{=}1$ & $\alpha^*_c$ & $R_c$ & $\bar{F}_c$ & $\bar{F}_c$ & Suff. & $p{<}0.05$ \\
\midrule
\multicolumn{9}{l}{\textit{PaliGemma}} \\
VE 0 & 8/10 & 7/10 & 8.7 & 0.964 & 0.857 & 0.093 & 8/500 & 10/10 \\ % PLACEHOLDER (old SAE)
VE 13 & 10/10 & 7/10 & 7.8 & 1.000 & 0.973 & 0.114 & 10/500 & 9/10 \\
VE 26 & 9/10 & 8/10 & 9.3 & 0.999 & 0.942 & 0.101 & 7/500 & 10/10 \\
MP 0 & 9/10 & 7/10 & 7.5 & 0.991 & 0.915 & 0.093 & 6/500 & 8/10 \\
LLM 0 & 9/10 & 9/10 & 5.3 & 0.995 & 0.904 & 0.078 & 9/500 & 9/10 \\
LLM 9 & 10/10 & 7/10 & 4.7 & 1.000 & 0.968 & 0.105 & 10/500 & 10/10 \\
LLM 17 & 10/10 & 6/10 & 7.8 & 0.999 & 0.980 & 0.092 & 9/500 & 9/10 \\
\midrule
\multicolumn{9}{l}{\textit{DIVE-Doc}} \\
VE B0.0 & 7/10 & 6/10 & 8.2 & 0.677 & 0.643 & 0.100 & 5/500 & 6/10 \\
VE B0.1 & 8/10 & 6/10 & 14.1 & 0.859 & 0.837 & 0.109 & 7/500 & 8/10 \\
VE B1.1 & 9/10 & 7/10 & 5.9 & 0.900 & 0.821 & 0.127 & 7/500 & 8/10 \\
VE B2.13 & 10/10 & 9/10 & 5.8 & 0.998 & 0.965 & 0.132 & 11/500 & 9/10 \\
VE B3.1 & 10/10 & 7/10 & 8.0 & 0.999 & 0.960 & 0.104 & 7/500 & 10/10 \\
MP 0 & 10/10 & 8/10 & 6.2 & 0.998 & 0.912 & 0.096 & 7/500 & 10/10 \\
LLM 0 & 10/10 & 8/10 & 4.4 & 0.997 & 0.926 & 0.110 & 9/500 & 7/10 \\
LLM 9 & 10/10 & 8/10 & 7.0 & 1.000 & 0.970 & 0.098 & 7/500 & 10/10 \\
LLM 17 & 10/10 & 7/10 & 8.4 & 0.994 & 0.933 & 0.101 & 12/500 & 8/10 \\
\midrule
\multicolumn{9}{l}{\textit{LLaVA-OneVision}} \\
VE 13 & 10/10 & 7/10 & 7.4 & 1.000 & 0.972 & 0.111 & 12/500 & 8/10 \\
MP 1 & 9/10 & 6/10 & 10.2 & 0.979 & 0.877 & 0.103 & 8/500 & 8/10 \\
MP 2 & 10/10 & 5/10 & 8.9 & 0.991 & 0.907 & 0.097 & 10/500 & 8/10 \\
\bottomrule
\end{tabular}
    }
    \caption{Results on PaliGemma, DIVE-Doc and the layers of LLaVA-OneVision that are not in Tab.~\ref{tab:steering_summary}. Selected sets: classes with a sufficient set (Suff.), classes steered by a single latent ($|\mathcal{J}_c|{=}1$) and median factor ($\alpha^*_c$) on the validation set; mean recall ($R_c$) and flip rate ($\bar{F}_c$) on the test set. Random sets: mean flip rate on the test set, sufficient sets out of 500 on the validation set, and classes where the selected set beats the random sets ($p{<}0.05$). For DIVE-Doc, B$s$.$l$ is layer $l$ of the Swin stage $s$.}
    \label{tab:supp_steering_layers}
\end{table}

\textbf{Same trends as LLaVA-OneVision.} On the validation set, a sufficient set is found for 178 of the 190 (class, layer) pairs of Tab.~\ref{tab:supp_steering_layers}, and a single latent is sufficient for 135 of them. % PH
On the test set, every layer reaches $R_c \geq 0.979$ and $\bar{F}_c \geq 0.877$, except VE 0 of PaliGemma and the first two Swin stages of DIVE-Doc (see below). Both bounds are reached at MP 1 of LLaVA-OneVision. In particular, the projectors behave like the other layers, with $R_c \geq 0.979$ and $\bar{F}_c$ between 0.877 and 0.915. Moreover, the recall and the flip rate of each class change by at most 0.034 and 0.031 between the validation and the test sets. Finally, as for LLaVA-OneVision, the selected factors are high, with a median $\alpha^*_c$ between 4.4 and 14.1 depending on the layer.

\textbf{Random sets.} The random sets reach a mean flip rate between 0.078 and 0.132, and at most 12 of the 500 random sets of each layer are sufficient on the validation set, as for LLaVA-OneVision. The selected set beats the random sets ($p<0.05$) for 6 to 10 of the 10 classes, depending on the layer. Of the 25 (class, layer) pairs where it does not, 20 concern \textit{Text}, \textit{Picture} or \textit{Table}, toward which random sets of the same size already convert many tokens: their mean flip rate ranges from 0.33 to 0.72 for \textit{Text}, and from 0.12 to 0.25 for \textit{Picture} and \textit{Table}. The other five are the three classes without effect at B0.0 (see below), and \textit{Page-footer} at B0.1 and \textit{Caption} at LLM 17 of DIVE-Doc, for which 2 of the 50 random sets reach the flip rate of the selected set ($p=0.059$).

\textbf{Weaker first vision encoder layers.} At VE 0 of PaliGemma, $\bar{F}_c$ drops to 0.857, the lowest value of this model. The recall of \textit{Caption} (0.77) is the only diagonal cell below 0.8 for PaliGemma, and its row holds 8 of the 18 off-diagonal cells below 0.8 of this layer (Fig.~\ref{fig:supp_steering_paligemma}). % PH

For DIVE-Doc, the first two Swin stages are the only layers with diagonal cells below 0.8, with $R_c$ of 0.677, 0.859 and 0.900, and $\bar{F}_c$ of 0.643, 0.837 and 0.821 at B0.0, B0.1 and B1.1. At B0.0, none of the 280 sets tested for each of \textit{Title}, \textit{Caption} and \textit{Footnote} has a measurable effect (recall below $10^{-4}$), even with $\alpha=16$, hence the blank rows of Fig.~\ref{fig:supp_steering_divedoc}. On the 7 other classes, B0.0 reaches $R_c=0.967$ and $\bar{F}_c=0.918$. This failure is not explained by the original predictions of the probe: at B0.0, the probe predicts none of these three classes on the original validation tokens (base recall of 0), but the same holds for \textit{List-item}, \textit{Page-header} and \textit{Page-footer}, which are steered by sufficient sets. At B0.1 and B1.1, the drop mainly comes from \textit{Caption} ($R_c=0.006$) and \textit{List-item} ($R_c=0.284$). From stage 2 on (B2.13, B3.1), DIVE-Doc returns to the level of the other layers, with $R_c \geq 0.998$ and $\bar{F}_c \geq 0.960$. We note that stages 0 and 1 have the smallest dictionaries (1024 and 2048 latents) and no dead latent (Supp.~\ref{supp:sae_training}), but our results do not establish a link with these failures.

\textbf{Non-sufficient sets.} Over the 24 studied layers of the three models (Tab.~\ref{tab:steering_summary} and Tab.~\ref{tab:supp_steering_layers}), 13 of the 240 selected sets are not sufficient on the validation set. % PH
Except \textit{Page-header} at B0.1, they all concern logical classes (\textit{Caption}, \textit{Footnote}, \textit{List-item} and \textit{Title}). In all 13 cases, the probe rarely predicts the class on the original tokens of the layer (base recall below 0.16), but this is also the case for at least 60 of the 227 sufficient sets. All these sets except \textit{Page-header} at B0.1 exceed the threshold on the IoU of the other classes (at least 0.041), and 11 of them also have a flip rate below 0.8. Only \textit{Caption} at MP 0 of PaliGemma fails on the IoU of the other classes alone, and \textit{Page-header} at B0.1 fails on the recall alone (0.868).

\textbf{Conversion matrices.} As for LLaVA-OneVision, most off-diagonal cells below 0.8 are at the first vision encoder layer and at LLM 0: 32 of 43 for PaliGemma and 42 of 57 for DIVE-Doc. % PH
They concentrate on a few rows: \textit{Caption} at VE 0 and \textit{Footnote} and \textit{List-item} at LLM 0 for PaliGemma, and the three blank rows of B0.0 for DIVE-Doc (27 of its 34 cells). The other layers have at most 8 such cells out of 90, and none at LLM 17 of PaliGemma. Finally, \textit{Picture} is the measured class with the most cells below 0.8 for the three models (9 of 43 for PaliGemma, 12 of 57 for DIVE-Doc, and 9 of 36 for LLaVA-OneVision in Fig.~\ref{fig:steering_conversion}). % PH
Thus, its tokens are the hardest to convert to another class.
\end{document}